\documentclass[10pt,twocolumn,letterpaper]{article}

\usepackage[pagenumbers]{cvpr}   %

\usepackage{currfile}
\usepackage{caption}
\usepackage{booktabs}
\usepackage{array}       %
\newcolumntype{C}[1]{>{\centering\arraybackslash}p{#1}}   %
\newlength{\tdw}   %
\newcommand{\spreadtabular}[3]{%
  \begingroup
  \setbox0\hbox{\setlength{\tabcolsep}{0pt}\begin{tabular}[t]{#1}#3\end{tabular}}%
  \setlength{\tabcolsep}{\dimexpr(\linewidth-\wd0)/\numexpr2*#2\relax\relax}%
  \begin{tabular}[t]{#1}#3\end{tabular}%
  \endgroup}
\usepackage{multirow}
\usepackage{xspace}
\usepackage{amsmath,amssymb}
\usepackage{pifont}
\usepackage{float}       %

\newcommand{\method}{OpenEmbed\xspace}
\newcommand{\cmark}{\textcolor{oeTeal}{\ding{51}}}
\newcommand{\xmark}{\textcolor{oeSlate!80}{\ding{55}}}
\newcommand{\pmark}{$\circ$}
\DeclareRobustCommand{\halfmark}{\tikz[baseline=-0.6ex]{\draw[oeGold, line width=0.6pt] (0,0) circle (0.72ex); \fill[oeGold] (0,0.72ex) arc (90:270:0.72ex) -- cycle;}}
\newcommand{\mmeb}{MMEB-V2\xspace}

\usepackage{pgfplots}
\pgfplotsset{compat=1.18}
\usetikzlibrary{positioning,arrows.meta,shapes.geometric,shadows,calc,fit,backgrounds}
\usepackage{colortbl}
\usepackage{graphicx}

\def\kdslope{0.28}
\def\kdintercept{0.60}
\def\kdcorr{0.65}
\def\kdclosed{33}
\def\kdnbetter{28}
\def\kdnworse{8}
\def\kdworsegain{+0.2}
\def\kdmeangain{1.8}
\def\kdcorrnoina{0.37}
\def\kdinashare{27}

\def\kdmediangain{1.1}

\def\kdworselist{ImageNet-1K, VOC2007, Places365, VizWiz, MSCOCO, RefCOCO, RefCOCO-Matching, Visual7W-Pointing}

\def\kdworsekdgain{0.0}
\def\kdworsekd{3}
\def\contfew{ChartQA 18, N24News 14, CIRR 6, VizWiz 5, DocVQA 3, Visual7W 3, MSCOCO 2, WebQA 1, Country211 1}
\def\contnone{RefCOCO 7{,}708, RefCOCO-Matching 4{,}834, GQA 3{,}150, OVEN 2{,}151, OK-VQA 1{,}758}
\def\contflagged{47{,}190}
\def\contexact{5{,}624}
\def\contkept{41{,}566}
\def\sqacopied{305}
\def\sqarest{695}
\def\sqagap{14.0}
\def\sqagapcopied{13.8}
\def\sqaours{52.8}
\def\sqaref{98.0}
\def\sqaoursrest{72.1}
\def\sqarefrest{72.4}
\def\sqacap{143}

\def\sqacapours{42.0}
\def\sqacapref{100.0}
\def\sqacappts{8.3}

\newcommand{\scalelongfull}{Doubling stage~1 of the final 2B recipe to $52.2$M pairs (keeping small datasets at their pass cap) lowers stage-1 scores by $0.54$ on images (SE $0.27$) and $0.36$ on documents; running stage~2 from this checkpoint finishes $0.05$ (SE $0.21$) and $0.16$ points below the final model.}
\newcommand{\dovexact}{8}
\newcommand{\dovarx}{6}
\newcommand{\dovtat}{1}

\newcommand{\dovexactrecords}{9}

\newcommand{\dovqueries}{12{,}590}
\newcommand{\dovvthreequeries}{2{,}419}
\newcommand{\dovflaggedrest}{2{,}863}
\newcommand{\dovfrom}{80.482}
\newcommand{\dovto}{80.478}
\newcommand{\dovrefdelta}{0.02}
\newcommand{\dovvthreepages}{25}
\newcommand{\dovvthreerecords}{31}
\newcommand{\dovvthreecorpus}{19{,}252}
\newcommand{\dovvthreemove}{0.04}

\newcommand{\vidoremain}{\paragraph{Evaluation on ViDoRe V3.}
Across the eight public ViDoRe V3 datasets~\cite{loison2026vidorev3}, \method-2B and -9B score 56.9 and 59.7, outperforming WeMM-Embedding at both sizes and Qwen3-VL-Embedding at 2B (vs.\ 60.4 for Qwen3-VL-Embedding-8B; \cref{fig:capability}b). \method-9B also surpasses Gemini Embedding 2 (55.0) and Voyage Multimodal 3.5 (56.7), recomputed from public per-query outputs, as well as Amazon Nova's reported 51.4 (\cref{tab:vidore3_api}). At comparable scale, \method-9B exceeds NVIDIA's document-focused Nemotron 3.5 Embed 8B~\cite{nemotron35embed} by 13.3 points on DOCCI text-to-image retrieval while trailing it by 1.9 on \mbox{ViDoRe V3} (measured by us; \cref{fig:capability}b). \method-2B's lead over Qwen3-VL-Embedding-2B stems from cross-lingual retrieval on the three French collections ($+$3.8 points), and its leads over both 2B baselines persist after excluding shared corpus pages (\cref{tab:vidore3,tab:docoverlap_vidore}).}

\newcommand{\vidoreteacher}{On ViDoRe V3, reassigning the 14 English document sets to the 9B teacher lowers the score by 0.60 (SE 0.22) despite its $+$0.66 gain on \mmeb VisDoc, whereas earlier steps improve both benchmarks (\cref{tab:vidore3_ladder}). }

\newcommand{\miebmain}{\paragraph{Evaluation on MIEB.}
Across 18 MIEB~\cite{xiao2025mieb} tasks spanning three categories not covered by \mmeb, \method-2B averages 63.7, compared with 64.7 for WeMM-Embedding-2B and 64.4 for Qwen3-VL-Embedding-2B (\cref{tab:mieb_main,sec:mieb}). It leads both models on vision-centric QA while trailing on compositionality, notably ARO word order and attribute binding. Below 1B parameters, \method-0.8B averages 60.1 on MIEB and 54.2 on ViDoRe V3, outperforming the smaller 0.44B EmbeddingGemma~2 (56.4 and 47.0; \cref{sec:eg2}).}
\newcommand{\crossmodaltext}{For cross-modal retrieval on DOCCI, both \method-2B and \method-9B surpass the scores reported by Google for Gemini Embedding 2, Amazon Nova, and Voyage Multimodal 3.5 in both retrieval directions, while trailing WeMM-Embedding-9B.}

\newcommand{\ivtwoNineGemAll}{3.0}
\newcommand{\ivtwoNineGemEn}{2.6}

\newcommand{\removingcomponents}{\paragraph{Per-group distillation gains at 2B.}
Relative to the matched non-distilled control ($79.07$ vs.\ $76.72$ on images; $80.5$ vs.\ $78.0$ on VisDoc), distillation adds $+4.0$ points on classification, $+1.9$ on VQA, $+2.0$ on retrieval, and $<\!0.5$ on grounding, with $+9.4$ across the three zero-shot tasks (ImageNet-A/R, ObjectNet) versus $+1.7$ across the remaining 33. On VisDoc, the four largest task gains ($+10.4$, $+9.2$, $+5.2$, $+5.0$) contribute $50\%$ of the total improvement, while 3 of the 24 tasks slightly decline.}

\newcommand{\sonetwoimg}{77.3}
\newcommand{\sonetwovd}{78.2}

\newcommand{\swapSabs}{0.48}
\newcommand{\swapSdir}{lower}
\newcommand{\swapSse}{0.24}
\newcommand{\swapSbase}{79.04}
\newcommand{\swapSswap}{78.56}

\newcommand{\swapreverse}{Conversely, substituting our final model's vision weights into WeMM-2B yields 79.41 versus 79.70 natively ($-$0.29, paired standard error 0.20). Cross-model swapping thus degrades accuracy in both directions, and each model performs best with its co-adapted vision tower.}

\newcommand{\audgaptwo}{0.25}

\newcommand{\audgapnine}{0.56}
\newcommand{\audfullgaptwo}{0.63}
\newcommand{\audfullgapnine}{0.75}

\newcommand{\usedpairs}{26.1M}

\newcommand{\curatedrows}{51M}

\newcommand{\ndatasets}{122}
\newcommand{\licnc}{21}
\newcommand{\licns}{26}
\newcommand{\licnd}{0}
\newcommand{\lictp}{14}

\def\gapmaplabels{{\textcolor{catVQA}{ScienceQA}},{\textcolor{catCLS}{ObjectNet}},{\textcolor{catRET}{VisualNews t2i}},{\textcolor{catRET}{VisualNews i2t}},{\textcolor{catRET}{FashionIQ}},{\textcolor{catVQA}{ChartQA}},{\textcolor{catCLS}{ImageNet-1K}},{\textcolor{catCLS}{ImageNet-R}},{\textcolor{catRET}{Wiki-SS-NQ}},{\textcolor{catVQA}{GQA}},{\textcolor{catVQA}{A-OKVQA}},{\textcolor{catCLS}{Country211}},{\textcolor{catVQA}{TextVQA}},{\textcolor{catRET}{OVEN}},{\textcolor{catRET}{WebQA}},{\textcolor{catCLS}{HatefulMemes}},{\textcolor{catRET}{CIRR}},{\textcolor{catRET}{NIGHTS}},{\textcolor{catVQA}{OK-VQA}},{\textcolor{catRET}{VisDial}},{\textcolor{catVQA}{DocVQA}},{\textcolor{catRET}{COCO t2i}},{\textcolor{catCLS}{N24News}},{\textcolor{catGRD}{V7W-Pointing}},{\textcolor{catRET}{COCO i2t}},{\textcolor{catCLS}{VOC2007}},{\textcolor{catVQA}{InfoVQA}},{\textcolor{catCLS}{SUN397}},{\textcolor{catRET}{EDIS}},{\textcolor{catCLS}{Place365}},{\textcolor{catVQA}{Visual7W}},{\textcolor{catGRD}{RefCOCO-Match}},{\textcolor{catGRD}{RefCOCO}},{\textcolor{catVQA}{VizWiz}},{\textcolor{catCLS}{ImageNet-A}},{\textcolor{catGRD}{COCO grd}}}
\def\gapmeantwo{-0.63}
\def\gapsqatwo{-14.0}
\def\gapmeannine{-0.75}
\def\gapsqanine{-6.7}

\def\idfinal{80.2}
\def\idwemm{80.4}
\def\idqwen{75.3}
\def\oodfinal{77.2}
\def\oodwemm{78.2}
\def\oodqwen{73.0}
\def\idqd{4.9}
\def\oodqd{4.3}
\def\idwd{0.3}
\def\oodwd{1.0}
\def\gapedis{$+$1.1}
\def\gapcoco{$+$0.5}
\def\gapwiki{$-$2.4}
\def\gapvni{$-$3.5}
\def\gapsun{$+$0.9}

\def\zsfinal{79.8}
\def\zsqwen{81.7}
\def\zswemm{81.3}

\def\mrloursa{75.2}
\def\mrloursb{76.9}
\def\mrloursc{77.9}
\def\mrloursd{78.4}
\def\mrlourse{78.8}
\def\mrloursf{79.1}
\def\mrlsonea{73.5}
\def\mrlsoneb{75.5}
\def\mrlsonec{76.2}
\def\mrlsoned{76.6}
\def\mrlsonee{77.1}
\def\mrlsonef{77.3}
\def\mrlwemma{74.3}
\def\mrlwemmb{77.0}
\def\mrlwemmc{78.6}
\def\mrlwemmd{79.0}
\def\mrlwemme{79.3}
\def\mrlwemmf{79.7}
\def\mrlqwena{66.8}
\def\mrlqwenb{71.2}
\def\mrlqwenc{73.5}
\def\mrlqwend{74.5}
\def\mrlqwene{74.9}
\def\mrlqwenf{75.0}
\def\mrlvdoursa{68.1}
\def\mrlvdoursc{76.5}
\def\mrlvdoursf{80.5}
\def\mrlvdwemma{61.2}
\def\mrlvdwemmc{76.5}
\def\mrlvdwemmf{80.4}
\def\recipexmax{11.65}
\def\recipebarw{17pt}

\newcommand{\recipecaption}{Without distillation, stage~2 finishes at or below stage~1, whereas adding distillation yields consistent gains across all four model sizes. Bars show changes over stage~1 (0.8B: image 73.2, VisDoc 75.9; 2B: image 77.3, VisDoc 78.2; 4B: image 78.7, VisDoc 79.1; 9B: image 79.7, VisDoc 80.1), with final scores in parentheses; values beneath each pair report gains over the matched undistilled stage-2 control (sharing identical data, steps, adapter widths, and initialization).}

\definecolor{cvprblue}{rgb}{0.21,0.49,0.74}
\definecolor{oeRed}{HTML}{D1362B}
\definecolor{oeBlue}{HTML}{2F5D9E}
\definecolor{oeTeal}{HTML}{16897A}
\definecolor{oeSlate}{HTML}{6B7280}
\definecolor{oeInk}{HTML}{1F2937}
\definecolor{oeGold}{HTML}{E2A12E}
\definecolor{oeViolet}{HTML}{7A5BA6}
\definecolor{oeGrid}{HTML}{E5E7EB}
\definecolor{oeBand}{HTML}{F1F3F6}
\definecolor{oeRedTint}{HTML}{FCEBE9}
\definecolor{oeBlueTint}{HTML}{EAF1FA}
\definecolor{oeVioletTint}{HTML}{F0EBF7}
\definecolor{dgBrown}{HTML}{B5651D}   %
\definecolor{catCLS}{HTML}{4C78A8}
\definecolor{catVQA}{HTML}{E8A33D}
\definecolor{catRET}{HTML}{59A14F}
\definecolor{catGRD}{HTML}{A07AB8}

\pgfdeclareplotmark{fstar}{\node[star, star points=5, star point ratio=2.25, inner sep=0pt, minimum size=2.6mm,
  fill=oeRed, draw=white, line width=0.35pt] {};}

\pgfdeclareplotmark{fstarL}{\node[star, star points=5, star point ratio=2.25, inner sep=0pt, minimum size=3.6mm,
  fill=oeRed, draw=white, line width=0.4pt] {};}

\pgfplotsset{
  oe base/.style={
    axis lines=left, axis line style={oeSlate!75, line width=0.5pt},
    tick style={oeSlate!75, line width=0.4pt},
    label style={font=\footnotesize, text=oeInk}, tick label style={font=\scriptsize, text=oeInk},
    grid style={oeGrid, line width=0.4pt},
    legend style={draw=none, fill=none, font=\scriptsize, text=oeInk, inner sep=1.5pt},
    legend cell align=left,
  },
}

\renewcommand{\arraystretch}{1.1}
\usepackage[pagebackref,breaklinks,colorlinks,allcolors=cvprblue]{hyperref}
\newcommand{\fitwidth}[1]{\setbox0=\hbox{#1}\leavevmode\ifdim\wd0>\linewidth\resizebox{\linewidth}{!}{\box0}\else\box0\fi}  %
\usepackage{xr-hyper}   %

\def\confName{CVPR}
\def\confYear{2027}

\usepackage{placeins}            %
\usepackage{needspace}           %
\definecolor{oeLogoA}{HTML}{6F8DFF}
\definecolor{oeLogoB}{HTML}{4B5FE3}
\definecolor{oeLogoC}{HTML}{7A45E8}
\definecolor{oeLogoRed}{HTML}{FF5A5F}
\definecolor{oeLogoPink}{HTML}{FFC2C4}
\pgfdeclareradialshading{oeLogoBall}{\pgfpoint{0bp}{0bp}}{%
  color(0bp)=(oeLogoA); color(12.5bp)=(oeLogoB); color(25bp)=(oeLogoC); color(50bp)=(oeLogoC)}
\newcommand{\openembedlogo}[1]{\resizebox{!}{#1}{\begin{tikzpicture}[x=1pt,y=1pt]
  \useasboundingbox (5,5) rectangle (59,59);
  \begin{scope}
    \clip (32,32) circle (27);
    \shade[shading=oeLogoBall] (23.36,43.88) circle (48.6);
  \end{scope}
  \draw[white, draw opacity=0.22, line width=1.6pt] (5,32) arc[start angle=180, end angle=360, x radius=27, y radius=10.11];
  \draw[white, draw opacity=0.22, line width=1.6pt] (10.72,47.41) arc[start angle=180, end angle=360, x radius=21.28, y radius=7.97];
  \fill[oeLogoRed]  (46.68,36.72) circle (4.97);
  \fill[oeLogoPink] (38.39,40.72) circle (2.94);
  \fill[oeLogoPink] (53.72,32.57) circle (2.7);
  \fill[white] (19.52,18.86) circle (2.62);
  \fill[white] (37.42,9.87) circle (2.3);
  \fill[white] (9.13,32.26) circle (2.12);
\end{tikzpicture}}}
\usepackage{fontawesome5}   %
\usepackage{twemojis}   %
\newcommand{\linkemoji}[1]{\raisebox{-0.15em}{\twemoji[height=1em]{#1}}}   %
\newcommand{\linkbutton}[3]{\href{#1}{\tikz[baseline=(b.base)]\node[draw=oeGrid, fill=oeBand, line width=0.4pt, text=oeInk, rounded corners=3pt,
  inner xsep=6pt, inner ysep=3.2pt, font=\small\bfseries] (b) {#2\hspace{0.4em}#3};}}   %

\title{\raisebox{-0.2em}{\openembedlogo{1.15em}}\hspace{0.3em}OpenEmbed: A Family of Frontier Multimodal Embedding Models\\with Open Data, Code, and Weights}

\newcommand{\affilmark}[3][1.5em]{%
  \IfFileExists{#2}{\raisebox{\dimexpr0.32em-0.5\height\relax}{\includegraphics[height=#1]{#2}}\hspace{0.3em}}{}#3}

\author{%
  Yanqing Liu$^{1}$\quad
  Letian Zhang$^{1}$\quad
  Huaxiu Yao$^{2}$\quad
  Zeyu Zheng$^{3}$\quad
  Yuyin Zhou$^{1}$\quad
  Cihang Xie$^{1}$\\[0.5em]
  \hspace*{-\tabcolsep}{\small
  \affilmark{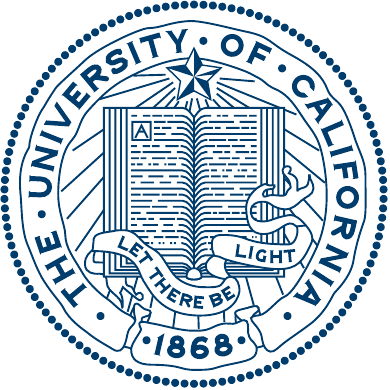}{$^{1}$University of California, Santa Cruz}\quad
  \affilmark[1.2em]{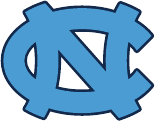}{$^{2}$University of North Carolina at Chapel Hill}\quad
  \affilmark{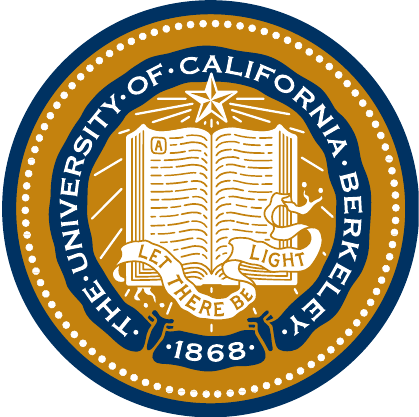}{$^{3}$University of California, Berkeley}}\hspace*{-\tabcolsep}\\[0.4em]
  \linkbutton{https://ucsc-vlaa.github.io/OpenEmbed/}{\faGlobe}{Project page}\hspace{0.6em}%
  \linkbutton{https://github.com/UCSC-VLAA/OpenEmbed}{\faGithub}{Code}\hspace{0.6em}%
  \linkbutton{https://huggingface.co/collections/UCSC-VLAA/openembed}{\linkemoji{1f917}}{Models}\hspace{0.6em}%
  \linkbutton{https://huggingface.co/datasets/UCSC-VLAA/OpenEmbed-Data}{\linkemoji{1f917}}{Data}%
}

\hypersetup{
  pdftitle={OpenEmbed: A Family of Frontier Multimodal Embedding Models with Open Data, Code, and Weights},
  pdfauthor={Yanqing Liu, Letian Zhang, Huaxiu Yao, Zeyu Zheng, Yuyin Zhou, Cihang Xie},
  pdfsubject={Multimodal Embedding Models},
  pdfkeywords={Multimodal Embeddings, Information Retrieval, Visual Document Retrieval, Contrastive Learning, Knowledge Distillation}
}
\begin{document}

\makeatletter
\renewcommand\paragraph{\@startsection{paragraph}{4}{\z@}%
  {12pt plus 1pt minus 1pt}{-1em}{\normalfont\normalsize\bfseries}}
\makeatother

\setlength{\textfloatsep}{10pt plus 2pt minus 2pt}
\setlength{\dbltextfloatsep}{10pt plus 2pt minus 2pt}

\twocolumn[{%
  \renewcommand\twocolumn[1][]{#1}%
  \maketitle
  \vspace{10pt}
  \vspace{-28pt}
{\centering
\input{fig/frontier}
\par}
\vspace{-6pt}
{\small
\captionof{figure}{\textbf{\method combines frontier-competitive multimodal embedding performance with fully open post-training.}
\textbf{(a)}~\method: fully released (\cref{sec:release}); \halfmark: training and fine-tuning examples available (\cref{tab:openness}). \textbf{(b)}~On \mmeb images, \method is within 0.8 points of the same-size WeMM-Embedding; $^\ast$reproduced by us (\cref{tab:main}). \textbf{(c)}~DOCCI~\cite{onoe2024docci}, ViDoRe V3~\cite{loison2026vidorev3} (8 public sets, English queries; Nova: query language unspecified); $^{\mathrm{r}}$reported, $^{\mathrm{p}}$recomputed from public results (\cref{sec:external}); others measured by us.}
\label{fig:frontier}}
\vspace{12pt}

}]

\raggedbottom
\patchcmd{\abstract}
  {\vspace*{12pt}}
  {\vspace*{8pt}}
  {}{\errmessage{Abstract spacing patch failed}}
\patchcmd{\endabstract}
  {\vspace*{12pt}}
  {\vspace*{4pt}}
  {}{\errmessage{Abstract end spacing patch failed}}

\begin{abstract}
Industry labs offer leading multimodal embedding models only via proprietary APIs
(e.g., Google, Amazon, ByteDance) or open weights
(e.g., Alibaba, Tencent, NVIDIA), without releasing their
full post-training data, recipes, and code.
We present \method{}, a family of 0.8B--9B multimodal embedding
models with frontier-competitive performance and fully open
post-training.
Built on Qwen3.5 backbones over \ndatasets{} datasets
(\curatedrows{} curated query--target pairs), our two-stage recipe
pairs contrastive learning with decoupled distillation.
Across 2B--9B, \method{} matches or approaches leading industry
models on \mmeb{}, scoring 81.1 on its 36 image
tasks (including a state-of-the-art 97.6 on grounding) and 82.4 on 24
visual-document tasks at 9B.
\method-2B exceeds the strongest prior fully open 2B model (VLM2Vec-V2)
by 14 points on images and 11 on visual documents.
\method-9B also surpasses public benchmark results for Google, Amazon, and Voyage APIs
on DOCCI and ViDoRe~V3.
Controlled ablations show that broader task coverage, lightweight vision adaptation, explicit page negatives, and decoupled distillation drive these gains.
We release our data, code, and weights to support fully reproducible multimodal embedding research.
\end{abstract}

\section{Introduction}
\label{sec:intro}
\vspace{-5pt}

Multimodal embedding models have evolved from CLIP-style dual encoders~\cite{radford2021clip} to encoders built on multimodal large language models (MLLMs)~\cite{jiang2024e5v,jiang2025vlm2vec,zhang2024gme,liu2025lamra}. These models offer a unified retrieval interface across images, text, composed queries, and visual documents. However, leading industry models are available only through proprietary APIs~\cite{seed16embedding} or open-weight checkpoints~\cite{qwen3vlembedding,wemmembedding,ovisembedding2026}, with closed post-training data, recipes, and code (\cref{fig:frontier}a). Fully open alternatives lag far behind: on \mmeb~\cite{meng2025vlm2vecv2} images, VLM2Vec-V2 (2B) and even the larger UniME-V2 (7B) trail WeMM-Embedding-2B~\cite{wemmembedding} by 15 and 8 points (\cref{tab:main}). Closing this gap would let the community reproduce frontier models and systematically study how data and training choices shape their performance.

\begin{figure}[t]
\centering
\input{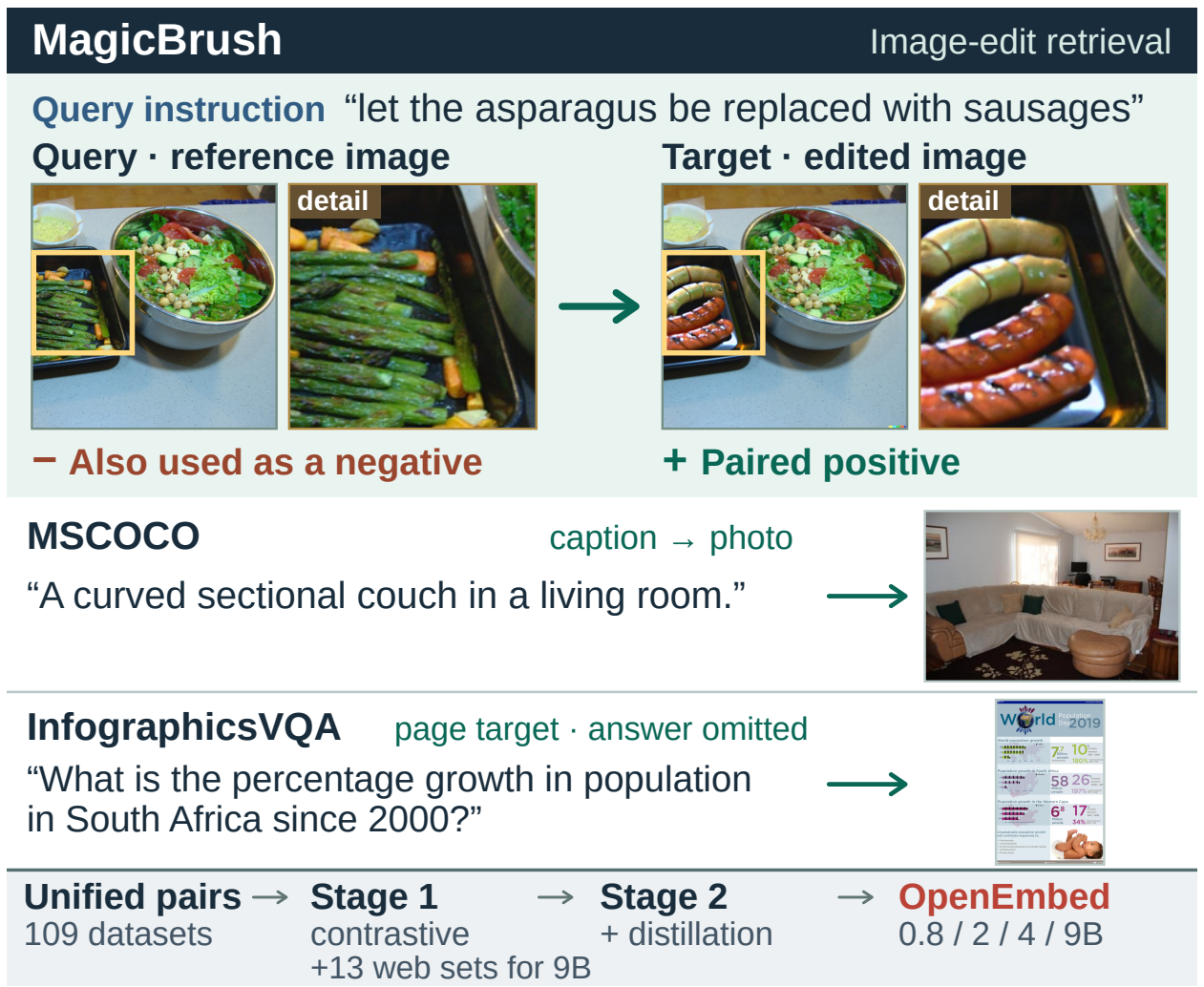}
\caption{Heterogeneous annotations are converted into unified retrieval pairs for both training stages (examples: \cref{sec:qual}).}
\label{fig:pipeline}
\end{figure}
We introduce \method, a family of 0.8B--9B multimodal embedding models with fully open post-training. Starting from open-weight Qwen3.5 base models~\cite{qwen35}, we combine \curatedrows{} curated query--target pairs with a two-stage training recipe. The first stage learns a shared embedding space across diverse tasks through contrastive learning with lightweight vision-tower adaptation; the second refines this space through decoupled knowledge distillation from cached embeddings of two open-weight teachers (\cref{sec:method}).

{\clubpenalty=10000 We convert heterogeneous public annotations into a unified query--target format with explicit negatives. For example, reference images and edit instructions are paired with edited images, while document questions are paired with relevant pages. Spanning \ndatasets{} public datasets, our collection adds training coverage for task types lacking \mmeb training splits and balances sources via sampling weights and repetition caps. Under matched training conditions, this curated mixture substantially outperforms standard benchmark training data across both image and document retrieval (\cref{tab:study}a).\par}

Even after stage~1 alone, \method-2B reaches 77.3 on \mmeb images and 78.2 on visual documents---already surpassing VLM2Vec-V2 and UniME-V2 (7B) on both, and open-weight Qwen3-VL-Embedding-2B on images (75.0). With stage~2 distillation, \method stays within 0.8 points of WeMM-Embedding at 2B, 4B, and 9B on \mmeb images (\cref{fig:frontier}b, \cref{tab:main}). Specifically, \method-2B exceeds VLM2Vec-V2 by 14 points on images and 11 on visual documents, while \method-9B reaches 81.1 on images (including a state-of-the-art 97.6 on grounding) and 82.4 on documents. Beyond \mmeb, \method outperforms public scores for Gemini Embedding 2, Amazon Nova, and Voyage Multimodal 3.5 on DOCCI (2B/9B; \cref{fig:capability}b) and ViDoRe V3 (9B; \cref{fig:frontier}c).

Our contributions are:
\begin{itemize}
  \item \textbf{Fully open post-training:} \curatedrows{} curated query--target pairs and a complete two-stage recipe. We release processed training records, per-record provenance, training and evaluation code, model weights, and cached teacher embeddings (\cref{sec:release}).
  \item \textbf{Frontier-competitive models:} a 0.8B--9B family matching or approaching leading industry models on \mbox{\mmeb}, surpassing public results for three commercial APIs on DOCCI and ViDoRe V3, and scoring 75.2 on \mmeb images at 2B with only 64 dimensions.
  \item \textbf{Empirical findings:} controlled ablations isolating the gains from broader task coverage, reduced-scale vision-tower LoRA over freezing or full fine-tuning, explicit document negatives, and decoupled distillation over standard KL (\cref{tab:study}).
\end{itemize}

\section{Training Data}
\label{sec:data}

Our training mixture is shaped by three design choices: unifying heterogeneous public annotations into a common query--target format (\cref{fig:pipeline}), extending coverage to tasks and document domains missing from standard benchmark splits, and balancing source contributions via dataset-specific sampling weights and repetition caps.

\begin{figure}[t]
\centering
\input{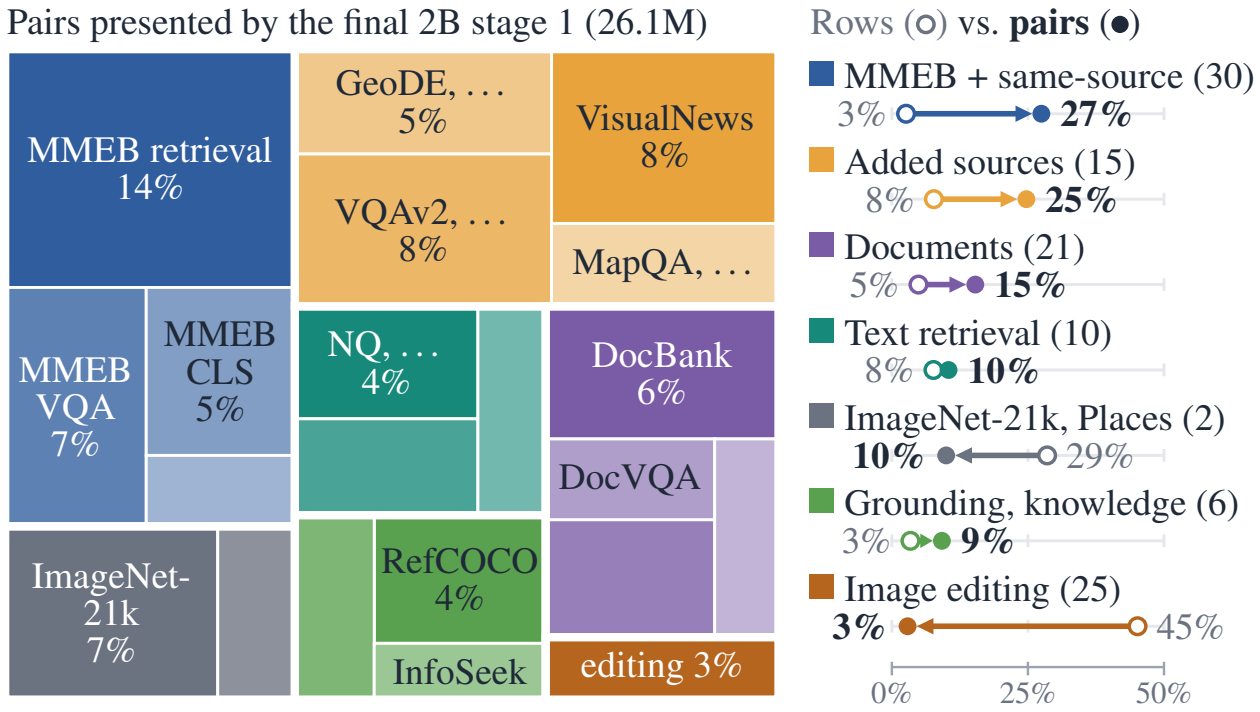}
\caption{Sampling weights, not dataset sizes, govern the final 2B stage~1 mixture. Right: each family's share of the \curatedrows{} records vs.\ presented pairs (dataset counts in parentheses; all 109 in \cref{tab:datasets}). Excludes the 9B-only web pool (\cref{tab:data_usage}).}
\label{fig:datamix}
\end{figure}

\subsection{From public datasets to training pairs}

Each training example is formatted from its source annotations as a query–target pair. Captions pair with photos, classification maps an image to its class label, and image-editing instructions pair a reference image with the edited target (using the reference image as an explicit negative). Document questions pair with relevant pages, whereas standard VQA pairs an image and question with a text answer. All records follow a unified schema consisting of a query and target (each an image, text, or both), optional explicit negatives, a task instruction, and per-record provenance.

We train on 109 curated public datasets totaling \curatedrows{} query--target records (\cref{fig:datamix,tab:datasets}). This collection spans official \mmeb{} splits and newly built splits for uncovered tasks, additional image--text datasets, text retrieval, classification, grounding, knowledge retrieval, image editing for composed retrieval, and 21 document sets, including 17 visual-document sets from ColPali~\cite{faysse2025colpali}, VisRAG~\cite{yu2025visrag}, Docmatix-IR, and vdr-multilingual~\cite{vdrmultilingual} (\cref{sec:visdoc}).

\vspace{6pt}
\paragraph{Extending task coverage.}

Sixteen of the 36 \mmeb{} image tasks lack official training splits and are designated out-of-distribution (OOD). We build same-source training sets for 13 of them from the public training splits of their underlying datasets (following \mmeb{}'s pair-construction rules for VizWiz and Visual7W-Pointing). Only the test-only ImageNet-A, ImageNet-R, and ObjectNet benchmarks lack same-source training data, meaning the other 13 OOD tasks are not strictly zero-shot for our models (marked in \cref{tab:pertask}). We further broaden domain coverage with related public sources, including GeoDE~\cite{ramaswamy2023geode}, OpenStreetView-5M~\cite{astruc2024osv5m}, and MapQA~\cite{chang2022mapqa} (\cref{tab:newdata}).

\vspace{6pt}
\paragraph{The web pool.}

Beyond the 109 curated datasets, we construct a 13-dataset web pool (\ndatasets{} datasets in total) containing 1.47B records: roughly 1.06B retrieval captions and questions generated with Gemma~4~\cite{gemma4} over approximately 200M DataComp-1B~\cite{gadre2023datacomp} images, alongside raw alt-texts and recaptions~\cite{li2025recapdatacomp}. We keep this pool separate from the curated mixture: the 0.8B, 2B, and 4B models do not sample it, as it yielded no gain in a matched 2B comparison (\cref{sec:stage1}), whereas the 9B model draws 7.0M of its 33.1M stage-1 training pairs from it and none in stage~2.

\vspace{6pt}
\subsection{Sampling the mixture}

At each training step, we sample one dataset according to its configured weight and draw a mini-batch from it. To prevent overfitting on small datasets, each dataset is capped at six passes over its records, with excess weight redistributed to uncapped datasets within the same family. Accounting for repetitions, the final 2B stage~1 presents \usedpairs{} pairs (ranging from 0.03 passes over large image-editing corpora to six passes over small \mmeb{} splits), while stage~2 presents another 9.7M pairs from the same curated mixture (\cref{tab:data_usage}). Per-dataset configurations specify each source's sampling weight, negative-sampling policy, and visual-token budget. To support full reproduction, we release the exact processed training records alongside these sampling configurations, overlap exclusion lists, and a license manifest detailing each source's terms and distribution mode (\cref{sec:release}).

\begin{figure}[t]
\centering
\input{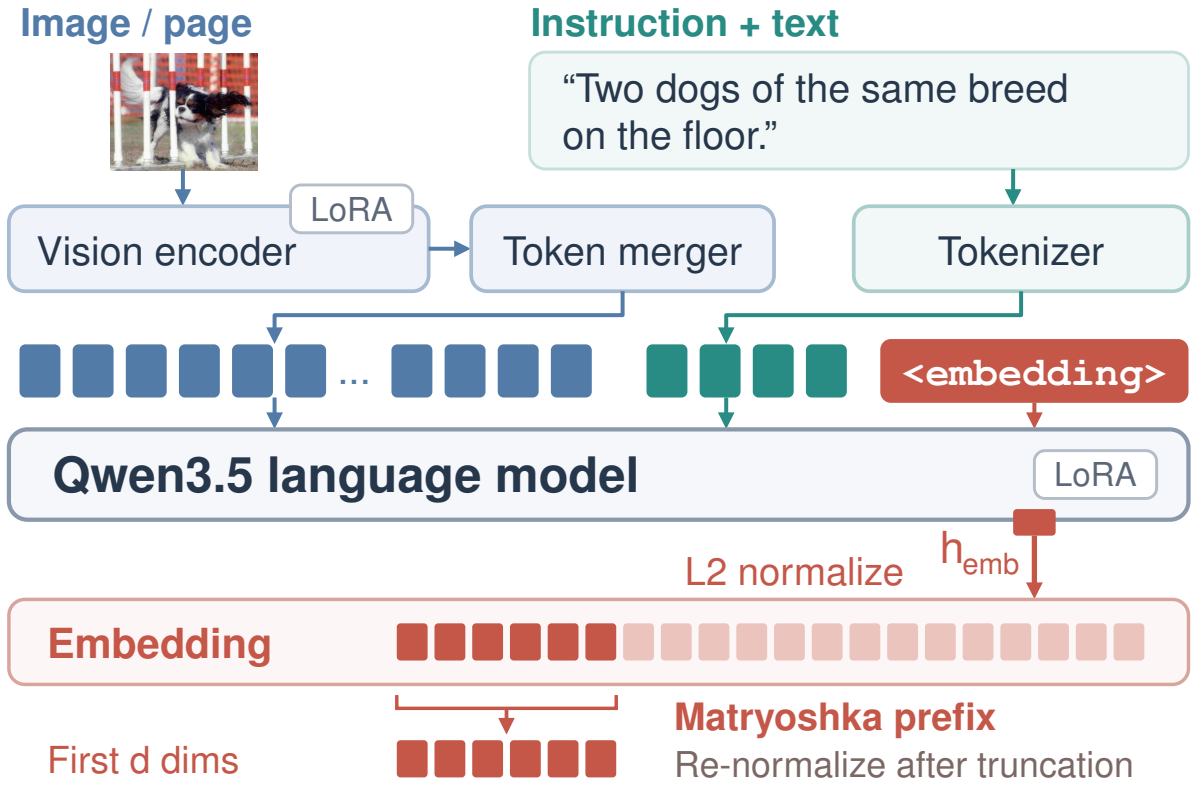}
\caption{Queries and candidates share a Qwen3.5 encoder. The $\ell_2$-normalized final hidden state of \texttt{<embedding>} forms the embedding; Matryoshka prefixes are re-normalized after truncation.}
\label{fig:arch}
\end{figure}

\subsection{Data filtering}
\label{sec:overlap_policy}

We detect train--test overlap by matching source identifiers, exact image hashes, near-duplicate images, and normalized text. When scanning against the 36 \mmeb{} image tasks, we exclude exact test items from curated task datasets while retaining records that share an image or text with a test item under a different question or task. Conversely, for the web-caption pools, ImageNet-21k, Places365, and image-editing corpora, we enforce a stricter policy that removes any record flagged by our overlap scan regardless of question or task. In addition, the 17 added visual-document datasets are filtered to exclude all VisDoc test pages and queries. Detailed filtering rules, overlap counts, and rescored evaluation results are reported in \cref{sec:contam_examples,sec:doc_overlap}.

\begin{table*}[t]
\centering\small
\caption{\mmeb performance across model sizes: images (36 tasks, hit@1; CLS, VQA, RET, GRD: task groups) and VisDoc (24 tasks, nDCG@5). Bold: best per column within a size group, excluding stage-1 rows; ties at the shown precision are all bold.}
\label{tab:main}
\renewcommand{\arraystretch}{1.0}
\begin{tabular*}{\textwidth}{@{\hspace{2pt}}l@{\extracolsep{\fill}}lcrrrr>{\columncolor{oeBlueTint}\normalsize}r>{\columncolor{oeBlueTint}\normalsize}r@{\hspace{10pt}}}
\toprule
\textbf{Model} & \textbf{Size} & \textbf{Open (D/C/W)} & \textbf{CLS} & \textbf{VQA} & \textbf{RET} & \textbf{GRD} & {\normalsize\textbf{Image}} & {\normalsize\textbf{VisDoc}} \\
\midrule
\rowcolor{oeBand}\multicolumn{9}{l}{\textcolor{oeSlate}{\textit{Under 1B parameters}}} \\
EmbeddingGemma 2~\cite{embeddinggemma2,embeddinggemma2report} & 0.4B & \xmark/\xmark/\cmark & 54.4 & 41.9 & 65.8 & 77.4 & 57.3 & 67.8 \\
\cmidrule[0.25pt]{1-9}
\rowcolor{oeRedTint}\textbf{\method{} (ours)}$^\dagger$ & 0.8B & \cmark/\cmark/\cmark & \textbf{67.9} & \textbf{74.2} & \textbf{74.2} & \textbf{96.5} & \textbf{74.9} & \textbf{78.5} \\
\midrule
\rowcolor{oeBand}\multicolumn{9}{l}{\textcolor{oeSlate}{\textit{About 2B parameters}}} \\
Qwen3-VL-Embedding~\cite{qwen3vlembedding}$^\ast$ & 2B & \xmark/\xmark/\cmark & 70.3 & 74.4 & 74.8 & 88.8 & 75.0 & 79.2 \\
DME~\cite{dme2026} & 2B & \xmark/\xmark/\xmark & 68.6 & 76.2 & 75.6 & 94.3 & 75.9 & 79.9 \\
WeMM-Embedding~\cite{wemmembedding}$^\ast$ & 2B & \xmark/\xmark/\cmark & 74.7 & 79.3 & \textbf{79.4} & 94.3 & 79.7 & 80.4 \\
Ovis-VL-Embedding~\cite{ovisembedding2026} & 2B & \xmark/\xmark/\cmark & \textbf{76.9} & \textbf{82.1} & 77.7 & 95.2 & \textbf{80.6} & \textbf{80.5} \\
\cmidrule[0.25pt]{1-9}
VLM2Vec-V2~\cite{meng2025vlm2vecv2}$^\S$ & 2B & \cmark/\cmark/\cmark & 62.9 & 56.4 & 69.6 & 77.1 & 64.9 & 69.2 \\
\cmidrule[0.25pt]{1-9}
\rowcolor{oeRedTint!45}\method{} (stage 1, no KD) & 2B & \cmark/\cmark/\cmark & 71.1 & 76.7 & 76.5 & 96.9 & 77.3 & 78.2 \\
\rowcolor{oeRedTint}\textbf{\method{} (ours)}$^\dagger$ & 2B & \cmark/\cmark/\cmark & 74.1 & 77.8 & 78.1 & \textbf{97.5} & 79.1 & \textbf{80.5} \\
\midrule
\rowcolor{oeBand}\multicolumn{9}{l}{\textcolor{oeSlate}{\textit{About 4B parameters}}} \\
WeMM-Embedding~\cite{wemmembedding}$^\ast$ & 4B & \xmark/\xmark/\cmark & \textbf{75.2} & \textbf{81.0} & \textbf{80.7} & 95.2 & \textbf{80.8} & \textbf{82.0} \\
\cmidrule[0.25pt]{1-9}
\rowcolor{oeRedTint}\textbf{\method{} (ours)}$^\dagger$ & 4B & \cmark/\cmark/\cmark & 74.5 & 80.5 & 79.8 & \textbf{97.3} & 80.5 & 81.6 \\
\midrule
\rowcolor{oeBand}\multicolumn{9}{l}{\textcolor{oeSlate}{\textit{7B to 9B parameters}}} \\
DME~\cite{dme2026} & 9B & \xmark/\xmark/\xmark & 74.5 & 80.9 & 78.2 & 94.6 & 79.8 & 82.0 \\
Qwen3-VL-Embedding~\cite{qwen3vlembedding}$^\ast$ & 8B & \xmark/\xmark/\cmark & 74.2 & 81.3 & 80.1 & 92.2 & 80.1 & 82.5 \\
WeMM-Embedding~\cite{wemmembedding}$^\ast$ & 9B & \xmark/\xmark/\cmark & 76.3 & 82.1 & \textbf{81.6} & 95.5 & 81.8 & \textbf{83.2} \\
Ovis-VL-Embedding~\cite{ovisembedding2026} & 9B & \xmark/\xmark/\cmark & \textbf{80.1} & \textbf{86.7} & 81.0 & 95.5 & \textbf{84.0} & 83.1 \\
\cmidrule[0.25pt]{1-9}
UniME-V2~\cite{gu2025unimev2} & 7B & \cmark/\cmark/\cmark & 65.6 & 68.7 & 73.1 & 90.9 & 71.8 & 56.7 \\
\cmidrule[0.25pt]{1-9}
\rowcolor{oeRedTint}\textbf{\method{} (ours)}$^\dagger$ & 9B & \cmark/\cmark/\cmark & 75.7 & 81.0 & 80.1 & \textbf{97.6} & 81.1 & 82.4 \\
\midrule
\rowcolor{oeBand}\multicolumn{9}{l}{\textcolor{oeSlate}{\textit{Size not disclosed (API)}}} \\
Seed1.6-Embedding~\cite{seed16embedding} & Undisclosed & \xmark/\xmark/\xmark & 75.1 & 74.9 & 79.3 & 89.1 & 78.0 & 82.4 \\
\bottomrule
\end{tabular*}

\par\vspace{2pt}
{\footnotesize\raggedright Open (D/C/W): post-training data, code, and weights (\cref{sec:release}). $^\dagger$Distilled in stage~2 from open-weight teachers (stage~1 uses 8B-mined negatives on four VQA sets only; \cref{sec:method}). $^{\ast}$Evaluated with our pipeline (\cref{sec:setup}); unmarked rows are author-reported (Seed1.6 VisDoc uses its corrected leaderboard submission; $^{\S}$VisDoc from~\cite{qwen3vlembedding}). Expanded models, our Ovis-2B re-evaluation, and SQA-dedup: \cref{tab:main_full}.\par}
\end{table*}

\section{Training Recipe}
\label{sec:method}

We train \method{} in two stages. Stage~1 trains LoRA adapters~\cite{hu2022lora} ($r{=}64$, with a reduced scale $\alpha/r{=}1/32$ in the vision tower) across both the language model and vision tower via contrastive learning, presenting 26.1M pairs from the 109 curated datasets at 2B. Stage~2 widens the language-model adapters to $r{=}256$ and introduces knowledge distillation from cached teacher embeddings over another 9.7M pairs. The 0.8B, 4B, and 9B models follow the same two-stage recipe, adjusting only embedding dimensions, parameter sharding, and step counts for scale, with 9B stage~1 also sampling from the web pool. Full hyperparameters and per-scale configurations are given in \cref{tab:recipe,sec:sizes2}.

\paragraph{Architecture.}
\method{} builds on Qwen3.5 base models~\cite{qwen35}, whose language backbone interleaves Gated DeltaNet linear attention~\cite{yang2025gateddeltanet} with full attention. To encode heterogeneous query and candidate modalities through a unified interface, each input is formatted as a single user turn ending with a dedicated \texttt{<embedding>} token. The $\ell_2$-normalized final hidden state at this token yields the full-width embedding, while Matryoshka prefixes~\cite{kusupati2022matryoshka} truncate to the first $d$ dimensions and re-normalize (\cref{fig:arch}). During training, visual inputs are capped at 1{,}024 visual tokens for general images and 1{,}280 tokens for document pages (\cref{sec:evaldetails}).

\paragraph{Contrastive objective.}
Each step samples one dataset and a batch of $N$ query--target pairs. For query $q_i$, let $t_i$ index its paired positive target $c_{t_i}$ within the candidate pool $\mathcal{C}_i$, comprising all $N$ in-batch targets plus any explicit negatives for $q_i$. We minimize the InfoNCE loss:
\begin{equation}
\mathcal{L}_{\text{nce}} = -\frac{1}{N}\sum_{i=1}^{N} \log
\frac{\exp(s(q_i,c_{t_i})/\tau)}{\sum_{c\in\mathcal{C}_i\setminus\mathcal{D}_i}\exp(s(q_i,c)/\tau)},
\label{eq:nce}
\end{equation}
where $s(\cdot,\cdot)$ denotes cosine similarity and $\tau$ is a learnable temperature; $\mathcal{L}_{\text{nce}}$ is averaged across Matryoshka widths $d$ (from 64 to full width) in stage~1 and computed at full width in stage~2. To avoid penalizing valid in-batch matches, $\mathcal{D}_i$ masks likely false negatives from the denominator: candidates other than $c_{t_i}$ identical to $c_{t_i}$, positive targets of other batch items sharing query $q_i$, and near-duplicates of $c_{t_i}$ under stop-gradient model embeddings. Explicit negatives bypass the near-duplicate filter because many are hard negatives by construction (e.g., source images in image-editing pairs). Four VQA sets (DocVQA, InfographicsVQA, ChartQA, and TextVQA) include hard negatives mined with Qwen3-VL-Embedding-8B~\cite{qwen3vlembedding} after excluding answers equivalent to the ground truth; other datasets include source-provided explicit negatives where available. Per-dataset batch sizes span 512 to 8{,}192 pairs (assigning smaller batches to small splits so they receive sufficient gradient steps), combining dataset-specific sequence binning with two-pass GradCache~\cite{gao2021gradcache} to fit large batches in memory and custom Pallas FlashAttention-2 backward kernels to speed up vision-tower LoRA blocks by $2.3\times$ over dense attention (\cref{sec:hparams}).

\begin{figure*}[t]
\centering
\input{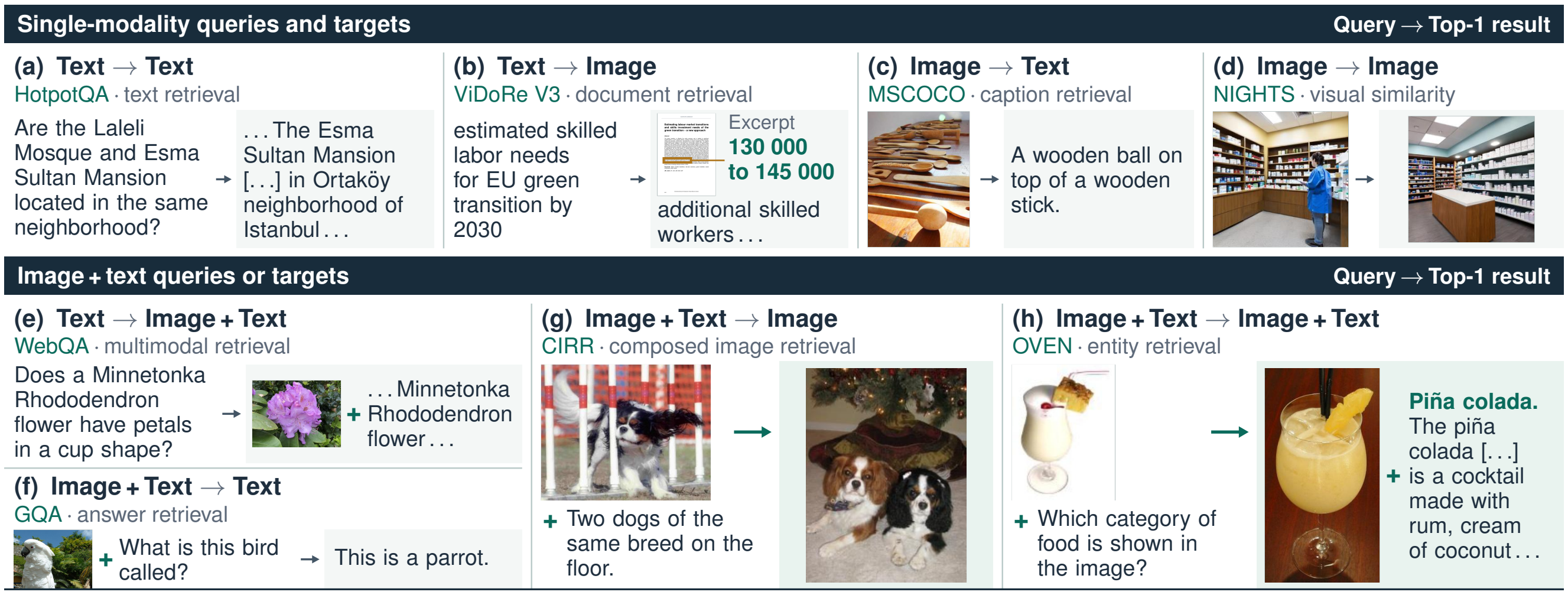}
\caption{\textbf{One encoder, eight retrieval formats.} Representative \method-2B queries and top-1 cosine-similarity matches (instructions omitted; selection rules and candidate pools: \cref{sec:qual}). Document pages are encoded as images; highlights and excerpts are for display only.}
\label{fig:formats}
\end{figure*}

\paragraph{Distillation.}
In stage~2, knowledge distillation aligns the student with a teacher's candidate similarity distribution, supervising both positive alignment and relative negative ranking. Teacher embeddings $\mathbf{t}$ for queries and positive targets are precomputed and cached offline (released with the records; \cref{sec:release}). For query $q_i$, let $\mathcal{K}_i$ index the in-batch paired targets that have cached teacher embeddings and are not masked by $\mathcal{D}_i$, with $t_i \in \mathcal{K}_i$ as the positive and $\mathcal{K}_i \setminus \{t_i\}$ as in-batch negatives (explicit negatives lack cached teacher embeddings and enter only \cref{eq:nce}). Over $k \in \mathcal{K}_i$, the teacher and student distributions are
\begin{equation*}
\begin{aligned}
p_t(k) &\propto
\exp\big(s(\mathbf{t}_{q_i},\mathbf{t}_{c_k})/\tau_t\big),\\
p_s(k) &\propto
\exp\big(s(q_i,c_k)/\tau\big),
\end{aligned}
\end{equation*}
using $\tau_t = 0.02$ and full-width student embeddings. Because standard KL scales negative-distribution gradients by $1 - p_t(t_i)$, a high-confidence teacher suppresses supervision among negatives. Following decoupled knowledge distillation~\cite{zhao2022dkd}, we separately match the binary positive-versus-rest probabilities $b(p) = (p(t_i), 1-p(t_i))$ and the re-normalized negative distribution $\hat p(k) = p(k)/(1-p(t_i))$ over $k \in \mathcal{K}_i \setminus \{t_i\}$ via the symmetric divergence
\begin{equation}
\begin{aligned}
\mathcal{L}_{\text{kd}}
&= \frac{1}{|\mathcal{R}|}
\sum_{i\in\mathcal{R}}
\big[D(p_t,p_s) + D(p_s,p_t)\big],\\
D(p,p')
&= \mathrm{KL}\big(b(p)\,\|\,b(p')\big)
 + \mathrm{KL}\big(\hat p\,\|\,\hat p'\big),
\end{aligned}
\label{eq:kd}
\end{equation}
where $\mathcal{R}$ indexes batch pairs whose query and positive target both carry cached teacher embeddings ($\mathcal{L}_{\text{kd}} = 0$ if $\mathcal{R} = \varnothing$). Stage~2 minimizes $\mathcal{L}_{\text{nce}} + \lambda\,\mathcal{L}_{\text{kd}}$ ($\lambda = 0.5$), learning one student temperature $\tau$ per task group (classification, document, text-only, and other).

\paragraph{Teachers.}
Stage~2 distills 75 of the 109 curated datasets from two open-weight teachers, Qwen3-VL-Embedding-8B~\cite{qwen3vlembedding} and WeMM-Embedding-9B~\cite{wemmembedding} (81.8 on \mmeb{} images in our evaluation), both ported to JAX and verified against their reference implementations. Each distilled dataset uses a single teacher: the 9B teacher for 24 datasets and the 8B teacher for the remaining 51, assigned based on teacher accuracy and empirical student gains per domain (\cref{sec:finalrecipe}). The remaining 34 datasets---including image-editing corpora, grounding sets, and VizWiz (where the 8B teacher trails our stage-1 checkpoint; \cref{tab:pertask})---use \cref{eq:nce} alone.

\paragraph{Implementation.}
We train all models in JAX/Flax on TPU~v5p. Training \method-2B takes roughly 40 hours on 32 chips, while offline teacher caching eliminates live teacher forward passes during stage~2 (\cref{sec:compute}).

\section{Model Capabilities}
\label{sec:experiments}

A single \method encoder serves all eight query--target formats (\cref{fig:formats}); below, we evaluate retrieval quality across both standard and held-out benchmarks.

\begin{figure*}[t]
\centering
\input{fig/capability}
\caption{\textbf{(a)} \mmeb image score using the first $k$ dimensions (dotted: full-width Qwen3-VL-Embedding-2B). \textbf{(b)} ViDoRe V2~\cite{mace2025vidorev2} (4 public sets; all or English queries) and V3~\cite{loison2026vidorev3} (8 public sets, English): nDCG@10; DOCCI~\cite{onoe2024docci}: Recall@1 (query language unspecified for Nova V3 and V2 scores spanning both columns). $^{\mathrm{m}}$MTEB~\cite{mtebresults}; $^{\mathrm{r}}$reported; $^{\mathrm{p}}$recomputed from public outputs; $^{\mathrm{u}}$undocumented image-query mode; unmarked: measured by us (\cref{sec:vidore3,sec:industry_full}).}
\label{fig:capability}
\end{figure*}

\subsection{Setup and development protocol}
\label{sec:setup}

We evaluate on \mmeb~\cite{meng2025vlm2vecv2}, covering 36 image tasks (10 classification, 10 VQA, 12 retrieval, and 4 grounding tasks; hit@1 over 1{,}000 candidates each) and 24 visual-document tasks (nDCG@5; \cref{sec:visdoc_eval}), using the evaluation codebase released with Qwen3-VL-Embedding~\cite{qwen3vlembedding} with each model in its native input template. This pipeline reproduces reported \mmeb image scores for WeMM-Embedding~\cite{wemmembedding} across three sizes and Qwen3-VL-Embedding across two within 0.07 points (\cref{sec:evaldetails}). We retain these pipeline scores for \mmeb, while standalone ViDoRe V2 and V3 evaluations use standard graded nDCG@10 (\cref{sec:industry_full}). Because \mmeb provides no validation split, we developed our recipe on \mmeb and held out ViDoRe V3 and MIEB entirely to evaluate out-of-benchmark generalization. Paired standard errors are computed across tasks on \mmeb and via paired bootstrap resampling over queries on ViDoRe V3 and MIEB; we treat differences below roughly 0.3 points as within noise.

\subsection{Performance across model sizes}
\label{sec:mainresults}

\method-2B scores 79.1 on image tasks and 80.5 on visual documents, exceeding the strongest prior fully open 2B model, VLM2Vec-V2, by 14 and 11 points (\cref{tab:main}). Against open-weight industry models, \method-2B trails WeMM-Embedding-2B by 0.6 points and leads Qwen3-VL-Embedding-2B by 4.1 on images (with comparable gaps on the 20 shared in-distribution tasks alone; \cref{sec:pertask}), while our 4B and 9B models stay within 0.8 points of WeMM-Embedding. On grounding, \method-9B averages 97.6 and \method-2B 97.5, outperforming both WeMM-Embedding-9B and Ovis-VL-Embedding-9B (95.5). Even after stage~1 alone, \method-2B reaches \sonetwoimg{} on images and \sonetwovd{} on VisDoc (comparable to WeMM-Embedding-2B's reported 77.7 and 78.9~\cite{wemmembedding}), while \method-0.8B matches Qwen3-VL-Embedding-2B on images (74.9 vs.\ 75.0) and trails by 0.7 on VisDoc.

\paragraph{Industry models.}\label{sec:industry}

On ViDoRe V2 (part of \mmeb VisDoc), \method-9B leads MTEB's re-evaluation of Gemini Embedding 2 by \ivtwoNineGemAll{} points across all queries and \ivtwoNineGemEn{} on English, whereas \method-2B trails it by 0.8 overall and 0.1 on English; Qwen3-VL-Embedding remains ahead at both scales (\cref{fig:capability}b). \crossmodaltext{}

\subsection{Compact embeddings}
\label{sec:sizes}

Using only the first 64 of its 2{,}048 dimensions (\cref{fig:capability}a), \method-2B scores \mrloursa{} on images---0.9 above WeMM-Embedding-2B (\mrlwemma), 8.4 above Qwen3-VL-Embedding-2B (\mrlqwena) at 64D, and matching full-width Qwen3-VL-Embedding-2B (\mrlqwenf)---while trailing WeMM-Embedding-2B by 0.5 to 0.7 points from 256D upward. On \mmeb VisDoc, both models score \mrlvdoursc{} at 256D, whereas \method-2B leads by 6.9 nDCG@5 points at 64D (\mrlvdoursa{} vs.\ \mrlvdwemma{}), cutting index storage by $32\times$ at identical encoding cost.

\begin{table}[b]
\centering\small
\caption{MIEB across 18 tasks (\cref{tab:mieb,tab:eg2}). Comp.: compositionality; Vis.\ QA: vision-centric QA; Vis.\ STS: visual semantic similarity of rendered sentences. Scores: main metric $\times$ 100 (unweighted mean; bold: best per size group).}
\label{tab:mieb_main}
\footnotesize\setlength{\tabcolsep}{3.5pt}
\begin{tabular}{@{}lcccc@{}}
\toprule
Model & \shortstack{Comp.\\(7)} & \shortstack{Vis.\ QA\\(6)} & \shortstack{Vis.\ STS\\(5)} & \shortstack{Mean\\(18)} \\
\midrule
EmbeddingGemma 2 (0.4B) & \textbf{45.83} & 49.83 & \textbf{78.94} & 56.36 \\
\rowcolor{oeRedTint}\method-0.8B & 40.75 & \textbf{67.75} & 78.00 & \textbf{60.10} \\
\midrule
WeMM-Embedding-2B & 46.13 & 72.35 & \textbf{81.36} & \textbf{64.66} \\
Qwen3-VL-Embedding-2B & \textbf{47.40} & 71.69 & 79.30 & 64.36 \\
\rowcolor{oeRedTint}\method-2B & 43.36 & \textbf{74.12} & 79.75 & 63.72 \\
\bottomrule
\end{tabular}

\end{table}

\begin{table*}[t]
\centering\small
\caption{Controlled training studies (points; paired SE in parentheses, \cref{sec:setup}). \textbf{(a)} Curated vs.\ 30-dataset reference mixture (\cref{sec:public}) under an identical \method-2B stage-1 recipe and 26.1M-pair budget. \textbf{(b)} Vision-tower LoRA ($\alpha/r{=}1/32$) vs.\ freezing across stages and vs.\ full fine-tuning (FT) in stage~1. \textbf{(c)} Cumulative 2B recipe additions; row~2 retains row~1's page negatives (\cref{sec:visdoc}). \textbf{(d)} Stage-2 distillation vs.\ matched undistilled controls (\cref{fig:recipe}).}
\label{tab:study}
\renewcommand{\arraystretch}{1.02}
\footnotesize\setlength{\tabcolsep}{3.5pt}
{\small\textbf{(a) Curated mixture vs.\ benchmark reference} \normalfont\footnotesize(2B stage~1, 26.1M pairs)}\\[-4pt]
\begin{minipage}[t]{0.575\textwidth}
\spreadtabular{lcccc}{5}{%
\toprule
Training data & Chip-hours & Image & VisDoc & ViDoRe V3 \\
\midrule
30-dataset reference mixture & 851 & 65.29 & 74.4 & 46.3 \\
\rowcolor{oeRedTint}\method mixture & 780 & 77.34 & 78.2 & 52.8 \\
\midrule
\method $-$ reference & & \textbf{\boldmath$+$12.05} & \textbf{\boldmath$+$3.81} & \textbf{\boldmath$+$6.52} \\
 & & (2.45) & (0.51) & (0.45) \\
\bottomrule}

\end{minipage}\hfill
\begin{minipage}[t]{0.395\textwidth}
\begin{tabular*}{\linewidth}[t]{l@{\extracolsep{\fill}}cc}
\toprule
Image tasks & Tasks & Image gain \\
\midrule
MMEB training set in both & 20 & $+$3.31 (0.70) \\
Our same-source data added & 13 & $+$26.14 (4.35) \\
No same-source data & 3 & $+$9.27 \\
\bottomrule
\end{tabular*}

\end{minipage}\par\vspace{7pt}
\begin{minipage}[t]{0.42\textwidth}
\centering
{\small\textbf{(b) Vision-tower adaptation} \normalfont\footnotesize(2B final)}\\[-4pt]
\begin{tabular*}{\linewidth}[t]{l@{\extracolsep{\fill}}cc}
\toprule
Comparison & Image & VisDoc \\
\midrule
LoRA $-$ frozen, stage 1 & $+$1.24 (0.31) & $+$0.37 (0.24) \\
LoRA $-$ frozen, stage 2 & $+$0.68 (0.28) & $+$0.34 (0.21) \\
Full FT $-$ LoRA, stage 1 & $-$0.58 (0.26) & $-$0.11 (0.29) \\
\bottomrule
\end{tabular*}

\end{minipage}\hfill
\begin{minipage}[t]{0.55\textwidth}
\centering
{\small\textbf{(c) Page negatives \& decoupled KL} \normalfont\footnotesize(2B ladder)}\\[-4pt]
\begin{tabular*}{\linewidth}[t]{l@{\extracolsep{\fill}}ccc}
\toprule
Comparison & Image & VisDoc & ViDoRe V3 \\
\midrule
Negatives: with vs.\ without & $+$0.01 (0.12) & $+$0.41 (0.31) & $+$0.49 (0.27) \\
Decoupled vs.\ standard KL & $+$0.11 (0.13) & $+$0.60 (0.26) & $+$1.52 (0.24) \\
\bottomrule
\end{tabular*}

\end{minipage}\par\vspace{7pt}
{\small\textbf{(d) Effect of stage-2 distillation across model sizes} \normalfont\footnotesize(0.8B--9B final recipe)}\\[3pt]
\begingroup\small\renewcommand{\arraystretch}{1.0}
\setlength{\tdw}{\dimexpr(\linewidth-2\tabcolsep-22pt-64pt)/8\relax}
\begin{tabular}{@{\hspace{\tabcolsep}}>{\raggedright\arraybackslash}p{22pt}@{}p{16pt}@{}C{\tdw}@{}C{\tdw}@{}p{16pt}@{}C{\tdw}@{}C{\tdw}@{}p{16pt}@{}C{\tdw}@{}C{\tdw}@{}p{16pt}@{}C{\tdw}@{}C{\tdw}@{}p{\tabcolsep}@{}}
\toprule
& & \multicolumn{2}{@{}c@{}}{\cellcolor{oeBand}Stage 1} & & \multicolumn{2}{@{}c@{}}{\cellcolor{oeBand}Stage 2 without distillation} & & \multicolumn{2}{@{}c@{}}{\cellcolor{oeBand}Final model} & & \multicolumn{2}{@{}c@{}}{\cellcolor{oeBand}Final $-$ no distillation} & \\
\textbf{Size} & & \cellcolor{oeBand}Image & \cellcolor{oeBand}VisDoc & & \cellcolor{oeBand}Image & \cellcolor{oeBand}VisDoc & & \cellcolor{oeBand}Image & \cellcolor{oeBand}VisDoc & & \cellcolor{oeBand}Image & \cellcolor{oeBand}VisDoc & \\
\midrule
0.8B & & 73.17 & 75.9 & & 72.36 & 75.9 & & 74.93 & 78.5 & & $+$2.58 & $+$2.63 & \\
2B & & 77.34 & 78.2 & & 76.72 & 78.0 & & 79.07 & 80.5 & & $+$2.35 & $+$2.49 & \\
4B & & 78.74 & 79.1 & & 78.31 & 78.8 & & 80.46 & 81.6 & & $+$2.16 & $+$2.82 & \\
9B & & 79.67 & 80.1 & & 79.26 & 79.8 & & 81.05 & 82.4 & & $+$1.79 & $+$2.58 & \\
\bottomrule
\end{tabular}\endgroup

\end{table*}

\subsection{Beyond the development benchmark}
\label{sec:beyond}

\vidoremain{}

\miebmain{}

\section{Understanding the Training Recipe}
\label{sec:finish}\label{sec:ingredients}

Each panel of \cref{tab:study} isolates a single design choice; because panels use different base recipes and pair budgets, deltas across panels are neither additive nor directly comparable.

\subsection{What does the curated mixture contribute?}
\label{sec:data_study}

Removing the same-source training sets built for the 13 uncovered OOD image tasks from both stages of the final 2B recipe lowers the image score by 7.36 points after stage~1 and 4.46 after stage~2 (\cref{tab:abl_stage1,tab:abl_finish}), concentrated almost entirely on those 13 tasks.

\Cref{tab:study}a compares our curated mixture against a 30-dataset benchmark reference (the 20 in-distribution \mmeb{} image sets plus ten VisRAG and ColPali document sets; \cref{sec:public}) in \method-2B stage~1 under an identical backbone, recipe, and 26.1M-pair budget. The curated mixture gains 12.1 points on images, 3.8 on VisDoc, and 6.5 on ViDoRe V3. Most of the image gain (78\%) stems from the 13 tasks with added same-source data ($+$26.14; not zero-shot), complemented by clear gains on the 20 shared in-distribution tasks ($+$3.31) and the three zero-shot tasks lacking same-source data in either mixture ($+$9.27).

\paragraph{Web pool, pair budget, and batching.}

At 2B, web-pool gains depend on the stage-1 budget and vanish after stage~2, and doubling stage-1 pairs in the final recipe adds no post-stage-2 gain. Conversely, small datasets need enough gradient steps, not just pairs: halving batch size to double updates at fixed pairs raises HatefulMemes and ScienceQA by 5.0 and 3.7 points (\cref{sec:abl_stage1}).

\subsection{How should the vision tower be adapted?}
\label{sec:vision_study}

Lightweight vision-tower LoRA adapters outperform both freezing and full fine-tuning in the final 2B recipe (\cref{tab:study}b). Relative to a frozen tower, LoRA ($\alpha/r = 1/32$) adds 1.24 image points after stage~1 and 0.68 after stage~2, alongside 0.37 and 0.34 points on VisDoc. Against full fine-tuning at the same stage-1 budget, LoRA leads by 0.58 points on images and matches on VisDoc ($+$0.11, SE 0.29). Adapter scaling is critical: in 8.2M-pair stage-1 sweeps, $\alpha/r = 1/32$ gains 0.79 points over a frozen tower, whereas using the language model's scale ($\alpha/r = 1$) yields no gain (\cref{sec:abl_stage1}). Swapping vision towers post hoc between \method-2B and WeMM-Embedding-2B benefits neither model (\cref{sec:swap}).

\subsection{What improves document retrieval?}
\label{sec:doc_study}

Explicit negative pages and decoupled distillation substantially improve document retrieval without hurting image accuracy. Across eight document datasets, each training pair is augmented with one hard-negative page where available (sampled from another page of the same document in three datasets, or from source-provided hard negatives in the five vdr-multilingual sets), raising VisDoc by 0.41 points and ViDoRe V3 by 0.49. Replacing standard KL with decoupled distillation adds another 0.60 and 1.52 points, respectively; across these two steps, the image score shifts by only $+$0.01 and $+$0.11 (\cref{tab:study}c).

\subsection{What does distillation add to the final recipe?}
\label{sec:distill_study}

Stage~2 adds 1.4 to 1.8 points on images and 2.2 to 2.6 on documents over undistilled stage~1 (\cref{tab:study}d, \cref{fig:recipe}). To isolate distillation from extra training steps and widened adapters, a matched control runs stage~2 with only the distillation loss disabled. Across all four model sizes, this undistilled control finishes 0.4 to 0.8 points below stage~1 on images and 0.0 to 0.3 below on documents, confirming that extra contrastive steps alone do not drive the improvement. Relative to this matched control, distillation adds 1.8 to 2.6 points on images and 2.5 to 2.8 on documents.

\paragraph{Gains on tasks without same-source data.}

Relative to the undistilled stage-2 controls, distillation adds 8.2 to 9.4 points across the four model sizes on ImageNet-A, ImageNet-R, and ObjectNet, compared with 1.2 to 2.0 points across the remaining 33 tasks. Without distillation, accuracy on these three tasks drops below stage~1 at every scale (from 72.5 to 70.4 at 2B), with ImageNet-A alone jumping from 47.0 without distillation to 68.7 with distillation at 2B. This suggests that teacher similarity distributions transfer fine-grained visual structure to out-of-distribution shifts lacking direct training supervision. However, despite its higher accuracy, the 9B teacher yields a 0.5-point weaker 2B student than the 8B teacher in initial runs, and distillation can transfer class biases, motivating per-domain assignment (\cref{sec:kdtransfer,sec:teachers}).

\section{Related Work}
\label{sec:related}

\paragraph{Vision-language embeddings.}
Dual encoders trained contrastively on web-scale image--text pairs~\cite{radford2021clip,zhai2023siglip} struggle with composed queries, long text, and document pages. Recent MLLM-based embedders instead pool representations from language-model hidden states: E5-V~\cite{jiang2024e5v} adapts MLLMs via prompting, VLM2Vec~\cite{jiang2025vlm2vec} fine-tunes across the MMEB suite, and subsequent works expand task and modality coverage~\cite{zhang2024gme,lin2025mmembed,liu2025lamra}, incorporate hard negatives and distillation~\cite{gu2025unime,gu2025unimev2,lan2025llave,thirukovalluru2025b3}, or add continual pre-training~\cite{chen2025moca}. Concurrently, AntEmbed~\cite{antembed2026} aligns direct and reasoning-enhanced embeddings via multi-positive training and cross-mode self-distillation (\cref{sec:industry_full}). Yet both proprietary APIs~\cite{geminiembedding2,seed16embedding} and leading open-weight models~\cite{qwen3vlembedding,wemmembedding,ovisembedding2026,nemotron35embed} keep their post-training data and full recipes closed, though Nemotron 3.5 discloses data sources and adaptation examples~\cite{nemotronembedrecipes}.

\paragraph{Openness, distillation, and contamination.}
Open-source releases---spanning training data, code, and weights---have accelerated progress in language models~\cite{groeneveld2024olmo}, dual encoders~\cite{cherti2023openclip,gadre2023datacomp}, VLMs~\cite{deitke2024molmo}, and text embedders~\cite{nussbaum2025nomic}. Among MLLM embedders, MegaPairs~\cite{zhou2025megapairs} and mmE5~\cite{chen2025mme5} release synthetic data, while VLM2Vec-V2~\cite{meng2025vlm2vecv2} and UniME-V2~\cite{gu2025unimev2} provide full post-training pipelines but substantially trail frontier models (\cref{tab:main}). To close this gap, we combine curated public data with decoupled distillation~\cite{hinton2015distilling,zhao2022dkd} over in-batch similarity relations~\cite{park2019rkd,tung2019spkd}. Because stronger teachers do not always produce stronger students~\cite{cho2019efficacy,mirzadeh2020teacher,stanton2021does}, we assign teachers per domain and cache their embeddings offline~\cite{vasu2024mobileclip}. Finally, following contamination audits in LLMs~\cite{sainz2023contamination} and CLIP~\cite{mayilvahanan2024clip}, we audit and filter train--test overlap across benchmarks (\cref{sec:contamoverlap}).

\section{Limitations and Conclusion}
\label{sec:conclusion}

\paragraph{Limitations.}
Stage~2 distills from open-weight teachers (Qwen3-VL-Embedding-8B and WeMM-Embedding-9B) whose post-training data remain closed. In addition, \method{} currently encodes text, images, and document pages rather than video or audio, and trails on MIEB compositionality; our curated mixture includes no synthetic text-perturbed negatives.

\paragraph{Conclusion.}
We present \method{}, a family of 0.8B--9B multimodal embedding models with fully open post-training. At 2B--9B, it matches or approaches leading industry models on \mmeb{} and substantially outperforms prior fully open models. \method-9B also surpasses public benchmark results for three commercial APIs (Gemini Embedding 2, \mbox{Amazon} Nova, and Voyage Multimodal 3.5) on DOCCI and \mbox{ViDoRe~V3}. Controlled studies show that broader task coverage and lightweight vision-tower adaptation improve image retrieval, while explicit negative pages and decoupled distillation strengthen document retrieval. We release our training data, code, weights, and cached teacher embeddings to support reproducible research on multimodal embeddings.

\section*{Acknowledgments}
We acknowledge computational support from the TPU Research Cloud (TRC) program and the Google TPU Builder Award.
We used Claude for coding assistance and ChatGPT for language polishing suggestions during manuscript preparation.
The authors take full responsibility for all code, experiments, analyses, and scientific claims in this paper.

{
    \small
    \setlength{\bibsep}{1.5pt}
    \bibliographystyle{ieeenat_fullname}
    \bibliography{main}
}

\clearpage
\onecolumn
\raggedbottom

\makeatletter
\setlength{\@fptop}{0pt}
\setlength{\@fpsep}{12pt}
\setlength{\@fpbot}{0pt plus 1fil}
\makeatother

\appendix
\pdfbookmark[0]{Appendix}{appendix}
\setcounter{table}{0}
\setcounter{figure}{0}
\setcounter{equation}{0}
\renewcommand{\thetable}{S\arabic{table}}
\renewcommand{\thefigure}{S\arabic{figure}}
\renewcommand{\theequation}{S\arabic{equation}}
\renewcommand{\theHtable}{S\arabic{table}}
\renewcommand{\theHfigure}{S\arabic{figure}}
\renewcommand{\theHequation}{S\arabic{equation}}

\let\origsection\section
\renewcommand{\section}{\FloatBarrier\origsection}

\begin{center}
{\Large\bfseries Appendix}\\[0.8em]
\end{center}

\noindent\textbf{Overview.} \Cref{sec:evaldetails,sec:pertask,sec:external} detail our evaluation protocol, complete \mmeb results, and additional benchmarks. \Cref{sec:abl_stage1,sec:avg,sec:visdoc,sec:furtheranalyses,sec:qual} present training ablations, further analyses, and qualitative retrieval examples. \Cref{sec:hparams,sec:datasets,sec:contamoverlap,sec:release} document final training configurations, dataset composition, train--test overlap checks, and release details. Figures and tables here are prefixed with ``S''; unprefixed numbers refer to the main paper.
\vspace{0.6em}

\section{Evaluation protocol}
\label{sec:evaldetails}

We build on the \mmeb evaluation codebase released with Qwen3-VL-Embedding~\cite{qwen3vlembedding}, retaining its native prompt path for that model family. To match the training format shared by \method and WeMM-Embedding, we modify the input path in four respects: (i)~placing the task instruction in the user turn after the image (without a trailing period) rather than in a system turn; (ii)~omitting the generation prompt so the pooled end token immediately follows the input; (iii)~resizing images within WeMM-Embedding's pixel bounds ($65{,}536$ to $8{,}388{,}608$ pixels, up to $8{,}192$ visual tokens) rather than $4{,}096$ to $1{,}843{,}200$; and (iv)~resetting cached rotary position offsets before each forward pass so text-only batches do not inherit offsets from preceding image batches. We also retain candidate-side instructions for text-to-image retrieval and grounding matching, which the unpatched codebase drops.

With these adjustments, evaluation inputs match the training format token for token: WeMM-Embedding-2B, -4B, and -9B score 79.70, 80.83, and 81.80 (vs.\ reported 79.63, 80.84, and 81.87), while Qwen3-VL-Embedding-2B and -8B score 74.98 and 80.13 on the native path (vs.\ reported 75.0 and 80.1). Evaluated under its documented format and pixel bounds, Ovis-VL-Embedding-2B scores 78.45 versus its reported 80.62, trailing or matching self-reported values on 35 of 36 tasks and indicating protocol differences. Embeddings are $\ell_2$-normalized full-width vectors ranked by cosine similarity.

\paragraph{Image budget.} Step~(iii) allows up to $8{,}192$ visual tokens per image at evaluation, whereas our models are trained with budgets of $1{,}024$ tokens for natural images and charts and $1{,}280$ for document pages. Capping evaluation images at these training budgets changes overall \mmeb scores by $<\!0.1$ points ($-0.06$ on a preliminary \method-2B run and $-0.09$ on WeMM-Embedding-2B), shifting their relative gap by only $0.03$ points.

\paragraph{Graded relevance.} Iterating over relevant pages as an unordered set while reading grades in qrel order can permute grades on multi-grade queries in three of the 24 visual-document tasks. Recomputing exact graded nDCG@5 from cached rankings shifts the 24-task mean by at most $+0.035$ points across \method-2B, WeMM-Embedding-2B, and Qwen3-VL-Embedding-2B without altering model rankings. For direct comparability, our \mmeb tables retain codebase scores, whereas standalone ViDoRe V2 and V3 evaluations use exact graded nDCG@10 (\cref{sec:external}).

\section{Complete results on \mmeb}
\label{sec:pertask}

\Cref{tab:main_full} expands \cref{tab:main} with additional baselines, \cref{tab:pertask} reports per-task image scores at the end of stage~1 and for the final models, and \cref{fig:gap} plots per-task differences against WeMM-Embedding at 2B and 9B.

Grouped by training-data coverage, \method-2B scores \idfinal{} on the 20 tasks with an \mmeb training split and \oodfinal{} on the 13 out-of-distribution (OOD) tasks supplemented with same-source data (vs.\ \idwemm{} and \oodwemm{} for WeMM-Embedding-2B, and \idqwen{} and \oodqwen{} for Qwen3-VL-Embedding-2B). \method-2B leads Qwen3-VL-Embedding-2B on both groups (\idqd{} and \oodqd{} points), while trailing WeMM-Embedding-2B more on the 13 OOD tasks (\oodwd{} vs.\ \idwd{}). On the three OOD tasks without same-source data, \method-2B scores \zsfinal{}, behind Qwen3-VL-Embedding-2B (\zsqwen{}) and WeMM-Embedding-2B (\zswemm{}).

\begin{table*}[!t]
\centering\small
\caption{Expanded \mmeb results complementing \cref{tab:main}, including SQA-dedup image means computed on the 695 uncontaminated ScienceQA test items (\cref{sec:contam_examples}).
$^\dagger$Reported scores (GME from leaderboard maintainers; others from model authors).
$^\ddagger$Evaluated under Ovis-VL-Embedding-2B's documented format and image bounds (\cref{sec:evaldetails}).
Only ByteDance's DME and Seed1.6-Embedding (an API model of undisclosed size; VisDoc mean uses its corrected public submission scores, \cref{sec:industry_full}) lack public weights. Other notations follow \cref{tab:main}.}
\label{tab:main_full}
\resizebox{\textwidth}{!}{\begin{tabular}{lllccccccc}
\toprule
\textbf{Model} & \textbf{Size} & \textbf{Open (D/C/W)} & \textbf{CLS} & \textbf{VQA} & \textbf{RET} & \textbf{GRD} & \textbf{Image} & \textbf{SQA-dedup} & \textbf{VisDoc} \\
\midrule
\rowcolor{oeBand}\multicolumn{10}{l}{\textcolor{oeSlate}{\textit{Under 1B parameters}}} \\
EmbeddingGemma 2~\cite{embeddinggemma2,embeddinggemma2report} & 0.4B & \xmark/\xmark/\cmark & 54.4 & 41.9 & 65.8 & 77.4 & 57.28 & -- & 67.8 \\
\rowcolor{oeRedTint}\textbf{\method{} (ours)} & 0.8B & \cmark/\cmark/\cmark & \textbf{67.9} & \textbf{74.2} & \textbf{74.2} & \textbf{96.5} & \textbf{74.93} & \textbf{75.15} & \textbf{78.5} \\
\midrule
\rowcolor{oeBand}\multicolumn{10}{l}{\textcolor{oeSlate}{\textit{About 2B parameters}}} \\
VLM2Vec-V2~\cite{meng2025vlm2vecv2}$^\S$ & 2B & \cmark/\cmark/\cmark & 62.9 & 56.4 & 69.6 & 77.1 & 64.92 & -- & 69.2 \\
Ovis-VL-Embedding~\cite{ovisembedding2026} & 2B & \xmark/\xmark/\cmark & \textbf{76.9} & \textbf{82.1} & 77.7 & 95.2 & \textbf{80.62} & -- & \textbf{80.5} \\
DME~\cite{dme2026} & 2B & \xmark/\xmark/\xmark & 68.6 & 76.2 & 75.6 & 94.3 & 75.91 & -- & 79.9 \\
Qwen3-VL-Embedding~\cite{qwen3vlembedding}$^\ast$ & 2B & \xmark/\xmark/\cmark & 70.3 & 74.4 & 74.8 & 88.8 & 74.98 & 74.80 & 79.2 \\
Ovis-VL-Embedding$^\ddagger$~\cite{ovisembedding2026}$^\ast$ & 2B & \xmark/\xmark/\cmark & 75.2 & 79.9 & 75.2 & 92.8 & 78.45 & 78.25 & 79.5 \\
WeMM-Embedding~\cite{wemmembedding}$^\ast$ & 2B & \xmark/\xmark/\cmark & 74.7 & 79.3 & \textbf{79.4} & 94.3 & 79.70 & \textbf{79.48} & 80.4 \\
\rowcolor{oeRedTint}\textbf{\method{} (ours)} & 2B & \cmark/\cmark/\cmark & 74.1 & 77.8 & 78.1 & \textbf{97.5} & 79.07 & 79.23 & \textbf{80.5} \\
\midrule
\rowcolor{oeBand}\multicolumn{10}{l}{\textcolor{oeSlate}{\textit{About 4B parameters}}} \\
WeMM-Embedding~\cite{wemmembedding}$^\ast$ & 4B & \xmark/\xmark/\cmark & \textbf{75.2} & \textbf{81.0} & \textbf{80.7} & 95.2 & \textbf{80.83} & \textbf{80.64} & \textbf{82.0} \\
\rowcolor{oeRedTint}\textbf{\method{} (ours)} & 4B & \cmark/\cmark/\cmark & 74.5 & 80.5 & 79.8 & \textbf{97.3} & 80.46 & 80.48 & 81.6 \\
\midrule
\rowcolor{oeBand}\multicolumn{10}{l}{\textcolor{oeSlate}{\textit{7B to 9B parameters}}} \\
GME~\cite{zhang2024gme} & 7B & \xmark/\xmark/\cmark & 57.6 & 34.6 & 71.2 & 59.5 & 55.93 & -- & -- \\
UniME-V2~\cite{gu2025unimev2} & 7B & \cmark/\cmark/\cmark & 65.6 & 68.7 & 73.1 & 90.9 & 71.77 & -- & 56.7 \\
Ops-MM-embedding-v1~\cite{opsmm2025} & 7B & \xmark/\xmark/\cmark & 69.7 & 69.6 & 73.1 & 87.2 & 72.72 & -- & 70.3 \\
RzenEmbed-v2~\cite{jian2025rzenembed} & 7B & \xmark/\xmark/\cmark & 70.6 & 71.7 & 78.5 & 92.1 & 75.92 & -- & 77.1 \\
Ovis-VL-Embedding$^\dagger$~\cite{ovisembedding2026} & 9B & \xmark/\xmark/\cmark & \textbf{80.1} & \textbf{86.7} & 81.0 & 95.5 & \textbf{83.96} & -- & 83.1 \\
DME~\cite{dme2026} & 9B & \xmark/\xmark/\xmark & 74.5 & 80.9 & 78.2 & 94.6 & 79.76 & -- & 82.0 \\
Qwen3-VL-Embedding~\cite{qwen3vlembedding}$^\ast$ & 8B & \xmark/\xmark/\cmark & 74.2 & 81.3 & 80.1 & 92.2 & 80.13 & 79.94 & 82.5 \\
WeMM-Embedding~\cite{wemmembedding}$^\ast$ & 9B & \xmark/\xmark/\cmark & 76.3 & 82.1 & \textbf{81.6} & 95.5 & 81.80 & \textbf{81.60} & \textbf{83.2} \\
\rowcolor{oeRedTint}\textbf{\method{} (ours)} & 9B & \cmark/\cmark/\cmark & 75.7 & 81.0 & 80.1 & \textbf{97.6} & 81.05 & 81.04 & 82.4 \\
\midrule
\rowcolor{oeBand}\multicolumn{10}{l}{\textcolor{oeSlate}{\textit{Size not disclosed (API)}}} \\
Seed1.6-Embedding~\cite{seed16embedding} & Undisclosed & \xmark/\xmark/\xmark & 75.1 & 74.9 & 79.3 & 89.1 & 77.99 & -- & 82.4 \\
\bottomrule
\end{tabular}
}
\end{table*}

\renewcommand{\floatpagefraction}{0.8}

\begin{table}[p]
\centering\small
\caption{Per-task hit@1 on the 36 \mmeb image tasks under our protocol
(\cref{sec:evaldetails}).
Split: ID, tasks with an \mmeb training split;
OOD$^\dagger$, OOD tasks covered by same-source training data
(\cref{sec:data});
OOD$^\ast$, OOD tasks with newly added training data from related
external sources but no same-source training data (\cref{tab:newdata});
OOD, remaining tasks without same-source training data.
The OOD (3) group comprises ImageNet-A, ImageNet-R, and ObjectNet.
Stage~1 denotes the final model's stage-1 checkpoint.}
\label{tab:pertask}
\resizebox{\linewidth}{!}{\begin{tabular}{@{}lllcccccc@{}}
\toprule
Cat. & Task & Split & Qwen3-VL-2B & WeMM-2B & Qwen3-VL-8B & WeMM-9B & Ours, stage 1 & Ours, final \\
\midrule
CLS & ImageNet-1K & ID & 77.7 & 86.5 & 82.0 & 86.1 & 83.3 & 84.0 \\
 & N24News & ID & 70.8 & 80.3 & 80.7 & 82.5 & 78.8 & 80.7 \\
 & HatefulMemes & ID & 65.7 & 70.8 & 77.3 & 77.6 & 67.5 & 69.9 \\
 & VOC2007 & ID & 92.4 & 95.2 & 93.4 & 95.5 & 96.1 & 95.8 \\
 & SUN397 & ID & 81.7 & 83.0 & 82.6 & 83.2 & 82.6 & 83.9 \\
 & Place365 & OOD$^\dagger$ & 45.1 & 52.5 & 47.7 & 52.3 & 54.2 & 53.9 \\
 & ImageNet-A & OOD & 71.7 & 64.3 & 77.3 & 67.3 & 51.6 & 68.7 \\
 & ImageNet-R & OOD & 93.7 & 92.3 & 93.8 & 92.6 & 86.1 & 89.8 \\
 & ObjectNet & OOD$^\ast$ & 79.7 & 87.3 & 80.0 & 89.2 & 79.9 & 80.9 \\
 & Country211 & OOD$^\dagger$ & 24.4 & 34.4 & 27.3 & 36.2 & 31.3 & 33.0 \\
\midrule
VQA & OK-VQA & ID & 66.2 & 72.0 & 78.2 & 76.6 & 67.8 & 71.8 \\
 & A-OKVQA & ID & 61.6 & 63.0 & 73.1 & 66.3 & 60.7 & 61.5 \\
 & DocVQA & ID & 94.9 & 95.5 & 96.2 & 97.3 & 95.8 & 95.5 \\
 & InfographicsVQA & ID & 76.7 & 83.6 & 88.6 & 90.7 & 82.6 & 84.4 \\
 & ChartQA & ID & 65.6 & 75.5 & 74.7 & 80.9 & 73.2 & 72.9 \\
 & Visual7W & ID & 64.2 & 68.4 & 70.7 & 69.6 & 65.4 & 70.2 \\
 & ScienceQA & OOD$^\dagger$ & 73.8 & 80.2 & 81.5 & 81.7 & 65.6 & 66.2 \\
 & VizWiz & OOD$^\dagger$ & 61.9 & 67.4 & 64.3 & 68.7 & 71.5 & 71.0 \\
 & GQA & OOD$^\dagger$ & 88.2 & 94.8 & 92.7 & 95.6 & 93.9 & 93.2 \\
 & TextVQA & OOD$^\dagger$ & 90.4 & 92.6 & 92.8 & 93.7 & 90.6 & 91.5 \\
\midrule
RET & VisDial & ID & 81.5 & 88.5 & 87.6 & 91.3 & 87.5 & 88.3 \\
 & CIRR & ID & 65.3 & 71.1 & 74.7 & 74.8 & 67.5 & 70.4 \\
 & VisualNews\_t2i & ID & 72.7 & 81.7 & 81.3 & 84.5 & 75.5 & 77.6 \\
 & VisualNews\_i2t & ID & 75.5 & 84.1 & 85.3 & 86.3 & 79.5 & 80.6 \\
 & MSCOCO\_t2i & ID & 77.9 & 80.7 & 81.2 & 82.3 & 78.3 & 81.0 \\
 & MSCOCO\_i2t & ID & 74.7 & 76.5 & 78.8 & 78.9 & 74.2 & 77.0 \\
 & NIGHTS & ID & 69.3 & 71.2 & 72.7 & 72.3 & 70.6 & 70.6 \\
 & WebQA & ID & 89.8 & 91.7 & 91.6 & 92.1 & 90.2 & 90.7 \\
 & FashionIQ & OOD$^\dagger$ & 38.3 & 47.6 & 44.3 & 49.4 & 42.8 & 44.6 \\
 & Wiki-SS-NQ & OOD$^\dagger$ & 83.5 & 87.9 & 88.1 & 90.8 & 82.2 & 85.5 \\
 & OVEN & OOD$^\dagger$ & 76.7 & 77.4 & 79.0 & 79.8 & 76.7 & 76.3 \\
 & EDIS & OOD$^\dagger$ & 92.6 & 94.0 & 96.4 & 96.7 & 93.3 & 95.1 \\
\midrule
GRD & MSCOCO & ID & 81.7 & 89.1 & 86.4 & 91.3 & 95.1 & 96.3 \\
 & RefCOCO & OOD$^\dagger$ & 96.2 & 96.1 & 95.7 & 96.8 & 98.7 & 98.9 \\
 & RefCOCO-Matching & OOD$^\dagger$ & 83.4 & 93.1 & 91.1 & 94.5 & 94.8 & 95.6 \\
 & Visual7W-Pointing & OOD$^\dagger$ & 93.9 & 98.8 & 95.7 & 99.4 & 99.0 & 99.2 \\
\midrule
 & ID (20) & & 75.30 & 80.42 & 81.86 & 83.01 & 78.61 & 80.16 \\
 & OOD$^\dagger$ (13) & & 72.95 & 78.22 & 76.66 & 79.66 & 76.51 & 77.23 \\
 & OOD (3) & & 81.70 & 81.30 & 83.70 & 83.03 & 72.53 & 79.80 \\
 & Overall & & 74.98 & 79.70 & 80.13 & 81.80 & 77.34 & 79.07 \\
\bottomrule
\end{tabular}
}
\end{table}

\begin{figure*}[p]
\centering
\begin{tikzpicture}
\begin{axis}[
  oe base,
  scale only axis, width=0.93\textwidth, height=0.058\textwidth,
  enlargelimits=false, axis on top, clip=false,
  xmin=-0.5, xmax=35.5, ymin=-0.5, ymax=1.5, y dir=reverse,
  xtick={0,...,35}, xticklabels/.expand once={\gapmaplabels},
  x tick label style={rotate=55, anchor=east, font=\fontsize{6.2}{6.8}\selectfont, text=oeInk},
  xtick style={draw=none}, axis x line=bottom, axis y line=left,
  ytick={0,1}, yticklabels={2B, 9B}, y tick label style={font=\scriptsize}, ytick style={draw=none},
  colormap={gap}{rgb255(0cm)=(209,54,43); rgb255(1cm)=(255,255,255); rgb255(2cm)=(47,93,158)},
  point meta min=-15, point meta max=15,
  colorbar horizontal, colorbar style={at={(0.995,1.30)}, anchor=north east, width=0.17\textwidth, height=0.012\textwidth,
    xtick={-15,0,15}, xticklabels={$-15$,0,$+15$}, xticklabel pos=upper, tick label style={font=\fontsize{6.2}{6.8}\selectfont},
    xlabel={}, tickwidth=0.5pt, separate axis lines=false},
]
\addplot[matrix plot*, mesh/cols=36, mesh/rows=2, point meta=explicit, mesh/ordering=x varies,
  ]
  table[x=i, y=r, meta=d] {fig/data/gapmap.dat};
\input{fig/data/gapmap_nodes}
\end{axis}
\end{tikzpicture}
\caption{Per-task hit@1 difference between \method and same-size WeMM-Embedding (2B and 9B) under our protocol, sorted by the 2B gap. Blue: \method ahead; red: behind (clipped at $\pm15$; labels colored by category: \textcolor{catCLS}{classification}, \textcolor{catVQA}{VQA}, \textcolor{catRET}{retrieval}, \textcolor{catGRD}{grounding}). The 36-task mean gap is $\gapmeantwo$ at 2B and $\gapmeannine$ at 9B ($\gapsqatwo$ and $\gapsqanine$ on ScienceQA alone).}
\label{fig:gap}
\end{figure*}

\subsection{Visual-document tasks}
\label{sec:visdoc_eval}

We evaluate the 24 \mmeb visual-document tasks (nDCG@5) under the protocol of \cref{sec:evaldetails} with a $9{,}216$-token sequence limit (accommodating up to $8{,}192$ visual tokens per page) and the official corrected splits (\texttt{ViDoSeek-page-fixed} and \texttt{MMLongBench-page-fixed}). WeMM-Embedding-2B scores 80.42 versus its reported 80.75 (within 2.1 points on every task), and \method-2B scores 80.48 (\cref{tab:visdoc}). Because visual-document evaluation encodes candidate pages without instruction text, the 17 document datasets added for our final models likewise omit candidate-side prompts during training.

\begin{table}[p]
\centering\small
\caption{\mmeb visual-document results (nDCG@5) evaluated under our protocol.}
\label{tab:visdoc}
\fitwidth{\normalsize\begin{tabular}{@{}llcc@{}}
\toprule
Group & Task & WeMM-2B & \method-2B \\
\midrule
ViDoRe-V1 & arxivqa & 92.5 & 89.6 \\
 & docvqa & 59.7 & 61.0 \\
 & infovqa & 91.5 & 90.8 \\
 & tabfquad & 95.1 & 95.6 \\
 & tatdqa & 73.3 & 75.0 \\
 & shiftproject & 87.8 & 86.6 \\
 & syn.\ artificial intelligence & 97.0 & 97.5 \\
 & syn.\ energy & 93.7 & 93.2 \\
 & syn.\ government reports & 94.2 & 94.5 \\
 & syn.\ healthcare industry & 98.8 & 95.9 \\
 & mean & 88.4 & 88.0 \\
\midrule
ViDoRe-V2 & esg reports (human) v2 & 63.9 & 63.7 \\
 & biomedical lectures v2 & 60.1 & 62.6 \\
 & economics reports v2 & 60.2 & 62.8 \\
 & esg reports v2 & 54.1 & 55.7 \\
 & mean & 59.6 & 61.2 \\
\midrule
VisRAG & ArxivQA & 88.9 & 87.8 \\
 & ChartQA & 87.7 & 88.3 \\
 & MP-DocVQA & 88.7 & 89.8 \\
 & SlideVQA & 96.5 & 96.1 \\
 & InfoVQA & 93.9 & 93.9 \\
 & PlotQA & 75.5 & 76.7 \\
 & mean & 88.6 & 88.8 \\
\midrule
OOD & ViDoSeek-page & 83.3 & 83.2 \\
 & ViDoSeek-doc & 83.4 & 83.7 \\
 & MMLongBench-page & 56.1 & 54.2 \\
 & MMLongBench-doc & 54.1 & 53.2 \\
 & mean & 69.2 & 68.6 \\
\midrule
 & VisDoc (24) & 80.42 & 80.48 \\
\bottomrule
\end{tabular}
}
\end{table}

\clearpage
\renewcommand{\floatpagefraction}{0.99}

\subsection{Embedding width}
\label{sec:mrl}

To evaluate shortened representations (\cref{fig:capability}a), we truncate cached test embeddings to their first $k$ dimensions and $\ell_2$-renormalize before ranking (\cref{tab:mrl}). At $k\!=\!64$, \method-2B retains \mrloursa{}/\mrloursf{} on images and \mrlvdoursa{}/\mrlvdoursf{} on documents, outperforming WeMM-Embedding-2B on both; for $k\!\ge\!256$, WeMM-Embedding-2B leads by 0.5--0.7 points on images while tying on documents, and stage~2 consistently adds 1.4--1.8 image points across widths.

\begin{table}[!htbp]
\centering\small
\caption{Performance of $\ell_2$-renormalized $k$-dimensional prefixes on the 36 \mmeb image tasks (hit@1) and 24 visual-document tasks (nDCG@5).}
\label{tab:mrl}
\begin{tabular}{@{}lccccccccc@{}}
\toprule
 & \multicolumn{6}{c}{Image tasks} & \multicolumn{3}{c}{Visual documents} \\
\cmidrule(lr){2-7}\cmidrule(l){8-10}
Dimensions & 64 & 128 & 256 & 512 & 1{,}024 & 2{,}048 & 64 & 256 & 2{,}048 \\
\midrule
\method-2B & \mrloursa{} & \mrloursb{} & \mrloursc{} & \mrloursd{} & \mrlourse{} & \mrloursf{} & \mrlvdoursa{} & \mrlvdoursc{} & \mrlvdoursf{} \\
\method-2B, end of stage 1 & \mrlsonea{} & \mrlsoneb{} & \mrlsonec{} & \mrlsoned{} & \mrlsonee{} & \mrlsonef{} & -- & -- & -- \\
WeMM-Embedding-2B & \mrlwemma{} & \mrlwemmb{} & \mrlwemmc{} & \mrlwemmd{} & \mrlwemme{} & \mrlwemmf{} & \mrlvdwemma{} & \mrlvdwemmc{} & \mrlvdwemmf{} \\
Qwen3-VL-Embedding-2B & \mrlqwena{} & \mrlqwenb{} & \mrlqwenc{} & \mrlqwend{} & \mrlqwene{} & \mrlqwenf{} & -- & -- & -- \\
\bottomrule
\end{tabular}
\end{table}

\renewcommand{\floatpagefraction}{0.99}

\section{Additional evaluations}
\label{sec:external}
\suppressfloats[t]

\subsection{ViDoRe V3}
\label{sec:vidore3}
\label{tab:vidore3_ladder}

ViDoRe V3~\cite{loison2026vidorev3} was held out entirely during model development. Following the setup of \cref{sec:visdoc_eval}, we evaluate its 8 public datasets with English queries (five English and three French document collections; \cref{tab:vidore3}) and report exact graded nDCG@10. Unlike the official 10-dataset leaderboard---which includes two private sets and native French queries---our setup tests cross-lingual English-to-French retrieval on the three French collections. Standard errors are estimated via dataset-stratified paired bootstrap over queries ($10{,}000$ resamples). No test query--page pair appears in training, although \dovvthreepages{} of the \dovvthreecorpus{} corpus pages occur paired with different questions in French training sets (\dovvthreerecords{} records; \cref{sec:doc_overlap}).

\begin{table*}[!t]
\centering\small
\caption{ViDoRe V3 graded nDCG@10 across the 8 public datasets (English queries), consolidating open-weight models (1B--9B, exact parameter counts in parentheses where applicable), our 2B stage-1 checkpoint, and commercial APIs. \textsuperscript{p}English-query scores recomputed from Mixedbread's per-query outputs~\cite{mixedbreadevals}; Amazon Nova Multimodal Embeddings reports an 8-dataset mean of $51.4$~\cite{twelvelabsmarengo} (per-dataset breakdown unavailable).}
\label{tab:vidore3}
\label{tab:vidore3_9b}
\label{tab:vidore3_nvidia}
\label{tab:vidore3_api}
\label{tab:vidore3_stage}
\resizebox{\textwidth}{!}{\begin{tabular}{@{}lrccccccccccc@{}}
\toprule
 & & \multicolumn{5}{c}{1B--2B open-weight models} & \multicolumn{4}{c}{8B--9B open-weight models} & \multicolumn{2}{c}{Commercial APIs} \\
\cmidrule(lr){3-7}\cmidrule(lr){8-11}\cmidrule(l){12-13}
Dataset & Queries & \begin{tabular}[b]{@{}c@{}}\method-2B\\(stage 1)\end{tabular} & \begin{tabular}[b]{@{}c@{}}\method-2B\\(2.21B)\end{tabular} & \begin{tabular}[b]{@{}c@{}}WeMM\\2B\end{tabular} & \begin{tabular}[b]{@{}c@{}}Qwen3-VL\\2B\end{tabular} & \begin{tabular}[b]{@{}c@{}}Nemotron\\1B (1.55B)\end{tabular} & \begin{tabular}[b]{@{}c@{}}\method-9B\\(8.39B)\end{tabular} & \begin{tabular}[b]{@{}c@{}}WeMM\\9B\end{tabular} & \begin{tabular}[b]{@{}c@{}}Qwen3-VL\\8B\end{tabular} & \begin{tabular}[b]{@{}c@{}}Nemotron\\8B (8.38B)\end{tabular} & \begin{tabular}[b]{@{}c@{}}Gemini\\Emb.\ 2\textsuperscript{p}\end{tabular} & \begin{tabular}[b]{@{}c@{}}Voyage\\MM 3.5\textsuperscript{p}\end{tabular} \\
\midrule
HR & 318 & 56.1 & 58.5 & 59.2 & 59.1 & 62.8 & 62.4 & 64.2 & 62.7 & 64.9 & 56.8 & 58.2 \\
finance (en) & 309 & 56.6 & 60.6 & 56.2 & 63.2 & 63.9 & 64.2 & 60.5 & 66.8 & 66.1 & 59.2 & 61.2 \\
industrial & 283 & 44.2 & 47.0 & 48.0 & 47.9 & 51.7 & 49.4 & 50.6 & 52.2 & 54.4 & 48.5 & 47.3 \\
pharmaceuticals & 364 & 61.7 & 65.0 & 62.4 & 64.5 & 65.9 & 67.3 & 67.0 & 67.9 & 68.5 & 63.4 & 64.4 \\
computer science & 215 & 70.1 & 73.9 & 73.9 & 74.6 & 76.4 & 76.3 & 75.5 & 77.0 & 77.4 & 73.9 & 73.7 \\
energy (fr) & 308 & 58.1 & 62.6 & 59.3 & 56.9 & 64.9 & 64.5 & 62.3 & 63.9 & 66.1 & 54.4 & 61.8 \\
physics (fr) & 302 & 44.9 & 47.9 & 47.3 & 46.9 & 47.5 & 50.4 & 49.2 & 49.5 & 50.1 & 45.2 & 46.6 \\
finance (fr) & 320 & 31.1 & 39.3 & 35.8 & 34.7 & 42.1 & 43.3 & 43.2 & 43.6 & 45.0 & 38.6 & 40.5 \\
\midrule
\textbf{mean of 8} & 2{,}419 & 52.8 & 56.9 & 55.3 & 56.0 & 59.4 & 59.7 & 59.1 & 60.4 & 61.6 & 55.0 & 56.7 \\
\textbf{English documents (5)} & 1{,}489 & 57.7 & 61.0 & 60.0 & 61.8 & 64.1 & 63.9 & 63.5 & 65.3 & 66.3 & 60.4 & 61.0 \\
\textbf{French documents (3)} & 930 & 44.7 & 49.9 & 47.5 & 46.1 & 51.5 & 52.7 & 51.6 & 52.3 & 53.8 & 46.1 & 49.6 \\
\bottomrule
\end{tabular}}
\end{table*}

\paragraph{2B comparisons and stage-2 gains.}
At 2B, \method-2B ($56.9$) leads WeMM-Embedding-2B ($55.3$) by $+1.6$ points (SE $0.35$) and Qwen3-VL-Embedding-2B ($56.0$) by $+0.9$ (SE $0.36$), driven by cross-lingual retrieval on the three French collections ($+2.5$, SE $0.60$, and $+3.8$, SE $0.62$). Relative to our stage-1 checkpoint ($52.8$), stage~2 adds $+4.0$ points overall (SE $0.30$; $+3.3$ on English and $+5.2$ on French documents, peaking at $+8.2$, SE $1.05$, on finance~(fr), vs.\ $+2.24$, SE $0.49$, on the 24 \mmeb VisDoc tasks). Along the 2B recipe ladder (\cref{tab:ladder}), explicit document negatives add $+0.49$ (SE $0.27$) and decoupled distillation adds $+1.52$ (SE $0.24$) on ViDoRe~V3, whereas switching the 14 English document sets to the 9B teacher shifts the 8-dataset mean by $-0.60$ (SE $0.22$; $-0.05$, SE $0.16$, in the final step).

\paragraph{The 9B group.}
Under identical settings, \method-9B, WeMM-Embedding-9B, and Qwen3-VL-Embedding-8B score $59.7$, $59.1$, and $60.4$: \method-9B leads WeMM-Embedding-9B by $+0.66$ points (SE $0.30$) and trails Qwen3-VL-Embedding-8B by $0.72$ (SE $0.31$). Scaling from 2B to 8B/9B improves 8-dataset means by $+2.9$, $+3.8$, and $+4.5$ points, respectively.

\paragraph{NVIDIA's Nemotron 3.5 Embed.}
We evaluate the 1B and 8B checkpoints under their official Transformers recipe (\texttt{query:}/\texttt{passage:} prefixes, longest edge $1{,}120$ pixels, mean pooling, and $\ell_2$-normalized full-width embeddings). \method-2B and -9B trail Nemotron-1B and -8B by $2.55$ (SE $0.37$) and $1.86$ points (SE $0.34$). Our 8-dataset means match NVIDIA's public MTEB outputs~\cite{mtebresultsnemotron} within $0.09$ points ($59.40$ and $61.49$); model-card averages ($58.02$ and $60.39$) additionally include two private sets and non-English queries.

\paragraph{API models.}
For commercial APIs, we compile public evaluations without new API calls. For Gemini Embedding 2 and Voyage Multimodal 3.5, we average English-query nDCG@10 across the 8 public datasets from Mixedbread's per-query outputs~\cite{mixedbreadevals} ($2{,}419$ queries under provider defaults; native-language queries on the same runs yield $56.0$ and $57.5$). For Amazon Nova Multimodal Embeddings, TwelveLabs~\cite{twelvelabsmarengo} reports an 8-dataset mean of $51.4$.

\subsection{MIEB}
\label{sec:mieb}

We evaluate 18 held-out tasks across three MIEB~\cite{xiao2025mieb} categories absent from \mmeb using \texttt{mteb} 2.26.31 and its pinned dataset revisions (\cref{tab:mieb}). Following \texttt{mteb}, we report each task's primary metric---accuracy, or Spearman correlation of cosine similarities for visual semantic similarity---with standard errors estimated via within-task paired bootstrap ($10{,}000$ resamples). On Winoground, all three 2B models score near or below the $16.7$ random-chance group score.

\begin{table}[!tbp]
\centering\small
\caption{Per-task MIEB results (main metric $\times$ 100) for \method-2B and two 2B reference models; score differences in points with paired bootstrap standard errors in parentheses.}
\label{tab:mieb}
\resizebox{\linewidth}{!}{\begin{tabular}{@{}lrccccc@{}}
\toprule
Task & Items & \method-2B & WeMM-2B & Qwen3-VL-2B & vs.\ WeMM-2B & vs.\ Qwen3-VL-2B \\
\midrule
\multicolumn{7}{@{}l}{\textit{Compositionality}} \\
ARO, COCO word order & 25{,}010 & 34.12 & 38.96 & 42.41 & $-$4.84 (0.38) & $-$8.29 (0.39) \\
ARO, Flickr30k word order & 5{,}000 & 34.22 & 42.48 & 45.92 & $-$8.26 (0.84) & $-$11.70 (0.88) \\
ARO, attribute binding & 28{,}748 & 63.96 & 69.16 & 69.78 & $-$5.19 (0.33) & $-$5.82 (0.35) \\
ARO, relations & 23{,}937 & 57.01 & 51.46 & 56.72 & $+$5.56 (0.41) & $+$0.29 (0.41) \\
SugarCrepe & 7{,}511 & 91.99 & 91.88 & 91.44 & $+$0.11 (0.33) & $+$0.55 (0.35) \\
Winoground & 400 & 9.00 & 15.50 & 11.00 & $-$6.50 (1.81) & $-$2.00 (1.66) \\
ImageCoDe & 2{,}302 & 13.25 & 13.47 & 14.51 & $-$0.22 (0.68) & $-$1.26 (0.75) \\
\textbf{mean of 7} & & 43.36 & 46.13 & 47.40 & $-$2.76 (0.32) & $-$4.03 (0.31) \\
\midrule
\multicolumn{7}{@{}l}{\textit{Vision-centric question answering}} \\
CV-Bench, count & 788 & 68.40 & 64.72 & 69.16 & $+$3.68 (1.40) & $-$0.76 (1.43) \\
CV-Bench, relation & 650 & 90.46 & 90.31 & 80.31 & $+$0.15 (1.10) & $+$10.15 (1.69) \\
CV-Bench, depth & 600 & 80.50 & 83.83 & 88.00 & $-$3.33 (1.86) & $-$7.50 (1.93) \\
CV-Bench, distance & 600 & 77.33 & 67.83 & 69.17 & $+$9.50 (2.05) & $+$8.17 (2.25) \\
BLINK, image + text to image & 402 & 72.39 & 76.87 & 69.90 & $-$4.48 (2.06) & $+$2.49 (2.28) \\
BLINK, image + text to text & 793 & 55.61 & 50.57 & 53.59 & $+$5.05 (1.85) & $+$2.02 (1.84) \\
\textbf{mean of 6} & & 74.12 & 72.35 & 71.69 & $+$1.76 (0.72) & $+$2.43 (0.79) \\
\midrule
\multicolumn{7}{@{}l}{\textit{Visual semantic similarity (rendered sentence pairs)}} \\
STS12 & 3{,}108 & 72.45 & 73.67 & 73.41 & $-$1.22 (0.53) & $-$0.96 (0.49) \\
STS13 & 1{,}500 & 81.60 & 83.72 & 79.48 & $-$2.11 (0.52) & $+$2.12 (0.54) \\
STS14 & 3{,}750 & 76.31 & 79.27 & 76.12 & $-$2.96 (0.48) & $+$0.20 (0.43) \\
STS15 & 3{,}000 & 86.16 & 86.43 & 85.54 & $-$0.27 (0.34) & $+$0.61 (0.30) \\
STS16 & 1{,}186 & 82.23 & 83.69 & 81.94 & $-$1.47 (0.72) & $+$0.29 (0.64) \\
\textbf{mean of 5} & & 79.75 & 81.36 & 79.30 & $-$1.61 (0.24) & $+$0.45 (0.22) \\
\midrule
\textbf{mean of all 18} & & 63.72 & 64.66 & 64.36 & $-$0.93 (0.28) & $-$0.63 (0.30) \\
\bottomrule
\end{tabular}}
\end{table}

\subsection{EmbeddingGemma 2 on ViDoRe V3 and MIEB}
\label{sec:eg2}

EmbeddingGemma~2~\cite{embeddinggemma2,embeddinggemma2report} is the sole external sub-1B baseline in \cref{tab:main} (0.44B excluding its audio encoder), where its \mmeb scores are self-reported. We evaluate it on the exact ViDoRe V3 and MIEB items of \cref{tab:vidore3,tab:mieb} via the EmbeddingGemma~2 wrapper in \texttt{mteb} 2.26.31 (bfloat16, 768 dimensions, per-task instructions with text preceding the image), reproducing Google's official \texttt{mteb} submissions within $0.44$ points across ten overlapping ViDoRe V1 and MIEB tasks. On ViDoRe V3, we allocate its maximum budget of $1{,}120$ visual tokens per page ($46.28$ at its $280$-token default), while \method-0.8B follows the exact pipeline of \method-2B.

\method-0.8B outperforms the smaller 0.44B EmbeddingGemma~2 by $7.2$ points on ViDoRe V3 across both English and French collections and by $3.7$ points on MIEB (\cref{tab:eg2}). Its MIEB gain stems from vision-centric QA ($+17.9$), where EmbeddingGemma~2 scores $45.2$--$53.7$ on CV-Bench depth, distance, and spatial-relation tasks, whereas EmbeddingGemma~2 leads on compositionality ($+5.1$) and visual semantic similarity ($+0.9$).

\begin{table}[!tbp]
\centering\small
\caption{EmbeddingGemma~2 (0.44B) versus \method-0.8B on ViDoRe V3 (8 public datasets, English queries) and MIEB (18 tasks), with \method-2B shown for reference. Difference: \method-0.8B minus EmbeddingGemma~2 in points, with paired bootstrap standard errors in parentheses.}
\label{tab:eg2}
\begin{tabular}{@{}lcccc@{}}
\toprule
 & EmbeddingGemma~2 & \method-0.8B & \method-2B & Difference \\
\midrule
\multicolumn{5}{@{}l}{\textit{ViDoRe V3, graded nDCG@10}} \\
mean of 8 & 46.96 & 54.15 & 56.85 & $+$7.20 (0.51) \\
English documents (5) & 51.57 & 58.76 & 61.01 & $+$7.18 (0.63) \\
French documents (3) & 39.26 & 46.49 & 49.93 & $+$7.22 (0.83) \\
\midrule
\multicolumn{5}{@{}l}{\textit{MIEB, main metric $\times$ 100}} \\
mean of all 18 & 56.36 & 60.10 & 63.72 & $+$3.74 (0.38) \\
compositionality (7) & 45.83 & 40.75 & 43.36 & $-$5.08 (0.33) \\
vision-centric QA (6) & 49.83 & 67.75 & 74.12 & $+$17.92 (1.04) \\
visual semantic similarity (5) & 78.94 & 78.00 & 79.75 & $-$0.94 (0.23) \\
\bottomrule
\end{tabular}
\end{table}

\subsection{Comparison with industry models}
\label{sec:industry_full}

\Cref{tab:industry_full} expands \cref{fig:capability}b on ViDoRe V2 and DOCCI, \cref{tab:industry_vidore2} provides per-dataset ViDoRe V2 breakdowns, and \cref{tab:industry_mmeb} compares against recent closed-weight and reasoning-augmented models on \mmeb. \emph{Measured} entries cover \method-2B/-9B, WeMM-Embedding~\cite{wemmembedding} (2B, 9B), and Qwen3-VL-Embedding~\cite{qwen3vlembedding} (2B, 8B) in their native templates (\cref{sec:evaldetails}), plus NVIDIA's Nemotron 3.5 Embed~\cite{nemotron35embed} (1B, 8B) under its Transformers recipe (\cref{sec:vidore3}); undocumented image-query runs for Nemotron on DOCCI image-to-text are marked $^{\mathrm{u}}$. \emph{Re-tested} denotes MTEB's evaluation of Gemini Embedding 2 (\texttt{mteb} 2.18.20~\cite{mtebresults}), and \emph{Reported} compiles published figures from Google~\cite{geminiembedding2} and Tencent~\cite{wemmembedding}. ViDoRe V3 API scores in \cref{fig:capability}b follow \cref{tab:vidore3_api}.

\begin{table*}[!t]
\centering\small
\caption{Document and cross-modal retrieval grouped by evaluation source. ViDoRe V2: graded nDCG@10 averaged across the four public datasets over all query languages (all) or English only (en); language-unspecified reported values span both columns. DOCCI test: Recall@1 across 5{,}000 pairs. --: not reported. $^{\mathrm{u}}$Undocumented image-query mode for NVIDIA Nemotron.}
\label{tab:industry_full}
\begin{tabular}{@{}llcccc@{}}
\toprule
 & & \multicolumn{2}{c}{ViDoRe V2 (nDCG@10)} & \multicolumn{2}{c}{DOCCI test (R@1)} \\
\cmidrule(lr){3-4}\cmidrule(l){5-6}
Model & Source & all & en & T$\to$I & I$\to$T \\
\midrule
\method-2B (ours) & measured & 63.9 & 65.5 & 94.7 & 91.8 \\
\method-9B (ours) & measured & 67.7 & 68.2 & 96.4 & 95.1 \\
WeMM-Embedding-2B~\cite{wemmembedding} & measured & 61.7 & 63.3 & 94.1 & 94.4 \\
Qwen3-VL-Embedding-2B~\cite{qwen3vlembedding} & measured & 66.9 & 68.6 & 91.2 & 92.6 \\
Nemotron 3.5 Embed 1B~\cite{nemotron35embed} & measured & 62.9 & 64.2 & 46.5 & 37.6$^{\mathrm{u}}$ \\
WeMM-Embedding-9B~\cite{wemmembedding} & measured & 65.2 & 66.0 & 96.9 & 95.7 \\
Qwen3-VL-Embedding-8B~\cite{qwen3vlembedding} & measured & 71.1 & 71.7 & 94.3 & 95.6 \\
Nemotron 3.5 Embed 8B~\cite{nemotron35embed} & measured & 67.6 & 68.4 & 83.1 & 80.4$^{\mathrm{u}}$ \\
Gemini Embedding 2 & MTEB re-test~\cite{mtebresults} & 64.7 & 65.6 & -- & -- \\
\midrule
Gemini Embedding 2 & Google, Tab.~1~\cite{geminiembedding2} & \multicolumn{2}{c}{64.9} & 93.4 & 91.3 \\
Amazon Nova Multimodal Embeddings~\cite{novamultimodalembeddings} & Google, Tab.~1~\cite{geminiembedding2} & \multicolumn{2}{c}{60.6} & 84.0 & 76.5 \\
Voyage Multimodal 3.5~\cite{voyagemultimodal35} & Google, Tab.~1~\cite{geminiembedding2} & \multicolumn{2}{c}{65.5} & 83.8 & 77.4 \\
WeMM-Embedding-2B & Tencent, Tab.~3~\cite{wemmembedding} & \multicolumn{2}{c}{61.4} & 94.0 & 90.6 \\
WeMM-Embedding-4B & Tencent, Tab.~3~\cite{wemmembedding} & \multicolumn{2}{c}{62.1} & 95.8 & 93.7 \\
WeMM-Embedding-9B & Tencent, Tab.~3~\cite{wemmembedding} & \multicolumn{2}{c}{66.3} & 96.7 & 92.8 \\
Qwen3-VL-Embedding-8B & Tencent, Tab.~3~\cite{wemmembedding} & \multicolumn{2}{c}{62.8} & 95.0 & 92.8 \\
\bottomrule
\end{tabular}

\end{table*}

\begin{table*}[!t]
\centering\small
\caption{Per-dataset ViDoRe V2 scores (graded nDCG@10) across all four query languages (all; ESG human-labeled is English-only) and English queries alone (en).}
\label{tab:industry_vidore2}
\fitwidth{\normalsize\begin{tabular}{@{}lcccccccccc@{}}
\toprule
 & \multicolumn{2}{c}{ESG (human)} & \multicolumn{2}{c}{Biomedical} & \multicolumn{2}{c}{Economics} & \multicolumn{2}{c}{ESG} & \multicolumn{2}{c}{Mean} \\
\cmidrule(lr){2-3}\cmidrule(lr){4-5}\cmidrule(lr){6-7}\cmidrule(lr){8-9}\cmidrule(lr){10-11}
Model & all & en & all & en & all & en & all & en & all & en \\
\midrule
\method-2B (ours) & 69.4 & 69.4 & 66.3 & 67.7 & 58.5 & 61.5 & 61.6 & 63.4 & 63.9 & 65.5 \\
\method-9B (ours) & 73.2 & 73.2 & 69.4 & 70.9 & 61.3 & 64.2 & 66.9 & 64.7 & 67.7 & 68.2 \\
WeMM-Embedding-2B~\cite{wemmembedding} & 67.8 & 67.8 & 64.0 & 65.1 & 57.1 & 59.8 & 58.0 & 60.4 & 61.7 & 63.3 \\
Qwen3-VL-Embedding-2B~\cite{qwen3vlembedding} & 68.2 & 68.2 & 70.4 & 72.2 & 60.1 & 64.0 & 69.1 & 69.9 & 66.9 & 68.6 \\
WeMM-Embedding-9B~\cite{wemmembedding} & 68.4 & 68.4 & 69.0 & 69.0 & 58.9 & 61.7 & 64.4 & 65.1 & 65.2 & 66.0 \\
Qwen3-VL-Embedding-8B~\cite{qwen3vlembedding} & 74.1 & 74.1 & 73.1 & 72.9 & 63.2 & 66.0 & 73.9 & 73.8 & 71.1 & 71.7 \\
Nemotron 3.5 Embed 1B~\cite{nemotron35embed} & 69.3 & 69.3 & 64.0 & 66.0 & 59.0 & 61.6 & 59.5 & 59.9 & 62.9 & 64.2 \\
Nemotron 3.5 Embed 8B~\cite{nemotron35embed} & 76.2 & 76.2 & 68.3 & 69.4 & 61.1 & 62.8 & 64.6 & 65.0 & 67.6 & 68.4 \\
Gemini Embedding 2 (MTEB re-test~\cite{mtebresults}) & 74.6 & 74.6 & 63.6 & 63.9 & 54.2 & 57.3 & 66.1 & 66.6 & 64.7 & 65.6 \\
\bottomrule
\end{tabular}
}
\end{table*}

\paragraph{ViDoRe V2.} We evaluate the four public ViDoRe V2 datasets~\cite{mace2025vidorev2} (July 2025 MTEB revisions) against full dataset corpora ($452$--$1{,}538$ pages): three synthetic sets provide parallel queries in English, French, Spanish, and German, while ESG human-labeled has 52 English queries graded 1--3. We compute exact graded nDCG@10 from cached \mmeb VisDoc rankings (\cref{sec:visdoc_eval}) after deduplicating the 52 ESG queries and fixing grade assignment (\cref{sec:evaldetails}), and evaluate NVIDIA's checkpoints directly on the same deduplicated splits. Note that ViDoRe V2 is part of \mmeb VisDoc, which guided recipe selection. Language-unspecified reported scores for Amazon Nova Multimodal and Voyage Multimodal 3.5 follow Google's report~\cite{geminiembedding2}.

\paragraph{DOCCI.} On DOCCI~\cite{onoe2024docci}, we evaluate Recall@1 across the full $5{,}000$-image test split in both directions ($5{,}000$ images vs.\ $5{,}000$ human descriptions), using \mmeb's \texttt{MSCOCO\_t2i} and \texttt{MSCOCO\_i2t} instructions within each model's native prompt layout, image budget, and full-width embeddings. No DOCCI data appear in our training corpus.

\paragraph{Closed-weight and reasoning-augmented models on \mmeb.} ByteDance's DME~\cite{dme2026} (\cref{tab:main_full}) and Seed1.6-Embedding~\cite{seed16embedding} report \mmeb results without public weights. Recomputing Seed1.6-Embedding's 24-task VisDoc mean with its corrected \texttt{ViDoSeek-page} ($86.97$) and \texttt{MMLongBench-page} ($60.42$) leaderboard entries~\cite{mmebleaderboard} yields $82.38$: \method-2B leads on images ($+1.1$) and \method-9B matches its $82.4$ on VisDoc (\cref{tab:industry_mmeb}). Against AntEmbed~\cite{antembed2026}, which retrieves over a reasoning-augmented candidate index, \method outperforms direct (non-CoT) inference at both scales ($79.1/80.5$ vs.\ $73.3/78.0$ at 2B; $81.1/82.4$ vs.\ $76.4/79.9$ at 9B vs.\ 8B), whereas query-time chain-of-thought via a 30B reasoner lifts AntEmbed to $79.3/82.1$ and $83.9/82.7$.

\begin{table}[!htbp]
\centering\small
\caption{Comparison with closed-weight API and reasoning-augmented models on \mmeb (36-task Image hit@1 and 24-task VisDoc nDCG@5). Seed1.6-Embedding uses corrected public leaderboard VisDoc scores; AntEmbed figures are reported from its Table~1 over a reasoning-augmented index.}
\label{tab:industry_mmeb}
\fitwidth{\normalsize\begin{tabular}{@{}llcc@{}}
\toprule
Model & Inference mode & Image (36) & VisDoc (24) \\
\midrule
AntEmbed-2B~\cite{antembed2026} & direct (aug.\ index) & 73.3 & 78.0 \\
AntEmbed-2B~\cite{antembed2026} & + 30B query CoT & 79.3 & 82.1 \\
\textbf{\method-2B} & standard single-pass & \textbf{79.1} & \textbf{80.5} \\
\midrule
AntEmbed-8B~\cite{antembed2026} & direct (aug.\ index) & 76.4 & 79.9 \\
AntEmbed-8B~\cite{antembed2026} & + 30B query CoT & 83.9 & 82.7 \\
Seed1.6-Embedding~\cite{seed16embedding} & closed API & 78.0 & 82.4 \\
\textbf{\method-9B} & standard single-pass & \textbf{81.1} & \textbf{82.4} \\
\bottomrule
\end{tabular}}
\end{table}

\section{Stage-1 studies}
\label{sec:abl_stage1}
\suppressfloats[t]

\Cref{tab:abl_stage1} evaluates 2B stage-1 checkpoints (prior to stage~2) across four development recipes:
\begin{itemize}\setlength{\itemsep}{1pt}\setlength{\parskip}{0pt}
  \item \emph{first recipe}: frozen vision tower trained for $99.3$M pairs ($13{,}909$ steps) on the 97 unmarked datasets in \cref{tab:datasets};
  \item \emph{lean recipe}: 105 datasets (adding \cref{tab:newdata}), scaling editing data to $0.1\times$, and using exact-only deduplication ($8.2$M or $24.6$M pairs);
  \item \emph{clean recipe}: the lean recipe without the web pool (92 datasets), adding vision-tower LoRA ($\alpha{=}2$) at $24.6$M pairs before stage~2 (\cref{tab:abl_finish});
  \item \emph{final recipe}: the clean recipe's stage-1 mixture plus 17 document datasets (109 datasets, $26.1$M pairs).
\end{itemize}
The first three blocks of \cref{tab:abl_stage1} use an earlier 87-dataset mixture ($8.2$M pairs); parenthetical values denote paired standard errors across the 36 tasks.

\begin{table}[!htbp]
\centering\small
\caption{Stage-1 studies at 2B: \mmeb image scores of stage-1 checkpoints. Each block ablates the setting specified by its header and row labels; all runs start from Qwen3.5-2B-Base.}
\label{tab:abl_stage1}
\resizebox{\linewidth}{!}{\begin{tabular}{lccccc}
\toprule
Setting & CLS & VQA & RET & GRD & Overall \\
\midrule
\rowcolor{oeBand}\multicolumn{6}{l}{\textcolor{oeSlate}{\textit{Peak learning rate (2{,}000 steps $\times$ 4{,}096 pairs)}}} \\
$3\times10^{-5}$ & 63.9 & 71.6 & 65.6 & 89.5 & 69.46 \\
$1\times10^{-4}$ & 65.3 & 73.9 & 68.4 & 91.2 & 71.57 \\
$3\times10^{-4}$ & 66.6 & 74.2 & 69.8 & 92.2 & 72.61 \\
$6\times10^{-4}$ & 66.1 & 72.3 & 69.5 & 93.3 & 71.99 \\
\midrule
\rowcolor{oeBand}\multicolumn{6}{l}{\textcolor{oeSlate}{\textit{Batch size at a fixed 8.2M pairs}}} \\
4{,}096 $\times$ 2{,}000 steps & 66.6 & 74.2 & 69.8 & 92.2 & 72.61 \\
2{,}048 $\times$ 4{,}000 steps & 67.7 & 75.2 & 70.5 & 92.5 & 73.46 \\
\midrule
\rowcolor{oeBand}\multicolumn{6}{l}{\textcolor{oeSlate}{\textit{Data coverage (2{,}000 steps)}}} \\
baseline mixture & 66.6 & 74.2 & 69.8 & 92.2 & 72.61 \\
+ 8 training sets for OOD tasks & 67.5 & 73.8 & 73.8 & 91.9 & 74.08 \\
\midrule
\rowcolor{oeBand}\multicolumn{6}{l}{\textcolor{oeSlate}{\textit{First recipe at 99.3M pairs (97 datasets, frozen vision tower)}}} \\
end of stage 1 (step 13{,}909), the start of the stage-2 runs & 70.3 & 75.7 & 75.3 & 95.7 & 76.31 \\
\midrule
\rowcolor{oeBand}\multicolumn{6}{l}{\textcolor{oeSlate}{\textit{Lean recipe at 8.2M pairs (105 datasets, 0.1× editing weight, exact-only exclusion)}}} \\
frozen vision tower & 68.9 & 76.8 & 74.7 & 94.1 & 75.82 \\
+ rank-64 adapters in all 24 vision blocks, $\alpha{=}64$ ($\alpha/r{=}1$) & 68.4 & 76.1 & 74.5 & 96.2 & 75.67 \\
\quad $\alpha{=}16$ & 69.5 & 76.5 & 75.5 & 96.2 & 76.42 \\
\quad $\alpha{=}6.4$ ($\alpha/r{=}1/10$) & 69.9 & 77.2 & 75.1 & 96.3 & 76.59 \\
\quad $\alpha{=}2$ ($\alpha/r{=}1/32$) & 70.0 & 77.2 & 75.2 & 95.9 & 76.61 \\
\quad $\alpha{=}2$, without the 13 DataComp-1B sets & 71.0 & 77.6 & 76.1 & 96.3 & 77.33 \\
frozen tower, language-model adapters at rank 128 & 69.6 & 76.3 & 75.1 & 94.0 & 75.99 \\
\midrule
\rowcolor{oeBand}\multicolumn{6}{l}{\textcolor{oeSlate}{\textit{Lean recipe at 24.6M pairs, vision adapters at $\alpha{=}2$ (6{,}932 / 6{,}988 steps)}}} \\
with the 13 DataComp-1B sets & 71.9 & 77.1 & 76.5 & 97.0 & 77.66 \\
without them & 71.2 & 76.4 & 76.3 & 97.2 & 77.21 \\
\midrule
\rowcolor{oeBand}\multicolumn{6}{l}{\textcolor{oeSlate}{\textit{Final recipe at 26.1M pairs (109 datasets: the clean recipe's stage-1 data + the 17 document sets)}}} \\
without explicit negative pages (7,590 steps) & 71.1 & 76.4 & 76.4 & 97.1 & 77.23 \\
\sbox0{+ one negative page of the same document per row in 8 sets (7{,}862 steps; the final model's stage 1)}\makebox[\wd0][l]{+ explicit negative page, where available, in 8 document sets (7{,}862 steps; the final model's stage 1)} & 71.1 & 76.7 & 76.5 & 96.9 & 77.34 \\
\midrule
\rowcolor{oeBand}\multicolumn{6}{l}{\textcolor{oeSlate}{\textit{Ablations of the final model's stage 1 (the final recipe, 26.1M pairs)}}} \\
as trained (the final model's stage 1) & 71.1 & 76.7 & 76.5 & 96.9 & 77.34 \\
without the 17 same-source sets of the 13 OOD tasks (92 datasets, 7{,}730 steps) & 68.0 & 66.3 & 70.8 & 81.6 & 69.99 \\
frozen vision tower, no adapters in its 24 blocks (7{,}862 steps) & 69.4 & 75.9 & 75.5 & 95.1 & 76.10 \\
\midrule
\rowcolor{oeBand}\multicolumn{6}{l}{\textcolor{oeSlate}{\textit{30-dataset reference mixture (\cref{tab:study}a): intermediate checkpoints (steps 7,000 and 8,500) and final checkpoint}}} \\
step 7{,}000 (17.7M pairs) & 65.6 & 63.5 & 65.9 & 74.4 & 66.11 \\
step 8{,}500 (21.5M pairs) & 65.0 & 63.2 & 65.3 & 74.6 & 65.64 \\
end, step 10{,}339 (26.1M pairs) & 64.9 & 62.9 & 64.9 & 73.5 & 65.29 \\
\bottomrule
\end{tabular}
}
\end{table}

\paragraph{Data coverage.}
Adding same-source training sets for five OOD tasks to an $8.2$M-pair ($2{,}000$-step) run raises the 36-task mean by $+1.47$ ($+11.9$ on those five tasks; $-0.2$ across the remaining 31).

\paragraph{Vision-tower adaptation.}
Vision-tower LoRA requires a small scaling factor. In the $8.2$M-pair lean recipe, rank-64 adapters across all 24 vision blocks slightly hurt at the language-model scale ($\alpha{=}64$: $-0.16$ (0.24) vs.\ frozen), whereas lowering $\alpha$ to $16$, $6.4$, and $2$ gains $+0.59$ (0.25), $+0.77$ (0.30), and $+0.79$ (0.24); we adopt $\alpha{=}2$.

\paragraph{Training scale.}
Larger pair budgets help short runs of the lean recipe ($+1.05$ (0.40) from $8.2$M to $24.6$M pairs with $\alpha{=}2$ adapters), but not the final recipe. \scalelongfull{}

\paragraph{The web pool.}\label{sec:stage1}
The 13 DataComp-1B sets hurt at $8.2$M pairs (removing them gains $+0.72$ (0.22) in the $\alpha{=}2$ lean recipe) but help by $+0.45$ (0.17) at $24.6$M pairs, where curated sets otherwise repeat more often. After stage~2, retaining the web pool in both stages of the clean recipe has negligible effect ($+0.04$ (0.14); \cref{tab:abl_finish}).

\paragraph{Batch size.}
Because each step samples a single dataset, small sets receive too few gradient updates at batch size $4{,}096$ (4 updates for HatefulMemes and 6 for ScienceQA over $2{,}000$ steps). Halving the batch size to $2{,}048$ at matched pair counts doubles updates and improves them by $+5.0$ and $+3.7$ points, motivating smaller per-dataset batches ($1{,}024$ and $512$) in the first recipe.

\paragraph{Ablations of the final model's stage 1.}\label{sec:abl_final_s1}
Removing the 17 same-source subsets covering the 13 OOD tasks drops the image mean by $7.36$ (2.14)---by $19.0$ on those 13 tasks and $0.8$ on the other 23---while freezing the vision tower drops it by $1.24$ (0.31). Both ablations are carried through stage~2 in \cref{sec:s2settings}.

\paragraph{The 30-dataset reference mixture.}\label{sec:public}
\Cref{tab:study}a compares our stage-1 mixture against a 30-dataset reference baseline trained under the identical 2B backbone, recipe, and $26.1$M-pair budget. The baseline comprises only standard benchmark-provided splits---the 20 in-distribution \mmeb image sets plus 10 VisRAG and ColPali document sets ($1{,}045{,}501$ records total; \cref{tab:refmix}). Because $1.05$M records cannot fill $26.1$M pairs under our six-pass cap, each reference record is sampled ${\sim}25$ times on average ($7$--$77$ passes across datasets vs.\ $\le\!6$ in our mixture); over the final third of training, this repetition lowers its image score by $0.82$ points (SE $0.17$; \cref{tab:abl_stage1}).

\begin{table}[!htbp]
\centering\small
\caption{The 30 datasets in the reference mixture (\cref{tab:study}a): dataset ID, record count, and planned passes. Sources: MMEB-train (\texttt{TIGER-Lab/MMEB-train}~\cite{jiang2025vlm2vec}, \texttt{original} splits capped at 50K or 100K), VisRAG in-domain (\texttt{openbmb/VisRAG-Ret-Train-In-domain-data}~\cite{yu2025visrag}), and ColPali (\texttt{vidore/colpali\_train\_set}~\cite{faysse2025colpali}).}
\label{tab:refmix}
\footnotesize
\begin{tabular}{@{}lrr@{\hspace{2.2em}}lrr@{}}
\toprule
Dataset & Records & Passes & Dataset & Records & Passes \\
\midrule
\multicolumn{3}{@{}l}{\textit{MMEB-train: 20 datasets, 857{,}694 records}}  & \multicolumn{3}{l}{\textit{VisRAG in-domain: 6 datasets, 118{,}476 records}}  \\
\texttt{mmeb/ImageNet-1K} & 100{,}000 & 21.5 & \texttt{visdoc/visrag\_arxivqa} & 22{,}454 & 10.6 \\
\texttt{mmeb/N24News} & 48{,}544 & 31.0 & \texttt{visdoc/visrag\_chartqa} & 4{,}216 & 10.6 \\
\texttt{mmeb/HatefulMemes} & 8{,}500 & 31.6 & \texttt{visdoc/visrag\_infovqa} & 17{,}655 & 10.6 \\
\texttt{mmeb/VOC2007} & 7{,}844 & 32.9 & \texttt{visdoc/visrag\_mpdocvqa} & 10{,}553 & 10.6 \\
\texttt{mmeb/SUN397} & 19{,}666 & 32.8 & \texttt{visdoc/visrag\_plotqa} & 55{,}440 & 10.6 \\
\texttt{mmeb/OK-VQA} & 9{,}007 & 32.2 & \texttt{visdoc/visrag\_slidevqa} & 8{,}158 & 10.6 \\
\texttt{mmeb/A-OKVQA} & 17{,}052 & 31.5 & \multicolumn{3}{l}{\textit{ColPali train set: 4 datasets, 69{,}331 records}}  \\
\texttt{mmeb/DocVQA} & 39{,}460 & 40.9 & \texttt{visdoc/colpali\_docvqa} & 39{,}276 & 7.0 \\
\texttt{mmeb/InfographicsVQA} & 23{,}944 & 44.9 & \texttt{visdoc/colpali\_tatdqa} & 12{,}409 & 10.6 \\
\texttt{mmeb/ChartQA} & 28{,}127 & 34.4 & \texttt{visdoc/colpali\_infovqa} & 10{,}037 & 10.6 \\
\texttt{mmeb/Visual7W} & 69{,}756 & 30.8 & \texttt{doc/colpali\_train} & 7{,}609 & 41.1 \\
\texttt{mmeb/VisDial} & 99{,}196 & 21.7 & \multicolumn{3}{l}{\textbf{30 datasets, 1{,}045{,}501 records}} \\
\texttt{mmeb/CIRR} & 25{,}892 & 31.1 & & & \\
\texttt{mmeb/VisualNews\_t2i} & 49{,}938 & 32.3 & & & \\
\texttt{mmeb/VisualNews\_i2t} & 99{,}883 & 16.1 & & & \\
\texttt{mmeb/MSCOCO\_t2i} & 50{,}000 & 32.3 & & & \\
\texttt{mmeb/MSCOCO\_i2t} & 99{,}997 & 16.1 & & & \\
\texttt{mmeb/NIGHTS} & 15{,}941 & 30.4 & & & \\
\texttt{mmeb/WebQA} & 17{,}165 & 31.3 & & & \\
\texttt{mmeb/MSCOCO\_grd} & 27{,}782 & 77.4 & & & \\
\bottomrule
\end{tabular}
\end{table}

The reference run scores $65.29$ on images---$12.05$ points below our curated mixture (SE $2.45$; trailing on 34/36 tasks)---and $74.43$ on VisDoc ($-3.81$, SE $0.51$; trailing on 23/24 tasks). On images, it trails by $3.31$ (SE $0.70$) across the 20 shared ID tasks and by $22.98$ (SE $4.06$) across the 16 OOD tasks: $-26.14$ (SE $4.35$) on the 13 tasks with same-source splits ($78\%$ of the total gap) and $-9.27$ on the three zero-shot tasks (ImageNet-A, ImageNet-R, ObjectNet). On VisDoc, the deficit grows from $-1.95$ on in-domain VisRAG tasks to $-4.19$ on ViDoRe V1, $-6.05$ on ViDoRe V2, and $-3.42$ on ViDoSeek/MMLongBench. On held-out ViDoRe V3, it scores $46.31$, trailing our stage-1 checkpoint by $6.52$ points (SE $0.45$; unchanged after corpus-page deduplication, \cref{tab:docoverlap_vidore}).

\section{Stage-2 studies}
\label{sec:avg}

\subsection{Effect of distillation}
\label{sec:kdtransfer}

\Cref{tab:study}d and \cref{fig:recipe} compare stage-1 checkpoints, matched stage-2 continuations without distillation, and the final distilled models across scales.

\paragraph{The opposite order.} EmbeddingGemma~2~\cite{embeddinggemma2report} reverses our stage order, distilling from Gemini Embedding~2~\cite{geminiembedding2} during pre-fine-tuning before contrastive fine-tuning. At roughly matched compute (Table~3 of \cite{embeddinggemma2report}), continuing distillation slightly lowers its \mmeb image score ($50.1 \to 49.7$), whereas switching to contrastive fine-tuning raises it to $54.7$. This mirrors our matched control: in both pipelines, continuing the first-stage objective saturates, whereas introducing the complementary objective yields substantial gains.

\removingcomponents{}

\begin{figure}[!tbp]
\centering
\begin{tikzpicture}
\begin{axis}[
  oe base,
  width=0.64\textwidth, height=0.42\textwidth,
  xmin=-12, xmax=32, ymin=-4, ymax=19,
  xlabel={Teacher minus supervised continuation (hit@1)}, ylabel={Gain from distillation (hit@1)},
  grid=both, minor tick num=0,
  legend style={at={(0.02,0.98)}, anchor=north west, draw=oeGrid, fill=white, fill opacity=0.92, text opacity=1, inner sep=3pt},
  nodes near coords, point meta=explicit symbolic,
  every node near coord/.style={font=\fontsize{5.6}{6}\selectfont, anchor=south west, inner sep=1pt, text=oeInk!75},
]
\addplot[only marks, mark=*, mark size=1.9pt, catCLS, mark options={fill=catCLS, fill opacity=0.9, draw=white, line width=0.3pt}] table[x=head, y=gain, meta=label] {fig/data/kd_headroom_CLS.dat}; \addlegendentry{classification}
\addplot[only marks, mark=square*, mark size=1.8pt, catVQA, mark options={fill=catVQA, fill opacity=0.9, draw=white, line width=0.3pt}] table[x=head, y=gain, meta=label] {fig/data/kd_headroom_VQA.dat}; \addlegendentry{VQA}
\addplot[only marks, mark=triangle*, mark size=2.3pt, catRET, mark options={fill=catRET, fill opacity=0.9, draw=white, line width=0.3pt}] table[x=head, y=gain, meta=label] {fig/data/kd_headroom_RET.dat}; \addlegendentry{retrieval}
\addplot[only marks, mark=diamond*, mark size=2.3pt, catGRD, mark options={fill=catGRD, fill opacity=0.9, draw=white, line width=0.3pt}] table[x=head, y=gain, meta=label] {fig/data/kd_headroom_GRD.dat}; \addlegendentry{grounding}
\addplot[domain=-12:32, samples=2, oeRed, line width=1.1pt, dashed, nodes near coords={}] {\kdintercept + \kdslope*x};
\addlegendentry{fit: $\kdintercept + \kdslope\,x$ ($r = \kdcorr$)}
\addplot[domain=-12:32, samples=2, oeSlate, line width=0.7pt, nodes near coords={}] {x};
\addlegendentry{gain = teacher's lead}
\draw[oeInk!40, line width=0.4pt] (axis cs:-12,0) -- (axis cs:32,0);
\draw[oeInk!40, line width=0.4pt] (axis cs:0,-4) -- (axis cs:0,19);
\end{axis}
\end{tikzpicture}
\caption{Per-task effect of 8B-teacher distillation: distilled pilot versus the matched supervised continuation sharing initialization, steps, and data (\cref{tab:abl_finish}). Gains correlate with the teacher's lead ($r = \kdcorr$; \kdcorrnoina{} excluding ImageNet-A, which contributes \kdinashare\% of the total gain; mean \kdmeangain, median \kdmediangain), closing \kdclosed\% of the gap across the \kdnbetter{} tasks where the teacher leads. Across the \kdnworse{} tasks where the teacher trails (\kdworselist), the mean shift is \kdworsegain{} (\kdworsekdgain{} across the \kdworsekd{} tasks with active distillation targets).}
\label{fig:kd_headroom}
\end{figure}
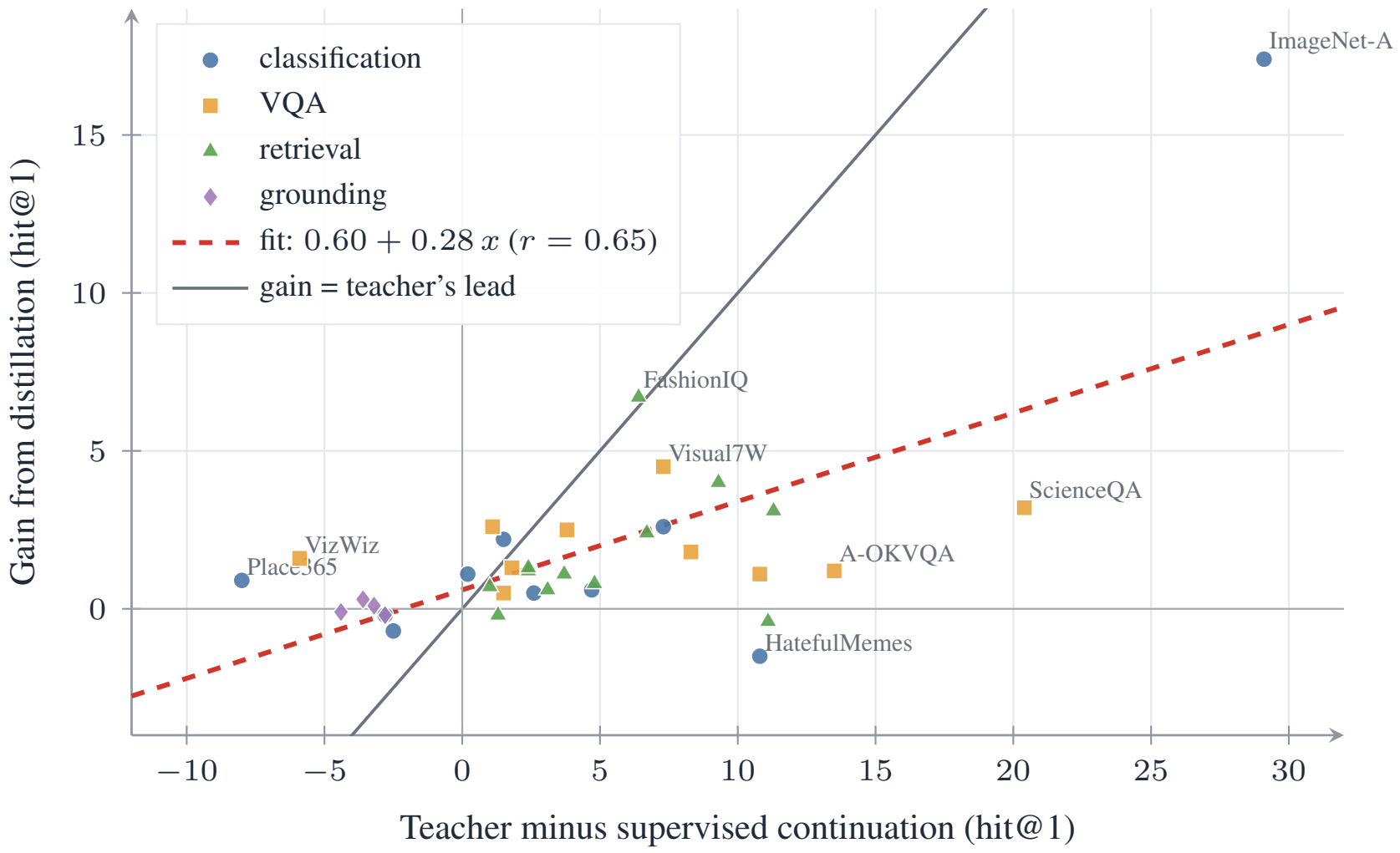

\paragraph{Task-level transfer.} Across tasks in the first recipe, student gains track the teacher's lead over the matched supervised continuation (\cref{fig:kd_headroom}).

\paragraph{Distillation also transfers teacher errors.}
In the first recipe, the 8B teacher trails our stage-1 checkpoint on Country211 ($27.3$ vs.\ $28.7$) and exhibits strong class bias, predicting Costa Rica 27 times for 2 ground-truth images. Distillation transfers this bias to the student (22 predictions), doubling the share of student errors matching the teacher's from $13\%$ to $26\%$ and motivating domain-level teacher selection.

\subsection{Teachers}
\label{sec:teachers}

\Cref{tab:teachers} compares three stage-2 runs of the first recipe under matched initialization, steps, and training data using the 8B teacher, the 9B teacher, or their averaged similarity matrices (the 9B and merged runs additionally cover five recognition sets omitted by the 8B teacher, while grounding and VizWiz are excluded from distillation).

\begin{table}[!htbp]
\centering\small
\caption{Teacher comparison in stage~2 of the first recipe (matched initialization, steps, and data). Teacher score: \mmeb image score of cached teacher embeddings at the distillation width under our protocol (full-width score in parentheses). Student score: resulting stage-2 model.}
\label{tab:teachers}
\begin{tabular}{@{}lcccc@{}}
\toprule
Teacher & Width & Teacher score & (full width) & Student score \\
\midrule
Qwen3-VL-Embedding-8B & 1{,}024 & 79.97 & (80.13) & 78.17 \\
WeMM-Embedding-9B & 1{,}024 & 81.44 & (81.80) & 77.64 \\
8B + 9B, similarity average & 512 + 512 & 82.45 & (82.74) & 78.18 \\
\bottomrule
\end{tabular}

\end{table}

The 9B-teacher student trails the 8B-teacher student by $0.5$ points, with roughly three quarters of the gap on ImageNet-A ($52.8$ vs.\ $67.5$), where the 8B teacher leads stage~1 by $+28.4$ (yielding $+18.6$) versus $+18.4$ for the 9B teacher ($+3.9$). Across the other 35 tasks, the two students differ by $-0.1$ (SE $0.19$), showing that a higher aggregate teacher score does not guarantee a stronger student. Averaging both teachers matches the 8B-teacher run (SE $0.29$).

\subsection{Other stage-2 settings}
\label{sec:s2settings}

\Cref{tab:abl_finish} summarizes remaining stage-2 ablations. Its top two blocks vary stage~2 of the first recipe ($4{,}000$ steps of $2{,}048$ pairs at peak learning rate $10^{-4}$ from the $13{,}909$-step frozen-tower stage-1 checkpoint), where the pilot distills from the 8B teacher with weight $\lambda{=}0.5$.

\paragraph{Objective, weight, and logit scale.} Without distillation, the supervised continuation degrades from stage~1 ($76.31 \to 75.83$), whereas the matched distilled pilot reaches $77.62$ (\cref{fig:kd_headroom}). Raising $\lambda$ to $1.0$ or capping the logit scale at $100$ changes the score within roughly one standard error ($+0.14$ and $-0.10$).

\paragraph{Capacity and data.} Jointly adding rank-256 adapters, VisualNews, and recognition sets lifts the pilot from $77.62$ to $78.13$, whereas neither wider adapters nor data suffices alone. Further adding recognition sets, the merged teacher, decoupled distillation, or the web pool shifts image scores by $\le\!0.2$ points; we retain decoupled distillation for its document retrieval gains (\cref{sec:visdoc}).

\paragraph{Ablations of the final recipe.} Running the final stage-2 recipe on the two stage-1 ablations of \cref{tab:abl_stage1} (bottom block) only partially recovers their deficits: the gap from omitting same-source OOD sets narrows from $7.36$ to $4.46$ points (SE $1.16$; $19.0 \to 11.5$ on the 13 OOD tasks and $0.8 \to 0.5$ on the other 23), and the frozen-tower deficit narrows from $1.24$ to $0.68$ (SE $0.28$), with VisDoc shifting by $+0.02$ (SE $0.16$) and $-0.34$ (SE $0.21$).

\begin{table}[!t]
\centering\small
\caption{Stage-2 ablations on the first recipe (top two blocks: $4{,}000$ steps of $2{,}048$ pairs from the frozen-tower stage-1 checkpoint), clean recipe (third block: continuing vision-adapter training), and final recipe (bottom block: continuing from the stage-1 ablations in \cref{tab:abl_stage1}). Each row modifies the stated setting relative to the pilot or referenced baseline; the first two rows differ only in distillation (\cref{fig:kd_headroom}). $\lambda$: distillation weight; Share: sampling weight. $^\ddagger$Excludes all flagged records; other rows exclude only exact test items (\cref{sec:contam_examples}).}
\label{tab:abl_finish}
\resizebox{\linewidth}{!}{\begin{tabular}{lccccc}
\toprule
Stage-2 setting & CLS & VQA & RET & GRD & Overall \\
\midrule
\rowcolor{oeBand}\multicolumn{6}{l}{\textcolor{oeSlate}{\textit{Objective}}} \\
supervised contrastive only$^\ddagger$ & 69.9 & 75.0 & 74.8 & 95.7 & 75.83 \\
supervised + distillation, $\lambda=0.5$ (pilot)$^\ddagger$ & 72.2 & 77.1 & 76.6 & 95.8 & 77.62 \\
pilot with $\lambda=1.0$ & 72.1 & 77.6 & 76.8 & 95.4 & 77.76 \\
pilot with logit-scale cap 100 & 72.0 & 77.1 & 76.6 & 95.3 & 77.52 \\
\midrule
\rowcolor{oeBand}\multicolumn{6}{l}{\textcolor{oeSlate}{\textit{Capacity and data (on top of distillation)}}} \\
pilot with LoRA rank 256 & 72.2 & 77.4 & 76.9 & 95.7 & 77.81 \\
pilot + VisualNews (share 1.5) & 72.0 & 77.1 & 76.9 & 95.6 & 77.68 \\
pilot + VisualNews + recognition sets & 72.6 & 77.3 & 77.0 & 95.4 & 77.89 \\
rank 256, VisualNews (share 3) and recognition sets combined & 72.6 & 77.5 & 77.4 & 95.7 & 78.13 \\
the combination + full uCO3D, Country211 val.\ and MapQA & 73.0 & 77.5 & 77.3 & 95.5 & 78.17 \\
\midrule
\rowcolor{oeBand}\multicolumn{6}{l}{\textcolor{oeSlate}{\textit{Clean recipe: stage 1 with vision adapters ($\alpha{=}2$, 24.6M pairs); stage 2 with the data of the 105-dataset combination above, adapters trained}}} \\
with the web pool, 8B teacher & 73.3 & 78.2 & 77.4 & 97.0 & 78.63 \\
with the web pool, merged 8B + 9B teacher & 73.0 & 78.1 & 77.9 & 96.8 & 78.67 \\
with the web pool, decoupled distillation & 73.5 & 78.2 & 77.7 & 97.0 & 78.80 \\
without the web pool in either stage (the clean recipe) & 73.1 & 77.9 & 77.5 & 97.2 & 78.59 \\
\midrule
\rowcolor{oeBand}\multicolumn{6}{l}{\textcolor{oeSlate}{\textit{Final recipe: the final model's stage 2 (4{,}753 steps) from the matching stage 1 of \cref{tab:abl_stage1}}}} \\
as trained (the final model) & 74.1 & 77.8 & 78.1 & 97.5 & 79.07 \\
without the 17 same-source sets of the 13 OOD tasks, in both stages & 71.5 & 73.5 & 74.3 & 86.2 & 74.61 \\
frozen vision tower, in both stages & 73.2 & 77.8 & 77.7 & 95.0 & 78.39 \\
\bottomrule
\end{tabular}
}
\end{table}

\section{The recipe ladder at 2B}
\label{sec:visdoc}

\Cref{tab:ladder} traces the sequential progression from the clean recipe to \method-2B.

\begin{table}[!htbp]
\centering\small
\caption{Sequential 2B recipe ladder: each row cumulatively adds the stated change to the row above. OOD$^\dagger$: mean over the 13 OOD tasks with same-source data; ScienceQA: hit@1.
$^a$Also distills document rows and extends stage~2 from $4{,}000$ to $4{,}753$ steps.
$^b$Assigns the 9B teacher to five newly distilled recognition sets and five image sets (previously 8B), with one learnable temperature per task group.}
\label{tab:ladder}
\fitwidth{\begin{tabular}{@{}lrrrrrr@{}}
\toprule
Step (each row adds to the one above) & Image & $\Delta$ & VisDoc & $\Delta$ & OOD$^\dagger$ & ScienceQA \\
\midrule
clean recipe, before document expansion & 78.59 &  & 74.8 &  & 77.0 & 65.4 \\
+ 17 document datasets, both stages$^a$ & 78.62 & $+$0.03 & 78.7 & $+$3.80 & 76.9 & 65.5 \\
+ explicit document negatives, both stages & 78.63 & $+$0.01 & 79.1 & $+$0.41 & 76.8 & 65.4 \\
+ decoupled instead of standard KL & 78.74 & $+$0.11 & 79.7 & $+$0.60 & 76.9 & 67.2 \\
+ 9B teacher, 14 document sets & 78.73 & $-$0.02 & 80.3 & $+$0.66 & 76.7 & 66.4 \\
\rowcolor{oeRedTint}+ 9B teacher, 10 more sets, group $\tau$$^b$ (\method-2B) & 79.07 & $+$0.34 & 80.5 & $+$0.16 & 77.2 & 66.2 \\
\bottomrule
\end{tabular}
}
\end{table}

\paragraph{Progression along the ladder.} Expanding document coverage (+17 public document sets across both stages, coupled with document distillation and $4{,}753$ stage-2 steps) drives the largest VisDoc gain ($+3.8$ points) while leaving image scores unchanged. The next three refinements---explicit document negatives in eight sets, decoupled distillation~\cite{zhao2022dkd}, and assigning the 9B teacher to the 14 English question-to-page sets---each add $+0.4$--$0.7$ VisDoc points while shifting image scores by $\le\!0.11$ (distilling all sets from the 9B teacher instead lowers image performance by $0.66$; \cref{tab:negatives}). \vidoreteacher{}

\paragraph{Final configuration and early sweeps.} The final step ($^b$ in \cref{tab:ladder}) adds $+0.34$ points on images (SE $0.17$) and $+0.16$ on VisDoc (SE $0.16$); \cref{sec:finalrecipe} summarizes the resulting configuration. Earlier short stage-1 sweeps likewise isolated gains from a $10\times$ higher peak learning rate ($+3.2$) and halved batch sizes ($+0.9$; \cref{sec:abl_stage1}).

\begin{figure*}[!t]
\centering
\def\rcw{0.94\textwidth}\def\rch{0.2\textwidth}
\providecommand{\rcw}{\linewidth}\providecommand{\rch}{0.5\linewidth}
\tikzset{rclab/.style={font=\fontsize{7.6}{8.6}\selectfont, inner sep=1.4pt}}
\providecommand{\recipedir}{fig/data/}   %
\begin{tikzpicture}
\begin{axis}[
  oe base,
  width=\rcw, height=\rch,
  ybar, bar width=\recipebarw,
  xmin=0.35, xmax=\recipexmax, ymin=-2.0, ymax=3.4, clip=false,
  ytick={-1,0,1,2,3}, yticklabels={$-$1,0,$+$1,$+$2,$+$3}, ymajorgrids, ylabel={points vs.\ stage 1}, ylabel style={font=\small},
  tick label style={font=\fontsize{7.6}{8.6}\selectfont, text=oeInk}, axis x line=none,
  legend columns=2, legend style={at={(0.5,1.13)}, anchor=south, font=\fontsize{7.6}{8.6}\selectfont, /tikz/every even column/.append style={column sep=6pt}, inner sep=1pt},
]
\draw[oeSlate!80, line width=0.6pt] (axis cs:0.35,0) -- (axis cs:\recipexmax,0);
\addplot[draw=white, fill=oeRed, line width=0.3pt] table[x=x, y=dimg] {\recipedir recipe.dat};
\addlegendentry{image (36 tasks)}
\addplot[draw=white, fill=oeRed!45, line width=0.3pt] table[x=x, y=dvd] {\recipedir recipe.dat};
\addlegendentry{VisDoc (24 tasks)}
\input{\recipedir recipe_notes}
\end{axis}
\end{tikzpicture}
\caption{\recipecaption{}}
\label{fig:recipe}
\end{figure*}

\section{Negative results and vision-tower swap}
\label{sec:furtheranalyses}
\suppressfloats[t]

\subsection{Changes that did not help}
\label{sec:negatives}

\Cref{tab:negatives} summarizes stage-2 modifications evaluated on the recipe ladder (4{,}753 steps, relative to the decoupled-KL step unless noted) and discarded: across five candidates, four lowered the image mean and none improved it by more than two standard errors (hyperparameter sweeps appear in \cref{tab:abl_stage1,tab:abl_finish}).

\begin{table}[!htbp]
\centering\small
\caption{Discarded modifications and their score deltas ($\Delta$, with paired standard errors) on \mmeb Image (36 tasks) and VisDoc (24 tasks, where evaluated) relative to the unmodified baseline or stated ladder step.}
\label{tab:negatives}
\begin{tabular}{@{}p{0.58\linewidth}rr@{}}
\toprule
Change relative to stage-2 ladder reference & $\Delta$ Image (SE) & $\Delta$ VisDoc (SE) \\
\midrule
Queue of 8{,}192 earlier positives as extra negatives & $-$0.42 (0.21) & $-$0.35 (0.13) \\
4{,}096 pairs per step instead of 2{,}048 & $-$0.26 (0.24) & $-$0.05 (0.13) \\
Mask in-batch candidates scored above the positive by the teacher & $+$0.01 (0.13) & $+$0.01 (0.10) \\
The 9B teacher on every set (ref.: step prior to decoupled KL) & $-$0.66 (0.49) & $+$0.30 (0.30) \\
Document pages up to 2{,}048 visual tokens (same ref.) & $-$0.08 (0.11) & $+$0.12 (0.11) \\
\bottomrule
\end{tabular}

\end{table}

\subsection{Swapping the vision tower}
\label{sec:swap}

\begin{table}[!htbp]
\centering\small
\caption{Training-free exchange of vision-tower and merger weights
between \method-2B (the first-recipe average with a frozen base tower
and the final model) and WeMM-Embedding-2B under our protocol
(\cref{sec:evaldetails}).
Paired evaluations use the same two GPUs with batch size 4 for every
task. The same final \method-2B checkpoint scores 79.04 here versus
79.07 in our main evaluation, which uses different hardware and
batch sizes.}
\label{tab:swap}
\fitwidth{\normalsize\begin{tabular}{lccccc}
\toprule
Model & CLS & VQA & RET & GRD & Overall \\
\midrule
first-recipe model (ours; frozen base vision tower) & 73.2 & 77.6 & 77.5 & 95.7 & 78.34 \\
first-recipe model with WeMM-2B's vision tower and merger & 74.5 & 78.0 & 77.6 & 96.1 & 78.90 \\
WeMM-2B with the base vision tower and merger & 73.6 & 79.0 & 78.8 & 93.5 & 79.03 \\
\midrule
final model (ours; trained vision tower) & 74.0 & 77.8 & 78.2 & 97.3 & 79.04 \\
final model with WeMM-2B's vision tower and merger & 74.1 & 77.5 & 77.6 & 95.2 & 78.56 \\
WeMM-2B with the final model's vision tower and merger & 74.1 & 79.3 & 78.8 & 95.0 & 79.41 \\
\midrule
WeMM-Embedding-2B & 74.7 & 79.3 & 79.4 & 94.3 & 79.70 \\
\bottomrule
\end{tabular}
}
\end{table}

Because the first-recipe model and WeMM-Embedding-2B share the Qwen3.5 vision architecture, their vision weights (24 blocks plus the merger) can be exchanged without retraining (\cref{tab:swap}). Swapping WeMM-2B's vision tower into our frozen-tower first-recipe model adds $+0.56$ image points (SE $0.16$), whereas placing the frozen base tower into WeMM-2B drops its score by $0.67$---motivating vision-tower adaptation in our final recipe.

Once \method-2B adapts its own vision tower, substituting WeMM-2B's vision weights no longer helps (\swapSswap{} vs.\ \swapSbase{}; \swapSabs{} \swapSdir{}, SE \swapSse{}). This suggests co-adaptation between the language-model adapters and their paired visual features. \swapreverse

\section{Retrieval examples}
\label{sec:qual}

\begin{figure}[!htbp]
\centering\small
\newcommand{\qh}{2.6cm}
\begin{minipage}[t]{0.485\textwidth}
\textbf{(a) CIRR, composed image retrieval (failure)}\\[3pt]
\begin{tabular}{@{}c@{\hspace{4pt}}c@{\hspace{8pt}}c@{}}
\includegraphics[height=\qh]{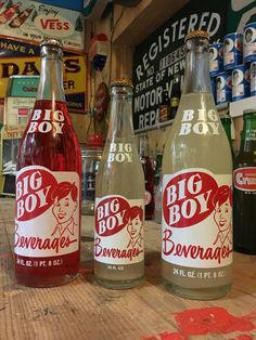} &
\parbox[b]{2.25cm}{\raggedright ``Increase the number of bottles to 10.''} &
\includegraphics[height=\qh]{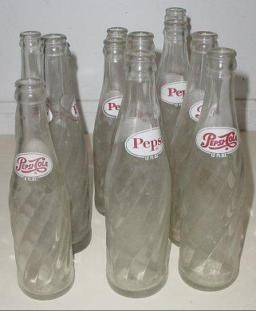} \\
query image = our top 1 \xmark & query text & correct (our rank 2)
\end{tabular}\\[2pt]
{\footnotesize The model ranks the query image itself first; WeMM-Embedding-2B does the same.}
\end{minipage}\hfill
\begin{minipage}[t]{0.485\textwidth}
\textbf{(b) VisualNews, text$\rightarrow$image}\\[3pt]
\begin{tabular}{@{}c@{\hspace{8pt}}c@{}}
\parbox[b]{3.6cm}{\raggedright ``A plane on its way to Reagan National Airport flies in front of a thunderhead in May 2015.''} &
\includegraphics[height=\qh]{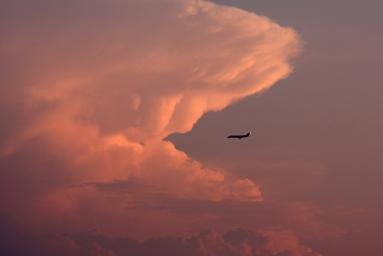} \\
query & our top 1 \cmark
\end{tabular}
\end{minipage}\\[10pt]
\begin{minipage}[t]{0.985\textwidth}
\textbf{(c) VisualNews, text$\rightarrow$image (near miss)}\\[3pt]
\begin{tabular}{@{}c@{\hspace{6pt}}c@{\hspace{4pt}}c@{}}
\parbox[b]{3.4cm}{\raggedright ``JILA's strontium lattice atomic clock performs better than ever because scientists literally take the temperature of the atoms' environment [\ldots]''} &
\includegraphics[height=2.2cm]{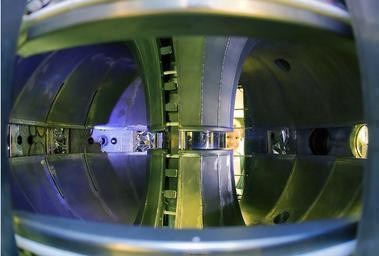} &
\includegraphics[height=2.2cm]{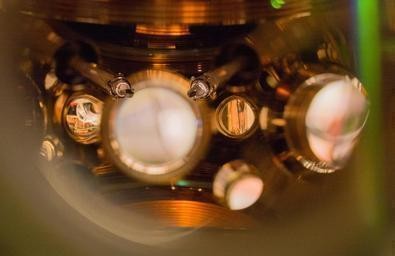} \\
query (cut) & our top 1 \xmark & correct (our rank 2)
\end{tabular}
\end{minipage}
\caption{Qualitative \mmeb predictions from \method-2B: (a) composed-retrieval failure where the reference image outranks the target; (b) fine-grained news retrieval; (c) near miss ranking a visually similar lab photo ahead of the ground truth at rank~2.}
\label{fig:qualfinal}
\end{figure}

For reproducibility, the eight qualitative examples in \cref{fig:formats} use deterministic 0-indexed test queries: (a)~HotpotQA validation question~3 over $991$ unique paragraphs pooled from the first $100$ distractor-setting questions (disjoint from our HotpotQA training split; included because \mmeb has no pure text-to-text task); (b)~ViDoRe~V3 HR English query-id~4 ($1{,}110$ pages, retrieving relevant page~12); and \mmeb test splits ($1{,}000$ candidates per query) at row~4 of MSCOCO image-to-text~(c), row~0 of NIGHTS~(d), WebQA~(e), and GQA~(f), row~6 of CIRR~(g), and row~3 of OVEN~(h). \Cref{fig:qualfinal} additionally shows a composed-retrieval failure, a fine-grained match, and a near miss from \method-2B.

\section{Training details of the final models}
\label{sec:hparams}

\Cref{tab:recipe} summarizes the hyperparameters and training configuration of our final models.

\subsection{The final recipe}
\label{sec:finalrecipe}

\begin{table}[!htbp]
\centering\small
\caption{Final training recipe at 2B (\method-2B). Adjustments for other model sizes are detailed in \cref{sec:sizes2}.}
\label{tab:recipe}
{\begin{tabular}{@{}p{0.15\linewidth}p{0.40\linewidth}p{0.40\linewidth}@{}}
\toprule
 & Stage 1 & Stage 2 \\
\midrule
Initialization & Qwen3.5-2B-Base & end of stage 1 \\
Trainable & LoRA $r{=}64$ in all LLM linear layers; LoRA $r{=}64$, $\alpha{=}2$ in all 24 vision blocks ($32\times$ smaller scale) & LLM adapters widened to $r{=}256$; vision adapters continue \\
Steps and pairs & 7{,}862 steps (512--8{,}192 pairs by dataset; \usedpairs{} pairs total) & 4{,}753 steps of 2{,}048 pairs (9.7M pairs) \\
Learning rate & $3\times10^{-4}$ peak, cosine, 10\% warm-up & $1\times10^{-4}$ peak, cosine, 10\% warm-up \\
Optimizer & AdamW, weight decay 0.01, gradient clip 1.0 & same as stage 1 \\
Data & 109 curated datasets (13-dataset web pool excluded) & same datasets; 75 carry cached teacher embeddings \\
Loss & InfoNCE with false-negative masking (exact and cosine $0.96/0.97$ near-duplicates), learnable temperature ($\tau_0{=}0.05$, logit scale $\le 50$), equally weighted Matryoshka prefixes ($64, 128, 256, 512, 1{,}024, 1{,}536, 2{,}048$) & adds decoupled KL to teacher in-batch similarities ($\lambda{=}0.5$, $\tau_t{=}0.02$), with one learnable temperature per task group (4 groups) \\
Negatives & 1 negative page/row in 8 document sets, mined negatives in 4 VQA sets, source-provided explicit negatives elsewhere & same as stage 1 \\
Teachers & -- & 9B teacher (24 datasets) and 8B teacher (51 datasets), precomputed offline (released) \\
Visual tokens & $\le 1{,}024$ per image, $\le 1{,}280$ per document page (\cref{sec:evaldetails}) & same as stage 1 \\
Precision & float32 trainable weights, bfloat16 frozen weights & same as stage 1 \\
Contamination & \contexact{} exact test copies excluded & same as stage 1 \\
Cost (32 v5p chips) & 24.3\,h (${\sim}780$ chip-hours) & 14.9\,h (${\sim}475$ chip-hours) \\
\bottomrule
\end{tabular}}
\end{table}

\paragraph{Teachers and negatives per dataset.}
Of the 75 stage-2 distilled datasets (\cref{tab:datasets}), 24 use the 9B teacher: 14 English question-to-page sets (\texttt{visdoc/visrag\_*}, \texttt{visdoc/colpali\_*}, Docmatix-IR, \texttt{doc/docvqa\_q2page}, and \texttt{doc/colpali\_train}), five recognition sets (GeoDE objects/countries, OSV-5M, uCO3D, and Country211 validation), and five image sets (\texttt{mmeb/Country211}, \texttt{mmeb/VisualNews\_t2i}, \texttt{ext/visualnews\_t2i}, \texttt{mmeb/N24News}, and \texttt{mmeb/VisDial}). The remaining 51 datasets (including both VisualNews image-to-text sets and the five vdr-multilingual sets) use the 8B teacher. Across eight document sets in both stages, we append one explicit negative page per row where available (disjoint from evaluation corpora): another page or figure from the same source document in ColPali PDF, ColPali arXiv, and Docmatix-IR, and the first dataset-supplied hard negative in the five vdr-multilingual sets.

\paragraph{Adapter widening and negative masking.}
At stage~2 initialization, each stage-1 language-model LoRA pair ($U\in\mathbb{R}^{d\times r}$, $V\in\mathbb{R}^{r\times m}$) is widened to $r{=}256$ by appending columns to $U$ and zero-initialized rows to $V$ while scaling $\alpha$ proportionally, preserving exact step-0 equivalence. Explicit negatives are exempted from near-duplicate masking (\cref{sec:method}), since hard negatives such as source images in editing pairs are near-duplicates by construction.

\paragraph{Batching.}
Each step samples a single dataset. Document inputs are packed into per-dataset fixed-shape bins with cached XLA compilations, and large-batch steps use two-pass GradCache (a gradient-free forward pass caching embedding-level loss gradients, followed by micro-batched backward passes).

\subsection{Sizes other than 2B}
\label{sec:sizes2}

The 0.8B, 4B, and 9B models follow the 2B recipe with scale-specific adjustments (\cref{tab:compute}):
\begin{itemize}\setlength{\itemsep}{1pt}\setlength{\parskip}{0pt}
  \item \textbf{0.8B} ($1{,}024$D, 32 chips): $7{,}862$ stage-1 steps with replicated weights and rank-64 adapters across all 12 vision blocks;
  \item \textbf{4B} ($2{,}560$D, 64 chips): $7{,}590$ stage-1 steps with frozen parameters sharded across the TPU slice;
  \item \textbf{9B} ($4{,}096$D, 64 chips): $9{,}298$ stage-1 steps incorporating the web pool, sharded frozen parameters, and dense attention across its 27 vision blocks (whose 72D heads do not match our 64D-head Pallas kernel).
\end{itemize}
Stage~2 runs $4{,}753$ steps of $2{,}048$ pairs across all model sizes.

\subsection{Implementation and compute}
\label{sec:compute}

\paragraph{System optimizations and Pallas attention kernel.}
Parallel host data loading, per-dataset fixed-shape binning, stashed-activation GradCache, and custom kernels reduced a $4{,}096$-pair 2B step on 32 TPU v5p chips from $42.5$\,s to $5.8$\,s (\cref{tab:efficiency}). In particular, backpropagating through vision LoRA projections with materialized dense attention incurred a $6$--$7\times$ per-block overhead; we therefore implemented custom Pallas FlashAttention-2 backward kernels (separate dK/dV and dQ passes storing row-wise log-sum-exp statistics in float32). On a single v5p chip ($4 \times 4{,}096$-patch images), forward-plus-backward latency drops from $15.7$\,ms to $6.7$\,ms, cutting a full 24-block adapted step from $77.7$\,s to $58.9$\,s ($2.3$--$3.7\times$ above frozen-tower steps) with bitwise-identical forward losses and matching gradient precision (relative $L_2$ error $0.074$ vs.\ $0.072$ against float64).

\begin{table}[!htbp]
\centering\small
\caption{System throughput on a TPU v5p-64 slice (32 chips, $4{,}096$-pair 2B step) and single-chip vision self-attention forward+backward latency ($4 \times 4{,}096$-patch images).}
\label{tab:efficiency}
\begin{tabular}{@{}lr@{}}
\toprule
Configuration & Latency \\
\midrule
Initial multi-host implementation ($4{,}096$ pairs, 32 chips) & 42.5\,s \\
+ parallel host loader and per-dataset fixed-shape bins & 10.4\,s \\
+ stashed-activation GradCache, custom Pallas kernels, device prefetch & 5.8\,s \\
\midrule
Vision self-attention fwd+bwd, materialized dense (per chip) & 15.7\,ms \\
Vision self-attention fwd+bwd, custom Pallas FlashAttention-2 (per chip) & 6.7\,ms \\
\bottomrule
\end{tabular}
\end{table}

\paragraph{Compute.}
\Cref{tab:compute} reports total TPU v5p compute across model sizes alongside one-time offline teacher embedding extraction (${\sim}1{,}420$ chip-hours). Benchmark evaluations ran on eight RTX A5000 GPUs ($30$--$50$ minutes per model) or two RTX A6000 GPUs.

\begin{table}[!htbp]
\centering\small
\caption{Approximate compute in TPU v5p chip-hours for final model training (left) and one-time offline teacher embedding extraction (right).}
\label{tab:compute}
\begin{tabular}{@{}lrrrrr@{}}
\toprule
 & & \multicolumn{2}{c}{Stage 1} & \multicolumn{2}{c}{Stage 2} \\
\cmidrule(lr){3-4}\cmidrule(l){5-6}
Model & Chips & Hours & Chip-hours & Hours & Chip-hours \\
\midrule
0.8B & 32 & 13.3 & 430 & 7.5 & 240 \\
2B & 32 & 24.3 & 780 & 14.9 & 475 \\
4B & 64 & 24.5 & 1{,}570 & 15 & 960 \\
9B & 64 & 41 & 2{,}640 & 29 & 1{,}880 \\
\bottomrule
\end{tabular}\hspace{3em}
\begin{tabular}{@{}llr@{}}
\toprule
Teacher & Rows embedded & Chip-hours \\
\midrule
8B & 11.5M training rows & 480 \\
9B & 10.35M training rows & 190 \\
8B & 1.63M document rows & 295 \\
8B & 1.33M rows (8 neg.-page sets) & 245 \\
9B & 1.63M rows of 19 document sets & 210 \\
\midrule
\multicolumn{2}{@{}l}{All teacher embeddings} & 1{,}420 \\
\bottomrule
\end{tabular}
\end{table}

\section{Training datasets}
\label{sec:datasets}

\Cref{tab:newdata} lists datasets added after the first recipe's stage~1, \cref{tab:datasets} details all 122 datasets in our training collection, and \cref{tab:data_usage} aggregates record counts and 2B stage-1 pair presentations by task family.

\begin{table}[!htbp]
\centering\small
\caption{Datasets added after stage~1 of the first recipe for recognition, geolocation, news, and map tasks ($^\ddagger$ in \cref{tab:datasets}).}
\label{tab:newdata}
\begin{tabular}{@{}llr@{}}
\toprule
Source (license) & Target task & Rows \\
\midrule
VisualNews (no license stated) & VisualNews t2i / i2t & 1.24M $\times$ 2 \\
GeoDE (CC BY 4.0) & ObjectNet, Country211 & 61.9K $\times$ 2 \\
OpenStreetView-5M (CC BY-SA 4.0) & Country211 & 48.5K \\
uCO3D frames (CC BY 4.0) & ObjectNet & 141.9K \\
Country211 val.\ split & Country211 & 10.6K \\
MapQA S + V (CC BY-SA 4.0) & ScienceQA (maps) & 78.1K \\
\bottomrule
\end{tabular}
\end{table}

\renewcommand{\floatpagefraction}{0.85}

\paragraph{Upstream sources.}
The 122 datasets in \cref{tab:datasets} draw from official \mmeb splits~\cite{jiang2025vlm2vec,lin2014coco,krishna2017visualgenome}, same-source OOD benchmarks~\cite{liu2023edis,hu2023oven,chen2023infoseek,wei2024uniir,wu2021fashioniq,radford2021clip,ma2024dse,kwiatkowski2019nq,gurari2018vizwiz,zhu2016visual7w}, DataComp-1B web and recaptioned pools~\cite{gadre2023datacomp,li2025recapdatacomp,gemma4}, image-editing corpora~\cite{brooks2023instructpix2pix,zhang2023magicbrush,hui2025hqedit,zhao2024ultraedit,wei2025omniedit,yu2025anyedit,krojer2024aurora,ge2024seeddataedit,ye2025imgedit,wasserman2025pipe,bui2025nein,bai2024humanedit,wang2025gptimageedit,pu2026pica,qian2026picobanana,lobba2026dressed,chow2026editmgt,kuprashevich2026nohumansrequired,pathiraja2025refedit,chen2026scaleedit,chow2026weave,ye2026unicedit}, text-retrieval benchmarks~\cite{nguyen2016msmarco,yang2018hotpotqa,kwiatkowski2019nq,joshi2017triviaqa,khashabi2021gooaq,lewis2021paq,bowman2015snli,williams2018mnli,iyer2017quora,thorne2018fever}, document and chart collections~\cite{mathew2021docvqa,li2020docbank,faysse2025colpali,yu2025visrag,laurencon2024idefics3,vdrmultilingual}, VQA mixtures~\cite{laurencon2024idefics2,goyal2017vqav2,kafle2018dvqa,biten2019stvqa,kembhavi2016ai2d,kembhavi2017tqa,liu2024llava15,liu2024llavanext}, region-grounding datasets~\cite{kazemzadeh2014referitgame,yu2016refcoco,mao2016refcocog,kuznetsova2020openimages,nvidia2025nemotronvl}, classification corpora~\cite{deng2009imagenet,ridnik2021imagenet21k,zhou2018places}, and recognition, news, and map sources~\cite{liu2021visualnews,ramaswamy2023geode,astruc2024osv5m,liu2025uco3d,chang2022mapqa}.

\begin{table}[!htbp]
\centering\small
\caption{Record counts and 2B stage-1 pair presentations by task family (\cref{fig:datamix,tab:datasets}). Passes: presentations divided by records ($\le\!6$ per dataset; editing weights scaled by $0.1\times$). Only 9B samples the web pool ($7.0$M stage-1 pairs).}
\label{tab:data_usage}
\fitwidth{\normalsize\begin{tabular}{@{}lrrrr@{}}
\toprule
Group & Datasets & Records & Pairs presented & Passes \\
\midrule
MMEB splits and same-source sets & 30 & 1.3M & 7.2M & 5.38 \\
Added sources (VQA, news, maps) & 15 & 3.9M & 6.5M & 1.64 \\
Text retrieval & 10 & 3.9M & 2.7M & 0.70 \\
ImageNet-21k, Places365 & 2 & 14.6M & 2.6M & 0.18 \\
Documents, visual documents & 21 & 2.5M & 4.0M & 1.60 \\
Grounding, knowledge retrieval & 6 & 1.7M & 2.4M & 1.37 \\
Image editing & 25 & 23.0M & 755K & 0.03 \\
\midrule
Web pool (DataComp-1B) & 13 & 1.47B & 0 & 0.00 \\
\midrule
All & 122 & 1.52B & 26.1M & 0.02 \\
\bottomrule
\end{tabular}
}
\end{table}

\begin{table}[p]
\centering\scriptsize\renewcommand{\arraystretch}{0.9}
\caption{All 122 datasets in our training collection: 109 curated sets used across all model sizes and 13 web-pool sets (\texttt{enrich/}, \texttt{gen/}; sampled only in 9B stage~1 for 7.0M pairs). Records: processed records; Pairs: 2B stage-1 presentations including repeats (\cref{fig:datamix,tab:data_usage}). $^\dagger$17 document sets added in the final recipe (\cref{sec:visdoc}); $^\ddagger$8 sets added after the first recipe's stage~1 (\cref{tab:newdata}; recipe subsets defined in \cref{sec:abl_stage1}). \texttt{mmeb/}: official ID training split or constructed same-source OOD split. Sig.: modality signature (i: image, t: text). Upstream license class (not legal advice; release mode in \cref{sec:release}): NC, non-commercial/research-only/no-redistribution; NS, unstated; GR, model-generated text under upstream terms; TP, open annotations on third-party images; P, permissive or our own annotations.}
\label{tab:datasets}
\resizebox{\textwidth}{!}{\begin{tabular}{@{}llrrl@{\hspace{1.2em}}llrrl@{}}
\toprule
Dataset & Sig. & Records & Pairs & Lic. & Dataset & Sig. & Records & Pairs & Lic. \\
\midrule
\texttt{cls/imagenet21k} & i$\rightarrow$t & 12.75M & 1.91M & NC & \texttt{grd/refexp\_matching} & it$\rightarrow$it & 72.4K & 379.8K & TP \\
\texttt{cls/places365} & i$\rightarrow$t & 1.80M & 693.8K & NC & \texttt{kb/infoseek} & it$\rightarrow$it & 124.5K & 167.2K & P \\
\texttt{doc/colpali\_train} & t$\rightarrow$i & 7.6K & 45.7K & NS & \texttt{kb/infoseek\_text} & it$\rightarrow$t & 141.3K & 167.2K & P \\
\texttt{doc/docbank\_pages} & t$\rightarrow$i & 248.7K & 583.5K & P & \texttt{kb/oven\_text} & it$\rightarrow$t & 150.7K & 167.2K & P \\
\texttt{doc/docbank\_spans} & t$\rightarrow$i & 612.9K & 1.02M & P & \texttt{mmeb/A-OKVQA} & it$\rightarrow$t & 17.1K & 102.3K & TP \\
\texttt{doc/docvqa\_q2page} & t$\rightarrow$i & 110.6K & 663.5K & NS & \texttt{mmeb/CIRR} & it$\rightarrow$i & 25.9K & 155.4K & NC \\
\texttt{edit/anyedit} & it$\rightarrow$i & 2.12M & 55.3K & P & \texttt{mmeb/ChartQA} & it$\rightarrow$t & 28.1K & 168.8K & TP \\
\texttt{edit/aurora} & it$\rightarrow$i & 161.3K & 15.7K & P & \texttt{mmeb/Country211} & i$\rightarrow$t & 31.6K & 189.9K & TP \\
\texttt{edit/crispedit} & it$\rightarrow$i & 2.18M & 56.1K & P & \texttt{mmeb/DocVQA} & it$\rightarrow$t & 39.5K & 236.8K & NS \\
\texttt{edit/dressed} & it$\rightarrow$i & 264.4K & 19.6K & NC & \texttt{mmeb/EDIS} & t$\rightarrow$it & 57.3K & 334.3K & NC \\
\texttt{edit/gptimageedit\_hqedit} & it$\rightarrow$i & 90.1K & 11.4K & P & \texttt{mmeb/FashionIQ} & it$\rightarrow$i & 15.8K & 94.7K & TP \\
\texttt{edit/gptimageedit\_omniedit} & it$\rightarrow$i & 967.4K & 37.4K & P & \texttt{mmeb/GQA} & it$\rightarrow$t & 48.0K & 287.9K & NS \\
\texttt{edit/gptimageedit\_ultraedit} & it$\rightarrow$i & 100.4K & 12.0K & P & \texttt{mmeb/HatefulMemes} & i$\rightarrow$t & 8.5K & 51.0K & NC \\
\texttt{edit/hqedit} & it$\rightarrow$i & 197.3K & 16.9K & NC & \texttt{mmeb/ImageNet-1K} & i$\rightarrow$t & 100.0K & 600.0K & NC \\
\texttt{edit/humanedit} & it$\rightarrow$i & 6.1K & 3.0K & P & \texttt{mmeb/InfographicsVQA} & it$\rightarrow$t & 23.9K & 143.7K & NC \\
\texttt{edit/imgedit} & it$\rightarrow$i & 640.2K & 30.4K & P & \texttt{mmeb/MSCOCO\_grd} & it$\rightarrow$i & 27.8K & 166.7K & TP \\
\texttt{edit/ip2p} & it$\rightarrow$i & 314.4K & 21.3K & NS & \texttt{mmeb/MSCOCO\_i2t} & i$\rightarrow$t & 100.0K & 514.1K & TP \\
\texttt{edit/magicbrush} & it$\rightarrow$i & 9.2K & 3.7K & P & \texttt{mmeb/MSCOCO\_t2i} & t$\rightarrow$i & 50.0K & 300.0K & TP \\
\texttt{edit/nein} & it$\rightarrow$i & 686.1K & 31.5K & P & \texttt{mmeb/N24News} & it$\rightarrow$t & 48.5K & 291.3K & NS \\
\texttt{edit/nhredit} & it$\rightarrow$i & 266.2K & 19.6K & P & \texttt{mmeb/NIGHTS} & i$\rightarrow$i & 15.9K & 95.6K & P \\
\texttt{edit/nhredit2} & it$\rightarrow$i & 321.0K & 21.5K & P & \texttt{mmeb/OK-VQA} & it$\rightarrow$t & 9.0K & 54.0K & NS \\
\texttt{edit/omniedit} & it$\rightarrow$i & 1.20M & 41.6K & P & \texttt{mmeb/OVEN} & it$\rightarrow$it & 132.6K & 334.3K & P \\
\texttt{edit/pica} & it$\rightarrow$i & 312.4K & 21.3K & P & \texttt{mmeb/SUN397} & i$\rightarrow$t & 19.7K & 118.0K & NC \\
\texttt{edit/picobanana} & it$\rightarrow$i & 490.8K & 26.6K & NC & \texttt{mmeb/ScienceQA} & it$\rightarrow$t & 4.6K & 27.7K & NC \\
\texttt{edit/pipe} & it$\rightarrow$i & 886.9K & 35.8K & P & \texttt{mmeb/TextVQA} & it$\rightarrow$t & 31.3K & 187.8K & P \\
\texttt{edit/refedit} & it$\rightarrow$i & 18.4K & 5.2K & NS & \texttt{mmeb/VOC2007} & i$\rightarrow$t & 7.8K & 47.1K & TP \\
\texttt{edit/scaleedit} & it$\rightarrow$i & 4.46M & 80.3K & NC & \texttt{mmeb/VisDial} & t$\rightarrow$i & 99.2K & 595.2K & TP \\
\texttt{edit/seededit} & it$\rightarrow$i & 1.49M & 46.4K & NC & \texttt{mmeb/Visual7W} & it$\rightarrow$t & 69.8K & 418.5K & NS \\
\texttt{edit/ultraedit\_v2} & it$\rightarrow$i & 4.00M & 76.0K & P & \texttt{mmeb/Visual7W-Pointing} & it$\rightarrow$i & 93.8K & 379.8K & NS \\
\texttt{edit/unicedit} & it$\rightarrow$i & 1.68M & 49.3K & P & \texttt{mmeb/VisualNews\_i2t} & i$\rightarrow$t & 99.9K & 514.1K & NS \\
\texttt{edit/weave} & it$\rightarrow$i & 199.7K & 17.0K & P & \texttt{mmeb/VisualNews\_t2i} & t$\rightarrow$i & 49.9K & 299.6K & NS \\
\texttt{enrich/cap\_dense} & i$\rightarrow$t & 202.60M & -- & GR & \texttt{mmeb/VizWiz} & it$\rightarrow$t & 20.5K & 123.1K & P \\
\texttt{enrich/cap\_web} & t$\rightarrow$i & 202.46M & -- & TP & \texttt{mmeb/WebQA} & t$\rightarrow$it & 17.2K & 103.0K & TP \\
\texttt{enrich/qa\_attribute} & it$\rightarrow$t & 236.72M & -- & TP & \texttt{mmeb/Wiki-SS-NQ} & t$\rightarrow$i & 40.4K & 242.2K & P \\
\texttt{enrich/qa\_count} & it$\rightarrow$t & 86.54M & -- & TP & \texttt{text/allnli} & t$\rightarrow$t & 55.3K & 305.7K & P \\
\texttt{enrich/qa\_misc} & it$\rightarrow$t & 31.68M & -- & TP & \texttt{text/fever} & t$\rightarrow$t & 186.6K & 91.7K & P \\
\texttt{enrich/qa\_object} & it$\rightarrow$t & 133.54M & -- & TP & \texttt{text/gooaq} & t$\rightarrow$t & 1.21M & 183.4K & NC \\
\texttt{enrich/qa\_ocr} & it$\rightarrow$t & 113.20M & -- & TP & \texttt{text/hotpotqa} & t$\rightarrow$t & 169.0K & 275.1K & P \\
\texttt{enrich/qa\_spatial} & it$\rightarrow$t & 170.82M & -- & TP & \texttt{text/msmarco\_passage} & t$\rightarrow$t & 300.0K & 458.5K & NC \\
\texttt{enrich/qa\_state} & it$\rightarrow$t & 58.17M & -- & TP & \texttt{text/msmarco\_v21} & t$\rightarrow$t & 499.9K & 458.5K & NC \\
\texttt{enrich/ret} & t$\rightarrow$i & 200.34M & -- & TP & \texttt{text/nq} & t$\rightarrow$t & 99.2K & 275.1K & P \\
\texttt{ext/cauldron\_dvqa} & it$\rightarrow$t & 255.0K & 315.8K & NC & \texttt{text/paq} & t$\rightarrow$t & 1.20M & 305.7K & P \\
\texttt{ext/cauldron\_st\_vqa} & it$\rightarrow$t & 23.1K & 138.5K & NS & \texttt{text/quora\_dup} & t$\rightarrow$t & 100.0K & 152.8K & NC \\
\texttt{ext/cauldron\_vqav2} & it$\rightarrow$t & 253.5K & 947.4K & TP & \texttt{text/trivia\_qa} & t$\rightarrow$t & 77.1K & 214.0K & P \\
\texttt{ext/country211\_valid}$^\ddagger$ & i$\rightarrow$t & 10.6K & 63.3K & TP & \texttt{visdoc/colpali\_arxivqa\_hn}$^\dagger$ & t$\rightarrow$i & 7.9K & 26.0K & NS \\
\texttt{ext/docmatix} & it$\rightarrow$t & 47.2K & 283.4K & P & \texttt{visdoc/colpali\_docvqa}$^\dagger$ & t$\rightarrow$i & 39.3K & 85.9K & NS \\
\texttt{ext/geode\_country}$^\ddagger$ & i$\rightarrow$t & 61.9K & 346.9K & P & \texttt{visdoc/colpali\_infovqa}$^\dagger$ & t$\rightarrow$i & 10.0K & 32.9K & NS \\
\texttt{ext/geode\_obj}$^\ddagger$ & i$\rightarrow$t & 61.9K & 346.9K & P & \texttt{visdoc/colpali\_pdf\_hn}$^\dagger$ & t$\rightarrow$i & 45.7K & 149.9K & NS \\
\texttt{ext/llavanext\_vqa} & it$\rightarrow$t & 450.9K & 631.6K & NC & \texttt{visdoc/colpali\_tatdqa}$^\dagger$ & t$\rightarrow$i & 12.4K & 40.7K & NS \\
\texttt{ext/lov\_ai2d} & it$\rightarrow$t & 7.4K & 44.6K & P & \texttt{visdoc/docmatix\_ir\_hn}$^\dagger$ & t$\rightarrow$i & 1.00M & 656.2K & P \\
\texttt{ext/lov\_tqa} & it$\rightarrow$t & 29.8K & 179.0K & NC & \texttt{visdoc/vdr\_de\_hn}$^\dagger$ & t$\rightarrow$i & 58.2K & 63.7K & P \\
\texttt{ext/mapqa}$^\ddagger$ & it$\rightarrow$t & 78.1K & 468.3K & P & \texttt{visdoc/vdr\_en\_hn}$^\dagger$ & t$\rightarrow$i & 53.5K & 58.5K & P \\
\texttt{ext/osv5m\_country}$^\ddagger$ & i$\rightarrow$t & 48.5K & 290.9K & P & \texttt{visdoc/vdr\_es\_hn}$^\dagger$ & t$\rightarrow$i & 58.7K & 64.2K & P \\
\texttt{ext/uco3d\_full}$^\ddagger$ & i$\rightarrow$t & 141.9K & 346.9K & P & \texttt{visdoc/vdr\_fr\_hn}$^\dagger$ & t$\rightarrow$i & 55.3K & 60.4K & P \\
\texttt{ext/visualnews\_i2t}$^\ddagger$ & i$\rightarrow$t & 1.24M & 1.03M & NS & \texttt{visdoc/vdr\_it\_hn}$^\dagger$ & t$\rightarrow$i & 54.9K & 60.1K & P \\
\texttt{ext/visualnews\_t2i}$^\ddagger$ & t$\rightarrow$i & 1.24M & 1.03M & NS & \texttt{visdoc/visrag\_arxivqa}$^\dagger$ & t$\rightarrow$i & 22.5K & 73.7K & NS \\
\texttt{gen/cls\_attr} & it$\rightarrow$t & 9.38M & -- & TP & \texttt{visdoc/visrag\_chartqa}$^\dagger$ & t$\rightarrow$i & 4.2K & 13.8K & NS \\
\texttt{gen/ocr\_count\_spatial} & it$\rightarrow$t & 7.26M & -- & TP & \texttt{visdoc/visrag\_infovqa}$^\dagger$ & t$\rightarrow$i & 17.7K & 57.9K & NS \\
\texttt{gen/vqa} & it$\rightarrow$t & 13.49M & -- & TP & \texttt{visdoc/visrag\_mpdocvqa}$^\dagger$ & t$\rightarrow$i & 10.6K & 34.6K & NS \\
\texttt{grd/oi\_crop} & it$\rightarrow$i & 1.00M & 759.6K & P & \texttt{visdoc/visrag\_plotqa}$^\dagger$ & t$\rightarrow$i & 55.4K & 181.9K & NS \\
\texttt{grd/refexp\_crop} & it$\rightarrow$i & 261.0K & 759.6K & TP & \texttt{visdoc/visrag\_slidevqa}$^\dagger$ & t$\rightarrow$i & 8.2K & 26.8K & NS \\
\bottomrule
\end{tabular}
}
\end{table}

\renewcommand{\floatpagefraction}{0.85}

\section{Train--test overlap analysis}
\label{sec:contamoverlap}

\subsection{Image overlap scan and ScienceQA}
\label{sec:contam_examples}

\paragraph{Overlap scan and matcher calibration.}
We scan all training records against the 36 \mmeb image test splits using source identifiers, exact hashes, perceptual near-duplicate matching, and normalized text. On synthetic transformations, perceptual matcher recall exceeds $0.995$ on re-encoded or $0.5$--$2\times$ resized copies, $0.98$ on $2\%$ crops, and $0.65$ on $5\%$ crops, with $100\%$ precision on $167$ matches manually audited across $33{,}089$ sampled images. Across the curated corpus, the strict scan flags \contflagged{} records sharing an image or text with a test item (\cref{tab:contamination}): we exclude all \contexact{} \emph{exact test items} (identical or reversed query--target pairs, standalone test images, or long captions) and retain the \contkept{} same-source records carrying distinct annotations, whereas web pools, ImageNet-21k, Places365, and editing sets enforce strict exclusion.

\begin{figure}[!htbp]
\centering\small
\begin{minipage}[t]{0.485\linewidth}
\centering
\textbf{(a) Exact test item: excluded}\\[2pt]
\includegraphics[width=0.98\linewidth,height=1.8cm,keepaspectratio]{fig/img/scienceqa_test650.jpg}
\end{minipage}\hfill
\begin{minipage}[t]{0.485\linewidth}
\centering
\textbf{(b) Same image, different question: kept}\\[2pt]
\includegraphics[width=0.98\linewidth,height=1.8cm,keepaspectratio]{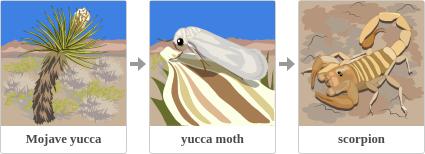}
\end{minipage}
\caption{ScienceQA~\cite{lu2022scienceqa} overlap examples flagged by perceptual matching: (a) test item 650 duplicated verbatim in training (\emph{``What is the capital of South Carolina?''}); (b) test item 104 sharing an image with a distinct training question. Of $2{,}598$ flagged rows, $1{,}596$ are exact duplicates like (a) (\cref{tab:contamination}).}
\label{fig:contam_examples}
\end{figure}

\paragraph{ScienceQA.}
In ScienceQA~\cite{lu2022scienceqa}, \sqacopied{} test items appear verbatim in the public training split and are excluded from our runs (\cref{fig:contam_examples}), leaving \sqarest{} clean test items. WeMM-Embedding-2B scores \sqaref\% versus our \sqaours\% on the duplicated items, compared with \sqarefrest\% versus \sqaoursrest\% on the clean subset---accounting for \sqagapcopied{} of the \sqagap-point task gap (specifically, \sqacap{} duplicated items ask for a US state capital, where WeMM-Embedding-2B leads \sqacapref\% to \sqacapours\%, contributing \sqacappts{} points; adding public MapQA data in \cref{tab:newdata} adds $+1.0$ point). Note that public-split overlap does not establish what external models trained on, nor does subset rescoring equate to retraining.

\paragraph{Sensitivity without copied items.}
Restricting ScienceQA evaluation to the \sqarest{} clean items (\cref{tab:main_full}, SQA-dedup) narrows the 36-task mean gap to WeMM-Embedding from \audfullgaptwo{} to \audgaptwo{} points at 2B and from \audfullgapnine{} to \audgapnine{} at 9B; other tasks with excluded exact copies show much smaller gaps at 2B (EDIS \gapedis{}, MSCOCO\_i2t \gapcoco{}, Wiki-SS-NQ \gapwiki{}, VisualNews\_i2t \gapvni{}, SUN397 \gapsun{}). All primary tables report full-split scores.

\begin{table}[!htbp]
\centering\small
\caption{Training records matching \mmeb image test items. Flagged: shares an image or text with a test item. Exact: reproduces a complete test item and is excluded from training. $^a$\contfew. $^b$Largest: \contnone.}
\label{tab:contamination}
\begin{tabular}{@{}lrr@{}}
\toprule
Test task(s) & Flagged & Exact (excluded) \\
\midrule
ScienceQA & 2{,}598 & 1{,}596 \\
EDIS & 7{,}004 & 1{,}464 \\
MSCOCO\_i2t & 872 & 824 \\
Wiki-SS-NQ & 799 & 779 \\
VisualNews\_i2t & 1{,}679 & 724 \\
SUN397 & 185 & 184 \\
9 more tasks$^a$ & 10{,}026 & 53 \\
14 tasks with no exact item$^b$ & 24{,}027 & 0 \\
\midrule
All listed tasks & 47{,}190 & 5{,}624 \\
\bottomrule
\end{tabular}

\end{table}

\subsection{Document overlap}
\label{sec:doc_overlap}

\paragraph{Scope and matching.}
We scan all 26 document training sets ($2.67$M records, $4.06$M page images) against the 24 \mmeb VisDoc tasks (\dovqueries{} queries) and 8 public ViDoRe V3 datasets (\dovvthreequeries{} English queries), achieving $99\%$ page recall on re-encoded, resized, or grayscale copies ($96\%$ at $2\%$ crop). Records matching any evaluation corpus page or normalized query ($\ge\!30$ characters, supplemented by an unthresholded text check) are \emph{flagged}; records pairing both a matching test query and one of its relevant pages are \emph{exact}.

\paragraph{VisDoc.}
Across earlier benchmark training splits, \dovexactrecords{} records reproduce \dovexact{} VisDoc test items (\cref{tab:docoverlap}): \dovarx{}/816 VisRAG ArxivQA queries and \dovtat{}/1{,}646 TAT-DQA queries in the $7{,}609$-row ColPali subset, plus two DocVQA records reproducing query~4. All 17 document sets added in our final recipe were proactively filtered against VisDoc test pages and queries during construction ($0$ matches). Another \dovflaggedrest{} flagged records share a corpus page or generic question template without reproducing a test item (including 12 VisDoc pages paired with distinct questions); DocBank and Docmatix have zero page overlap.

\paragraph{ViDoRe V3 and score sensitivity.}
No exact ViDoRe V3 test items occur in training, though \dovvthreerecords{} French \texttt{vdr-multilingual} records share \dovvthreepages{}/\dovvthreecorpus{} public-report pages in energy~(fr) and finance~(fr) paired with different questions, touching 7 test queries (5 in energy, 2 in finance). Rescoring frozen models without the \dovexact{} exact VisDoc items shifts \method-2B from \dovfrom{} to \dovto{} and baselines by at most \dovrefdelta{}; on ViDoRe V3 (\cref{tab:docoverlap_vidore}), excluding either the 7 queries or the \dovvthreepages{} shared pages shifts 8-dataset means by at most \dovvthreemove{} while preserving the $+8.2$ stage-2 gain on finance~(fr) (\cref{sec:vidore3}).

\begin{table}[!htbp]
\centering\small
\caption{Training records matching document evaluation tasks (unlisted tasks have zero matches). Flagged: page or normalized text ($\ge\!30$ chars) match. Exact: verified test query--page pairs (records) and unique reproduced test items (items).}
\label{tab:docoverlap}
\renewcommand{\arraystretch}{0.92}
\begin{tabular}{@{}lrrrr@{}}
\toprule
Task & Queries & Flagged records & Exact records & Exact items \\
\midrule
\multicolumn{5}{@{}l}{\textit{\mmeb VisDoc}} \\
VisRAG-Ret-Test-ArxivQA & 816 & 130 & 6 & 6 \\
VisRAG-Ret-Test-ChartQA & 63 & 14 & 0 & 0 \\
VisRAG-Ret-Test-InfoVQA & 718 & 6 & 0 & 0 \\
VisRAG-Ret-Test-MP-DocVQA & 591 & 99 & 0 & 0 \\
arxivqa & 500 & 5 & 0 & 0 \\
docvqa & 451 & 2{,}556 & 2 & 1 \\
infovqa & 494 & 20 & 0 & 0 \\
syntheticDocQA healthcare industry & 100 & 1 & 0 & 0 \\
tatdqa & 1{,}646 & 41 & 1 & 1 \\
\textbf{all 24 tasks} & 12{,}590 & 2{,}872 & 9 & 8 \\
\midrule
\multicolumn{5}{@{}l}{\textit{ViDoRe V3}} \\
energy (fr) & 308 & 27 & 0 & 0 \\
finance (fr) & 320 & 4 & 0 & 0 \\
\textbf{all 8 datasets} & 2{,}419 & 31 & 0 & 0 \\
\bottomrule
\end{tabular}

\end{table}

\begin{table}[!htbp]
\centering\small
\caption{ViDoRe V3 (graded nDCG@10) rescored without retraining after excluding either the 7 queries referencing a shared page (queries out) or the 25 shared pages from the corpus (pages out).}
\label{tab:docoverlap_vidore}
\renewcommand{\arraystretch}{0.92}
\begin{tabular}{@{}lccc@{}}
\toprule
& Full & Queries out & Pages out \\
\midrule
\method-2B & 56.85 & 56.87 & 56.84 \\
stage 1 & 52.83 & 52.87 & 52.83 \\
WeMM-2B & 55.28 & 55.29 & 55.27 \\
Qwen3-VL-2B & 55.96 & 55.98 & 55.96 \\
\midrule
final $-$ stage 1, 8 datasets & $+$4.02 & $+$4.00 & $+$4.02 \\
final $-$ WeMM-2B, 8 datasets & $+$1.58 & $+$1.58 & $+$1.57 \\
final $-$ Qwen3-VL-2B, 8 datasets & $+$0.89 & $+$0.89 & $+$0.88 \\
final $-$ stage 1, French documents (3) & $+$5.24 & $+$5.19 & $+$5.23 \\
final $-$ stage 1, energy (fr) & $+$4.52 & $+$4.32 & $+$4.46 \\
final $-$ stage 1, finance (fr) & $+$8.18 & $+$8.24 & $+$8.19 \\
\bottomrule
\end{tabular}

\end{table}

\section{Release and licensing}
\label{sec:release}

We release model weights from 0.8B to 9B under CC BY-NC 4.0 alongside training and evaluation code and configurations under Apache-2.0 (\cref{tab:openness}). For all 109 curated datasets, we release unified processed records with per-record provenance, cached teacher embeddings (for all 75 distilled sets), sampling weights, license metadata, and contamination exclusion lists. The open-weight base models and both teachers are already public under Apache-2.0; their upstream pre-training assets are outside our scope.

\begin{table}[!htbp]
\centering\small
\caption{Post-training materials released across multimodal embedding models.
\cmark: released; $\circ$: partial (KD: judge scores only); adapt.: fine-tuning examples only; \xmark: not found on official pages (as of November 2026); --: not applicable (closed API).
Data: processed training records, annotations, and pairs sufficient to reconstruct training inputs (a list of dataset names alone does not qualify); Train: training code and recipe; Eval: evaluation code; KD: cached teacher embeddings.
Nemotron 3.5 Embed releases an adaptation pipeline~\cite{nemotronembedrecipes} with representative configurations, without the post-training records or exact configurations of its released checkpoints.}
\label{tab:openness}
\fitwidth{\normalsize\begin{tabular}{@{}lccccc@{}}
\toprule
Model & Data & Train & Eval & KD & Weights \\
\midrule
VLM2Vec-V2 & \cmark & \cmark & \cmark & \xmark & \cmark \\
UniME-V2 & \cmark & \cmark & \cmark & \pmark & \cmark \\
Qwen3-VL-Embedding & \xmark & \xmark & \cmark & \xmark & \cmark \\
WeMM-Embedding & \xmark & \xmark & \cmark & \xmark & \cmark \\
Nemotron 3.5 Embed~\cite{nemotron35embed} & \xmark & adapt. & \cmark & \xmark & \cmark \\
\midrule
Gemini Embedding 2~\cite{geminiembedding2} & \xmark & \xmark & -- & -- & \xmark \\
Amazon Nova Multimodal Embeddings~\cite{novamultimodalembeddings} & \xmark & \xmark & -- & -- & \xmark \\
Voyage Multimodal 3.5~\cite{voyagemultimodal35} & \xmark & \xmark & -- & -- & \xmark \\
Seed1.6-Embedding~\cite{seed16embedding} & \xmark & \xmark & -- & -- & \xmark \\
\midrule
\rowcolor{oeRedTint}\textbf{\method{} (ours)} & \cmark & \cmark & \cmark & \cmark & \cmark \\
\bottomrule
\end{tabular}

}
\end{table}

\paragraph{Source terms and data distribution.}
A release manifest documents upstream terms and distribution modes for every dataset (\cref{tab:datasets}): among the 109 curated sets, \the\numexpr109-\licnc-\licns-\licnd-\lictp\relax{} are permissive or our own annotations, \lictp{} provide open annotations over third-party images, \licnc{} carry non-commercial, research-only, or redistribution restrictions, and \licns{} state no license. Released records preserve exact training pairs, hard negatives, and filtering decisions so users need not re-clean or re-pair data (for MS MARCO, Quora, and Pico-Banana, loaders hydrate texts from official releases via source IDs). Images are distributed directly where terms permit and otherwise fetched from pinned upstream sources by automated loaders with bounding-box cropping and SHA-256 verification. Records derived from NC or NS sources carry research-use restrictions, and we honor takedown requests.

\paragraph{Web pool and reproduction.}
For the 13 web-pool datasets used in 9B stage~1, we release image IDs, source URLs, alt-texts, recaptions, and Gemma~4 synthetic captions and questions without redistributing web images. End-to-end training is reproducible from the released records, image assets and loaders, cached teacher embeddings, and TPU configurations (\cref{sec:hparams}), subject to upstream URL availability for the 9B web pool and minor source re-encoding differences.

\FloatBarrier

\end{document}